%% file: main.tex
\documentclass[journal]{IEEEtran}
\usepackage{graphicx,booktabs,array,amsmath,amssymb,mathtools,bm,xcolor,multirow,xurl}
\usepackage[shortlabels]{enumitem}
\setlist{nosep,leftmargin=*}
\usepackage{algorithm,algorithmic}
\usepackage{tikz}
\usetikzlibrary{positioning}
\usepackage[numbers,sort&compress]{natbib}
\usepackage[capitalize]{cleveref}
\input{crefdefs}
\newtheorem{proposition}{Proposition}
\newtheorem{corollary}{Corollary}

\newtheorem{assumption}{Assumption}

\input{macros}

\input{xlabels_supplement}
\newif\ifanon\anonfalse          %
\begin{document}
\bstctlcite{IEEEexample:BSTcontrol}
\title{Locking and Unlocking Modules: Contextual Inference From Motor Learning for Adaptive Agents\thanks{This work has been submitted to the IEEE for possible publication. Copyright may be transferred without notice, after which this version may no longer be accessible.}}
\ifanon
\author{Anonymous Authors}
\else
\author{Tianyu Wang, Xi Vincent Wang, and Lihui Wang%
\thanks{This work was supported by the Swedish research centre of eXcellence in Production RESearch (XPRES).}%
\thanks{T. Wang and X. V. Wang are with the Department of Production Engineering, KTH Royal Institute of Technology, Stockholm, Sweden (e-mail: tianyuwa@kth.se).}%
\thanks{L. Wang is with the Department of Industrial and Systems Engineering, The Hong Kong Polytechnic University, Hung Hom, Kowloon, Hong Kong SAR, China, and also with the Department of Production Engineering, KTH Royal Institute of Technology, Stockholm, Sweden.}%
\thanks{Corresponding author: Tianyu Wang.}}
\fi
\maketitle
\input{sections/00_abstract}
\input{sections/01_introduction}
\input{sections/02_related}
\input{sections/03_problem}
\input{sections/04_method}
\input{sections/05_theory}
\input{sections/06_experiments}
\input{sections/08_discussion}
\section*{Acknowledgment}
\noindent During the preparation of this work, the authors used Claude Opus 5.5 (Anthropic) and GPT-6.2 Astra (OpenAI) to assist with code development and to polish language and improve readability. After using these tools, the authors reviewed and edited the content as needed and take full responsibility for the content of the publication.
\bibliographystyle{IEEEtranN}
\bibliography{references}
\end{document}


\bstctlcite{IEEEexample:BSTcontrol}
\maketitle
\noindent Sections, figures, tables and equations numbered with the prefix S are in this supplement; those without it are in the main paper.
\tableofcontents
\clearpage
\input{supp/A_proofs}
\input{supp/B_details}
\input{supp/S_probes}
\input{supp/S_release}
\input{supp/S_related}
\bibliographystyle{IEEEtranN}
\bibliography{references}

%% file: crefdefs.tex
\crefname{figure}{Fig.}{Figs.}\Crefname{figure}{Fig.}{Figs.}
\crefname{table}{Table}{Tables}\Crefname{table}{Table}{Tables}
\crefname{section}{Section}{Sections}\Crefname{section}{Section}{Sections}
\crefname{subsection}{Section}{Sections}\Crefname{subsection}{Section}{Sections}
\crefname{equation}{}{}\Crefname{equation}{Equation}{Equations}
\crefformat{equation}{(#2#1#3)}\crefrangeformat{equation}{(#3#1#4)--(#5#2#6)}
\crefname{suppfig}{Fig.}{Figs.}\Crefname{suppfig}{Fig.}{Figs.}
\crefname{supptab}{Table}{Tables}\Crefname{supptab}{Table}{Tables}
\crefname{suppsec}{Section}{Sections}\Crefname{suppsec}{Section}{Sections}
\crefname{proposition}{Proposition}{Propositions}\Crefname{proposition}{Proposition}{Propositions}
\crefname{corollary}{Corollary}{Corollaries}\Crefname{corollary}{Corollary}{Corollaries}
\crefname{lemma}{Lemma}{Lemmas}\Crefname{lemma}{Lemma}{Lemmas}
\crefname{conjecture}{Conjecture}{Conjectures}\Crefname{conjecture}{Conjecture}{Conjectures}
\crefname{assumption}{Assumption}{Assumptions}\Crefname{assumption}{Assumption}{Assumptions}
\crefname{remark}{Remark}{Remarks}\Crefname{remark}{Remark}{Remarks}
\crefname{paragraph}{Section}{Sections}\Crefname{paragraph}{Section}{Sections}

%% file: macros.tex
\newcommand{\R}{\mathbb{R}}
\newcommand{\E}{\mathbb{E}}
\newcommand{\N}{\mathcal{N}}
\newcommand{\cS}{\mathcal{S}}
\newcommand{\cD}{\mathcal{D}}
\newcommand{\col}{\operatorname{col}}
\newcommand{\rank}{\operatorname{rank}}

\newcommand{\new}{\mathrm{new}}

%% file: sections/00_abstract.tex
\begin{abstract}
Agents combining modules such as perception, dynamics and control must adapt without overwriting accurate ones, even when shared errors mix their effects. Motor learning credits errors to their source, recalls contexts and keeps accurate models locked. In factored contextual inference (FCI), each module keeps a sticky Chinese-restaurant-process context memory, and a joint posterior over changed modules unlocks them from a protected base for gated online correction (FCI-F). We characterise when shared channels separate module changes and show that composing exactly known stored contexts is identification, with cost independent of parameter dimension at fixed separation. In modular linear systems, gains from factoring and memory grow with module dimension. In 50 closed-loop LIBERO-spatial episodes, removing memory, factoring, lock, gate or tracker raises hand deviation where predicted (0.07 to 0.80\,cm), and the joint posterior lowers it by 0.18\,cm against bounded independent learners, mostly after a change. With FCI-F's tracker and a calibrated base prior, factorial switching with memory matches FCI-F within 0.10\,cm (secondary). Whole-stream point estimates of success or accuracy lie within 0.05 of the best adaptive comparison. Around a frozen vision-language-action policy, FCI-F is non-inferior to a tuned always-on learner (margin 0.05), leads a learned adaptation module by 0.17 to 0.44 in success beyond its training range, and returns to base more slowly when a perception path lies outside its signature. Around a frozen classifier, FCI composes two shifts 4.0 percentage points better than a matched global posterior. Nineteen evaluations were pre-registered internally, fourteen with verifiable code hashes.
\end{abstract}
\begin{IEEEkeywords}
Bayesian inference, continual learning, contextual inference, fault isolation, modular learning systems, motor learning, robot manipulation, test-time adaptation.
\end{IEEEkeywords}

%% file: sections/01_introduction.tex
\section{Introduction}\label{sec:intro}
\begin{figure}[t]
\centering
\includegraphics[width=\columnwidth]{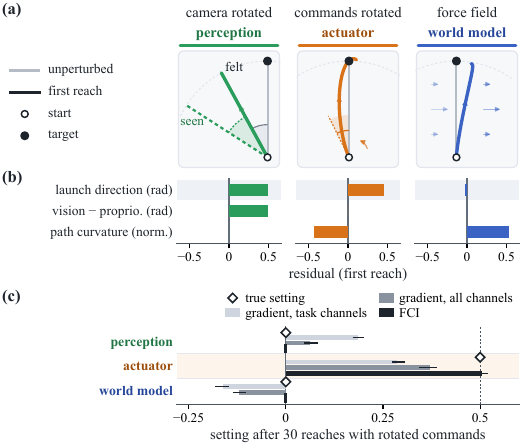}
\caption{Changes in different modules produce different patterns on shared channels, which task-error gradients mix. (a) First-reach hand paths of the idealised arm (\cref{sec:idealised}) under camera rotation, command rotation or a curl force field (0.5 each)~\citep{krakauer1999,flanagan1999}; dotted: hand seen by camera; blue arrows: lateral force for upward reach. (b) First-reach residuals (rad for first two channels; normalised lateral deviation for curvature): both rotations shift launch direction, while the other channels separate them. (c) Settings after 30 rotated-command reaches (mean and range, 20 seeds): gradient learners spread compensation (Proposition~\ref{prop:spread}) on task channels ($0.19$, $0.29$, $-0.16$) and all channels ($0.06$, $0.37$, $-0.12$), whereas FCI assigns it to the actuator ($0.00$, $0.50$, $0.00$).}\label{fig:motive}
\end{figure}
\begin{figure*}[t]
\centering
\resizebox{6.75in}{!}{\input{figures/concept}}\\[2pt]
\includegraphics[width=6.75in]{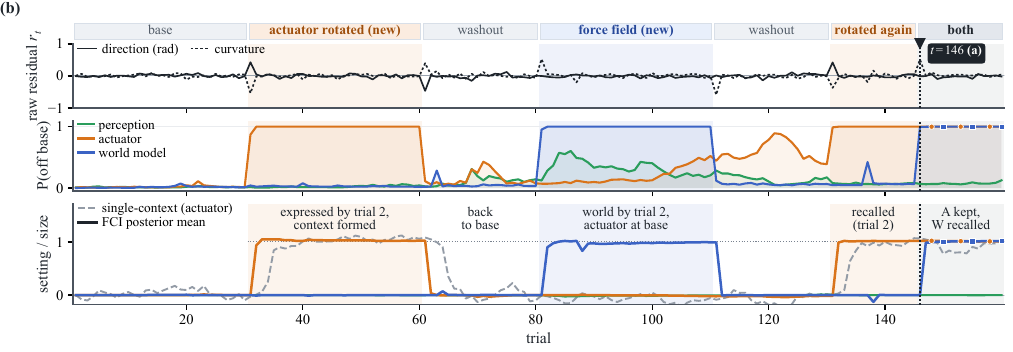}
\caption{Factored contextual inference assigns changes to the affected module and recalls stored contexts. (a) One inference step of FCI (posterior-mean expression) at trial 146 of (b) (triangle): first reach under rotation and force field together, a novel combination. Each module keeps a context memory around a locked base; signatures $H_m$ (residual per unit setting) map settings to shared channels. The corrected residual $y_{146}$ matches no single signature and agrees with the two stored contexts' sum within noise ($\sigma=0.05$; bars at twice signature scale). The joint off-base posterior puts 0.93 on actuator and world model together, so actuator retains its context, world model recalls its trial-81 context (W marginal 0.93 stored, 0.07 new) and perception stays near base (0.00); thick frames mark MAP contexts. FCI-F (\cref{sec:model}) extends this with a hard lock and gated tracker. (b) Full run (\cref{sec:idealised}; noise 0.05): raw residuals $r_t$, per-module posterior off base, and posterior-mean settings relative to perturbation size (staggered markers separate overlapping traces). Modules return to base after washout; the single-context learner (dashed) relearns and drifts.}\label{fig:concept}
\end{figure*}

Animals adapt continuously without losing existing skills, and motor learning gives a well-characterised account of how. Kinematic and dynamic internal models are acquired independently and combined when required~\citep{krakauer1999,flanagan1999}. Errors are credited to the body or to the environment, which produces selective aftereffects~\citep{berniker2008,haith2008}. Contextual inference decides whether a stored motor memory is recalled or a new one is formed, accounting for savings and spontaneous recovery~\citep{heald2021coin}. How such contexts compose across separate components remains open~\citep{heald2023tics}.

\citet{mathis2026} argued that adaptive artificial intelligence should build on such internal models, updated by prediction errors. Agents would consist of specialist modules that remain locked while accurate, prediction errors would indicate which module to unlock, and adaptation would escalate from online correction to model revision as errors persist. The same problem arises in deployed agents built from frozen foundation models, learned dynamics and controllers, where an error may come from any module or be transient (\cref{fig:motive}a,b). When task channels underdetermine the modules, task-gradient updates spread compensation across modules by sensitivity, moving unchanged modules along with the changed one (Proposition~\ref{prop:spread}, \cref{fig:motive}c). Assigning one context to the whole learner, as in multiple-model control and switching filters~\citep{narendra1997mmac,blom1988imm}, prevents reuse of individual modules' memories (Proposition~\ref{prop:compose}). Learned adaptation modules~\citep{kumar2021rma} are bounded by their training range (\cref{sec:vla}).

We formalise this principle as \emph{factored contextual inference} (FCI), extending contextual inference from motor memory to modular agents whose modules overlap in one stream of prediction errors. FCI infers a context for each module around a locked base (\cref{fig:concept}). Each module stays locked at its base until the posterior unlocks it; a fast tracker then corrects its adapter setting online, and persistent errors commit a revised setting by recalling or creating a context. Because inference acts on low-dimensional adapters from prediction errors and clean-data calibration alone, the same probabilistic layer wraps frozen controllers, a vision-language-action (VLA) policy and a classifier without changing network weights or training on perturbation families.

The contributions are as follows.
\begin{enumerate}
  \item \textbf{Method.} We introduce FCI and FCI-F: per-module sticky Chinese-restaurant-process (CRP) memory, a joint change-set posterior from signature-weighted residuals, a locked base, gated online tracking and self-measured safeguards for learned modules (\cref{sec:problem,sec:model}).
  \item \textbf{Theory.} Instantiating identifiability conditions and Gaussian bounds for module signatures, we characterise when shared channels separate module changes, show that composing exactly known stored contexts costs trials logarithmic in repertoire size and independent of parameter dimension at a fixed separation, and bound single-error context creation (\cref{sec:theory}). In modular linear systems, the gains from factoring and memory both grow with module dimension (\cref{sec:attribution,sec:composition}).
  \item \textbf{Mechanism-by-mechanism validation.} In an idealised arm, FCI reproduces selective aftereffects, composition and spontaneous recovery (exploratory). In closed-loop LIBERO-spatial manipulation, single-switch ablations confirm the predicted roles of memory, factoring, the lock, the gate and the fast tracker, and the joint posterior deviates less than bounded independent per-module learners (\cref{sec:closedloop,sec:alternatives,sec:ablation}).
  \item \textbf{Comparisons and operating boundaries.} FCI-F leads memoryless ancestors on novel compositions, deviates less than change detection with return-to-base, and matches factorial switching with memory under a calibrated base prior within 0.10\,cm (both secondary). Around a frozen VLA policy, FCI-F is non-inferior to a tuned always-on learner and leads a learned adaptation module by 0.17--0.44 in success beyond its training range; around a frozen image classifier, FCI composes two shifts more accurately than a matched global posterior (\cref{sec:alternatives,sec:frozen}; synthesis and scope in \cref{sec:discussion,sec:conclusion}).
\end{enumerate}

%% file: figures/concept.tex
\input{figures/concept_data}%
\hyphenpenalty=10000\exhyphenpenalty=10000%
\definecolor{modP}{HTML}{2A9D5C}%
\definecolor{modA}{HTML}{D9731A}%
\definecolor{modW}{HTML}{3B63C4}%
\definecolor{modPt}{HTML}{1F7544}%
\definecolor{modAt}{HTML}{9E4E0B}%
\definecolor{modWt}{HTML}{264799}%
\definecolor{ink}{HTML}{1E242B}%
\definecolor{muted}{HTML}{5C6672}%
\definecolor{surf}{HTML}{F5F7FA}%
\definecolor{rulecol}{HTML}{D6DDE6}%
\definecolor{spotbg}{HTML}{EEF1F5}%
\definecolor{spotbd}{HTML}{CBD2DC}%
\begin{tikzpicture}[
  x=1cm, y=1cm, font=\scriptsize, >=latex, line cap=round, line join=round,
  slot/.style={draw=ink!35, fill=white, line width=0.45pt, rounded corners=1pt,
               minimum height=4.0mm, minimum width=6.8mm, inner sep=0pt, text=ink},
  base/.style={slot, fill=surf},
  newslot/.style={slot, densely dotted, minimum width=5.4mm, text=muted},
  stage/.style={font=\scriptsize\bfseries, anchor=base west, text=ink},
  head/.style={font=\scriptsize, align=center, anchor=south, inner sep=1pt, text=ink!85},
  flow/.style={->, line width=0.58pt, ink!75},
  wire/.style={line width=0.5pt, ink!50},
  val/.style={inner sep=1pt, text=ink},
  micro/.style={font=\scriptsize, inner sep=0.8pt},
  onP/.style={fill=modP, draw=modP!85!black, line width=0.45pt},
  onA/.style={fill=modA, draw=modA!85!black, line width=0.45pt},
  onW/.style={fill=modW, draw=modW!85!black, line width=0.45pt},
  off/.style={fill=white, draw=ink!40, line width=0.45pt}]
\path (0, 1.54) (17.145, -4.16);
\def\yP{0.04}\def\yA{-0.84}\def\yW{-1.72}\def\yY{-3.04}\def\yFB{-3.98}
\def\sbar{0.31}%
\def\ybar{0.62}%
\def\cw{1.71}%

\newcommand{\lockclosed}[3]{%
  \draw[#3, line width=0.6pt] (#1-0.06, #2+0.015) -- (#1-0.06, #2+0.082)
    arc[start angle=180, end angle=0, radius=0.06] -- (#1+0.06, #2+0.015);
  \fill[#3, rounded corners=0.55pt] (#1-0.092, #2-0.105) rectangle (#1+0.092, #2+0.02);
  \fill[white] (#1, #2-0.045) circle (0.02);
}
\newcommand{\lockopen}[3]{%
  \draw[#3, line width=0.6pt] (#1-0.06, #2+0.045) -- (#1-0.06, #2+0.102)
    arc[start angle=180, end angle=0, radius=0.06] -- (#1+0.06, #2+0.015);
  \draw[#3, fill=white, line width=0.6pt, rounded corners=0.55pt] (#1-0.092, #2-0.105) rectangle (#1+0.092, #2+0.02);
  \fill[#3] (#1, #2-0.045) circle (0.02);
}
\newcommand{\mdot}[3]{\path[#3] (#1, #2) circle (0.085);}
\def\dotj#1#2{\fill[ink!60] (#1, #2) circle (0.04);}

\node[font=\footnotesize\bfseries, anchor=base west, inner sep=0pt, text=ink] at (0.00, 1.38) {(a)};
\node[stage] at (0.42, 1.38) {\textcolor{muted}{1}\enspace Module context memories};
\node[stage] at (4.94, 1.38) {\textcolor{muted}{2}\enspace Signatures \& corrected residual $y_{\snapTrial}$};
\node[stage] at (10.62, 1.38) {\textcolor{muted}{3}\enspace Modules off base};
\node[stage] at (14.05, 1.38) {\textcolor{muted}{4}\enspace Inferred module state};
\foreach \xa/\xb in {0.42/4.34, 4.94/9.98, 10.62/13.52, 14.05/16.86} {
  \draw[rulecol, line width=0.55pt] (\xa, 1.25) -- (\xb, 1.25);
}

\foreach \m/\name/\c/\y in {P/perception/modP/\yP, A/actuator/modA/\yA, W/world model/modW/\yW} {
  \path[draw=rulecol!85!ink, fill=white, line width=0.45pt, rounded corners=1.5pt]
    (0.42, \y-0.235) rectangle (2.14, \y+0.235);
  \fill[\c, rounded corners=0.6pt] (0.42, \y-0.235) rectangle (0.505, \y+0.235);
  \node[anchor=center, text=ink, inner sep=0pt] (\m) at (1.32, \y) {\name};
  \draw[wire] (2.14, \y) -- (2.33, \y);
  \node[base] (\m0) at (2.68, \y) {base};
}
\node[newslot] (Pn) at (3.32, \yP) {new};
\node[slot, fill=modA!11] (A1) at (3.39, \yA) {\snapStoredA};
\node[newslot] (An) at (4.03, \yA) {new};
\node[slot, fill=modW!11] (W1) at (3.39, \yW) {\snapStoredW};
\node[newslot] (Wn) at (4.03, \yW) {new};
\fill[modP!10] (P0.south west) rectangle (P0.north east);
\node[text=ink, inner sep=0pt] at (P0) {\textbf{base}};
\draw[line width=1.1pt, modP!85!black, rounded corners=1pt] (P0.south west) rectangle (P0.north east);
\draw[line width=1.1pt, modA!90!black, rounded corners=1pt] (A1.south west) rectangle (A1.north east);
\draw[line width=1.1pt, modW!90!black, rounded corners=1pt] (W1.south west) rectangle (W1.north east);
\node[micro, anchor=north, text=muted] at ([yshift=-0.8pt]A1.south) {from $t=\snapCreatedA$};
\node[micro, anchor=north, text=muted] at ([yshift=-0.8pt]W1.south) {from $t=\snapCreatedW$};
\foreach \c/\y/\lab/\from in {modP/\yP/H_P/Pn, modA/\yA/H_A/An, modW/\yW/H_W/Wn} {
  \draw[->, line width=0.62pt, \c] (\from.east) ++(0.06, 0) -- (4.89, \y);
  \node[val, anchor=south] at (4.60, \y+0.03) {$\lab$};
}

\foreach \name [count=\i] in {launch\\direction, vision $-$\\proprioception, path\\curvature} {
  \pgfmathsetmacro\bx{4.94 + \cw*(\i - 1)}
  \fill[surf, rounded corners=1.2pt] (\bx, 1.18) rectangle (\bx+1.62, -2.26);
  \node[head] at (\bx+0.81, 0.54) {\name};
}
\def\sigrow#1#2#3{%
  \draw[rulecol!75!ink, line width=0.38pt] (4.94, #2) -- (9.98, #2);
  \foreach \v/\s [count=\i] in #3 {
    \pgfmathsetmacro\bx{4.94 + \cw*(\i - 1)}
    \pgfmathtruncatemacro\drawbar{abs(\v)>0.005}
    \ifnum\drawbar=1
      \fill[#1] (\bx+0.24, #2) rectangle (\bx+0.68, #2+\sbar*\v);
    \fi
    \pgfmathtruncatemacro\showlab{abs(\v)>0.06}
    \ifnum\showlab=1
      \node[val, anchor=west] at (\bx+0.73, #2+0.5*\sbar*\v) {\s};
    \fi
  }}
\sigrow{modP}{\yP}{\snapHP}
\sigrow{modA}{\yA}{\snapHA}
\sigrow{modW}{\yW}{\snapHW}

\path[draw=spotbd, fill=spotbg, line width=0.5pt, rounded corners=2pt]
  (0.42, -2.38) rectangle (9.98, -3.60);
\fill[ink, rounded corners=0.6pt] (0.42, -2.38) rectangle (0.505, -3.60);
\foreach \i in {1, 2, 3} {
  \pgfmathsetmacro\bx{4.94 + \cw*(\i - 1)}
  \fill[white, opacity=0.58, rounded corners=1pt] (\bx+0.03, -2.44) rectangle (\bx+1.59, -3.54);
}
\draw[ink!35, line width=0.4pt] (4.94, \yY) -- (9.98, \yY);
\foreach \v/\s [count=\i] in \snapY {
  \pgfmathsetmacro\bx{4.94 + \cw*(\i - 1)}
  \fill[ink] (\bx+0.13, \yY) rectangle (\bx+0.49, \yY+\ybar*\v);
  \pgfmathtruncatemacro\show{abs(\v)>0.06}
  \ifnum\show=1
    \node[micro, anchor=south, text=ink] at (\bx+0.31, \yY+\ybar*\v+0.02) {\textbf{\s}};
    \node[micro, text=muted] at (\bx+0.67, \yY+0.10) {$\approx$};
  \fi
}
\foreach \v/\s [count=\i] in \snapCA {
  \pgfmathsetmacro\bx{4.94 + \cw*(\i - 1)}
  \pgfmathtruncatemacro\drawbar{abs(\v)>0.005}
  \ifnum\drawbar=1
    \fill[modA] (\bx+0.83, \yY) rectangle (\bx+1.10, \yY+\ybar*\v);
  \fi
  \pgfmathtruncatemacro\show{abs(\v)>0.06}
  \ifnum\show=1
    \pgfmathtruncatemacro\neg{\v<0}
    \ifnum\neg=1
      \node[micro, anchor=north, text=modAt] at (\bx+0.965, \yY+\ybar*\v-0.02) {\s};
    \else
      \node[micro, anchor=south, text=modAt] at (\bx+0.965, \yY+\ybar*\v+0.02) {\s};
    \fi
  \fi
}
\foreach \v/\s [count=\i] in \snapCW {
  \pgfmathsetmacro\bx{4.94 + \cw*(\i - 1)}
  \pgfmathtruncatemacro\drawbar{abs(\v)>0.005}
  \ifnum\drawbar=1
    \fill[modW] (\bx+1.17, \yY) rectangle (\bx+1.44, \yY+\ybar*\v);
  \fi
  \pgfmathtruncatemacro\show{abs(\v)>0.06}
  \ifnum\show=1
    \node[micro, anchor=south, text=modWt] at (\bx+1.305, \yY+\ybar*\v+0.02) {$+$\s};
  \fi
}
\node[anchor=west, align=left, inner sep=1pt, text=ink] at (0.62, -2.72)
  {\textbf{Trial \snapTrial\ corrected $y_{\snapTrial}$} (dark)};
\node[anchor=west, align=left, inner sep=1pt, text=muted] at (0.62, -3.08)
  {explained by \textcolor{modAt}{\textbf{$\snapStoredA\,H_A$}} $+$ \textcolor{modWt}{\textbf{$\snapStoredW\,H_W$}}};
\node[anchor=west, align=left, inner sep=1pt, text=muted] at (0.62, -3.39)
  {\emph{curvature: pred.\ $+\snapPredCurv$, obs.\ $+\snapObsCurv$}};

\def\xbus{10.28}
\foreach \y in {\yP, \yA, \yW, \yY} { \draw[wire] (9.98, \y) -- (\xbus, \y); }
\draw[wire] (\xbus, \yP) -- (\xbus, \yY);
\draw[flow] (\xbus, \yA) -- (10.60, \yA);
\node[head] at (12.07, 0.56) {joint posterior $P(\text{off base}\mid\mathcal{D}_{\snapTrial})$};
\draw[rulecol!85!ink, fill=white, line width=0.5pt, rounded corners=2pt] (10.62, 0.48) rectangle (13.52, -2.02);
\fill[spotbg, rounded corners=1pt] (10.67, 0.14) rectangle (13.47, -0.22);
\node[micro, text=modPt] at (10.89, 0.30) {\textbf{P}};
\node[micro, text=modAt] at (11.15, 0.30) {\textbf{A}};
\node[micro, text=modWt] at (11.41, 0.30) {\textbf{W}};
\foreach \y/\p/\mp/\ma/\mw/\bold in {-0.04/\snapSetAW/off/onA/onW/1, -0.58/\snapSetPAW/onP/onA/onW/0, -1.12/\snapSetA/off/onA/off/0} {
  \mdot{10.89}{\y}{\mp}\mdot{11.15}{\y}{\ma}\mdot{11.41}{\y}{\mw}
  \fill[ink] (11.67, \y-0.082) rectangle (11.67+1.11*\p, \y+0.082);
  \draw[rulecol!85!ink, line width=0.35pt] (11.67, \y-0.082) rectangle (12.78, \y+0.082);
  \ifnum\bold=1
    \node[val, anchor=west] at (12.84, \y) {\textbf{\p}};
  \else
    \node[val, anchor=west, text=muted] at (12.84, \y) {\p};
  \fi
}
\node[val, anchor=west, text=muted] at (10.77, -1.68) {others};
\draw[rulecol!85!ink, line width=0.35pt] (11.67, -1.762) rectangle (12.78, -1.598);
\node[val, anchor=west, text=muted] at (12.84, -1.68) {\snapSetOther};

\draw[rulecol!85!ink, fill=white, line width=0.45pt, rounded corners=2pt] (10.62, -2.38) rectangle (13.52, -3.60);
\node[micro, anchor=north, text=ink] at (12.07, -2.43) {\textbf{composition} (A $\times$ W)};
\node[micro, text=modWt] at (12.02, -2.78) {base};
\node[micro, text=modWt] at (12.92, -2.78) {\snapStoredW};
\node[micro, anchor=east, text=modAt] at (11.50, -3.06) {base};
\node[micro, anchor=east, text=modAt] at (11.50, -3.40) {\snapStoredA};
\foreach \x/\y in {12.02/-3.06, 12.92/-3.06, 12.02/-3.40} {
  \node[draw=rulecol, fill=surf, line width=0.35pt, rounded corners=1pt,
        minimum width=8.4mm, minimum height=3.1mm, inner sep=0pt, text=muted] at (\x, \y) {met};
}
\node[draw=ink, fill=ink, line width=0.6pt, rounded corners=1pt,
      minimum width=8.4mm, minimum height=3.1mm, inner sep=0pt, text=white] at (12.92, -3.40) {\textbf{new}};

\def\xsp{13.78}\def\xcol{17.04}
\draw[wire] (13.52, \yA) -- (\xsp, \yA);
\draw[wire] (\xsp, \yP) -- (\xsp, \yW);
\dotj{\xsp}{\yA}
\foreach \y in {\yP, \yA, \yW} { \draw[flow] (\xsp, \y) -- (14.04, \y); }

\fill[modW!7, rounded corners=1.5pt] (14.06, \yW-0.31) rectangle (16.84, \yW+0.31);
\lockclosed{14.25}{\yP}{modP!90!black}
\node[anchor=west, inner sep=1pt, text=ink] (decP) at (14.44, \yP) {\textcolor{modPt}{\textbf{base}} (MAP; $\approx 0$)};
\lockopen{14.25}{\yA}{modA!95!black}
\node[anchor=west, inner sep=1pt, text=ink] (decA) at (14.44, \yA) {retains stored \textbf{\snapStoredA}};
\lockopen{14.25}{\yW}{modW!95!black}
\node[anchor=west, align=left, inner sep=1pt, text=ink] (decW) at (14.44, \yW)
  {\textcolor{modWt}{\textbf{recalls \snapStoredW}}\\stored \snapMassStored, new \snapMassNew};

\draw[ink!35, densely dotted, fill=surf, line width=0.55pt, rounded corners=2pt]
  (14.05, -2.38) rectangle (16.86, -3.60);
\node[anchor=north, font=\scriptsize\bfseries, text=ink!80] at (15.455, -2.47) {FCI-F extension};
\draw[rulecol, line width=0.4pt] (14.22, -2.81) -- (16.69, -2.81);
\node[align=center, text=muted, inner sep=1pt] at (15.455, -3.19)
  {hard lock \& tracker $\xi_m$\\$\bar\theta_m=\theta^c_m+\xi_m$};

\draw[wire] (decP.east) ++(0.12, 0) -- (\xcol, \yP);
\draw[wire] (decA.east) ++(0.12, 0) -- (\xcol, \yA);
\draw[wire] (16.84, \yW) -- (\xcol, \yW);
\draw[wire] (\xcol, \yP) -- (\xcol, \yW);
\dotj{\xcol}{\yA}
\draw[->, dashed, line width=0.58pt, muted] (\xcol, \yW) -- (\xcol, \yFB) -- (0.14, \yFB) -- (0.14, \yW) -- (0.42, \yW);
\draw[->, dashed, line width=0.58pt, muted] (0.14, \yW) -- (0.14, \yA) -- (0.42, \yA);
\draw[->, dashed, line width=0.58pt, muted] (0.14, \yA) -- (0.14, \yP) -- (0.42, \yP);
\node[draw=rulecol!90!ink, fill=white, line width=0.45pt, rounded corners=2pt,
      inner xsep=5pt, inner ysep=1.5pt, text=ink] at (8.58, \yFB)
  {\textbf{FCI posterior mean at $t=\snapNextTrial$:} perception \snapNextP\ (base), actuator \snapNextA, world model \snapNextW\ (true: $0$, \snapSize, \snapSize)};
\end{tikzpicture}%

%% file: sections/02_related.tex
\section{Related work}\label{sec:related}
FCI connects contextual motor memory, Bayesian fault isolation and deployment-time adaptation of neural systems (further work in \cref{app:morerelated}; prefix S denotes supplementary items).

\paragraph{Motor learning} The contextual inference (COIN) model~\citep{heald2021coin,heald2023tics} infers a single context with a sticky hierarchical Dirichlet-process prior~\citep{fox2011sticky}, context-dependent transitions, sensory cues and a drifting state per context; FCI factors a simpler sticky CRP over the agent's modules and adds a locked base. MOSAIC~\citep{wolpert1998mpfim,haruno2001mosaic} assigns responsibility to whole controller pairs. Humans combine memories under implicit contextual inference and select one under explicit inference~\citep{naik2026}, as FCI expresses a posterior or commits to a context. A cerebellar population-coding model reproduces several contextual effects without context-dependent memory~\citep{wang2025ivry}. Within one context, fast and slow processes account for savings and spontaneous recovery~\citep{smith2006}; FCI-F's tracker acts as the fast process, and stored contexts carry what persists.

\paragraph{Fault detection and isolation} Rao--Blackwellised particle filters over discrete fault modes~\citep{defreitas2002,chen2000mkf} are the ancestors of our engine, structured residuals give the classical isolability condition~\citep{gertler1998}, and generalised-likelihood-ratio detection~\citep{willsky1976glr}, interacting multiple-model filtering~\citep{blom1988imm} and multiple-model control~\citep{narendra1997mmac} detect or select whole-system modes. Fault detection for robot manipulators is reviewed in~\citep{french2026review}, and fault diagnosis based on transfer learning in~\citep{chen2024fdtransfer}. Factorial hidden Markov models~\citep{ghahramani1997fhmm} and factorial switching linear dynamical systems~\citep{quinn2009fslds} infer several discrete chains from one signal, and sticky nonparametric switching models~\citep{fox2011sticky} learn regimes open-endedly and keep their parameters for one process. Where classical fault banks assume fixed fault modes, FCI creates and recalls contexts online; where prior switching models learn unstructured regimes, FCI factors them over the agent's modules through signature-weighted residuals (\cref{tab:related}). Without its lock, commitment and tracker, the filter reduces to a factorial switching linear-Gaussian model with a sticky CRP per chain and Rao--Blackwellised inference. What FCI adds is coupling that inference to frozen modules with a protected base, gated fast correction and self-measured safeguards for learned components.

\paragraph{Continual learning} Continual learners protect acquired knowledge by regularisation, parameter isolation or replay~\citep{wang2024clsurvey}. Task-free variants create Dirichlet-process experts for new data~\citep{lee2020cndpm} or detect unannounced task boundaries and reappearing tasks from out-of-distribution scores~\citep{zhu2025clutab}, and dynamic expansion models add mixture components by the novelty of a task~\citep{ye2025growing}. Prompt pools retrieve prompts by learned keys~\citep{wang2022l2p}, and adapters trained for known tasks can be fused~\citep{pfeiffer2021adapterfusion,huang2024lorahub}; they select or weight modules from inputs or labelled examples, which sets them apart from the baselines here (\cref{app:related}). Like parameter isolation, FCI keeps base weights untouched while inferring which module changed and which low-dimensional setting applies.

\paragraph{Factored and context-based adaptation} Change factors in reinforcement learning~\citep{huang2022adarl} and disentangled multi-context meta-learning~\citep{kim2025dmcm} factor change by task or environment variables learned offline; FCI factors by the agent's own architecture and infers discrete contexts online. Compositional Shift Algebra~\citep{hang2026csa} composes per-module shift operators but takes the shifted modules from an oracle mask or few-shot probes, whereas FCI infers them online. Global context mixtures~\citep{nagabandi2019mole}, online clustering of dynamics into contexts~\citep{zhang2024dacorl}, latent task inference in nonstationary environments~\citep{bing2024tigr}, Bayesian policy reuse, which selects a stored policy by an inferred task belief~\citep{liu2024bpr}, and test-time memories~\citep{ramji2026} infer, retrieve or create contexts for the whole learner, and switching models~\citep{balsells2024switching,yiu2026ihmm} infer the regimes of one latent process.

\paragraph{Deployment-time adaptation of robot policies} Test-time adaptation of visuomotor policies, including vision-language-action models~\citep{ma2026vla}, fixes \emph{where} to adapt by design~\citep{lee2026salt}, adapts one global latent~\citep{zhang2026selfvla,li2026scout} or retrieves memories around a frozen base~\citep{singh2026cfam}; nominal-calibrated gates~\citep{lee2026salt} and conservative residual adaptation~\citep{jayasinghe2026cerebellar} answer \emph{when}. Selective test-time adaptation routes updates to the shifted modality~\citep{chen2025selective}, and surgical fine-tuning~\citep{lee2023surgical} selects the layer offline. Context-based meta-reinforcement learning structures task representations and augments data for out-of-distribution tasks~\citep{li2026lvdes}, and a hexapod expanding a sensorimotor world model from prediction errors recognises leg paralysis and recovery~\citep{szadkowski2025gait}. Adapter audits~\citep{li2026audit} treat not adapting as an action; FCI's locked base makes it the default.

\paragraph{Test-time adaptation of classifiers} Test-time adaptation updates a classifier without labels~\citep{wang2021tent}, including over continually changing~\citep{wang2022cotta} and recurring~\citep{hoang2024petta,zhang2025dpcore} domains; in overparameterised linear models its performance depends on the trade-off between the pretrained model and the adaptation algorithm~\citep{zhang2026tap}. Label-shift corrections re-weight its outputs by estimated class priors~\citep{saerens2002}. Modular continual learners compose stored modules for unseen combinations of tasks~\citep{valkov2024picle}.

%% file: sections/03_problem.tex
\section{Problem formulation}\label{sec:problem}

A deployed agent consists of $M$ modules, for example perception, actuator and world model. Module $m$ has adapter parameters $\theta_m\in\R^{p_m}$ (its \emph{setting}), set to $0$ in its pre-deployment base. Each module produces at least one prediction that can be checked against an observable signal (perception, for example, predicts the hand position that proprioception will report); these prediction-error \emph{channels} can separate its errors from errors elsewhere, under the conditions of \cref{sec:theory}. The residuals of the channels available on trial $t$ are stacked in $r_t\in\R^{D_t}$. To first order,
\begin{equation}
\begin{aligned}
r_t&=\textstyle\sum_{m=1}^M H_{m,t}\big(\theta_{m,c_{m,t}}-\bar\theta_{m,t}\big)+\varepsilon_t,\\
\varepsilon_t&\sim(1-\eta)\,\N(0,R)+\eta\,\N(0,\lambda R),
\end{aligned}\label{eq:obs}
\end{equation}
where $c_{m,t}$ is the latent \emph{context} of module $m$ (context 1 is its base), $\bar\theta_{m,t}$ the setting the agent currently expresses, the \emph{signature} $H_{m,t}\in\R^{D_t\times p_m}$ the sensitivity of the channels to module $m$ (which may depend on state and action), $\theta_{m,c}$ the setting required by context $c$, $R$ the channel noise covariance (restricted to the $D_t$ active channels on trial $t$), and the outlier component (rate $\eta$, scale $\lambda$) absorbs transient errors.
\begin{assumption}[Additive separability]\label{as:additive}
To first order, module mismatches add in residual space, as in \eqref{eq:obs}.
\end{assumption}
\noindent Because the agent knows what it expressed, it works with the compensation-corrected signal $y_t=r_t+\sum_m H_{m,t}\bar\theta_{m,t}=\sum_m H_{m,t}\theta_{m,c_{m,t}}+\varepsilon_t$, which decouples inference from its own compensation under Assumption~\ref{as:additive} if $H_{m,t}$ describes every path by which the expressed setting reaches the channels; a channel that also sees the agent's correction another way keeps part of it (\cref{sec:frozen}).

Without being told when or where a change occurs, the agent has to decide on every trial (i)~which modules have left their contexts, (ii)~whether each has returned to a context met before or entered a new one, and (iii)~whether an error is transient and should leave settings and memory untouched. The goal is to hold unchanged modules at their current settings (especially their base) and to reach the setting a changed module needs within a few trials, including for context combinations never seen together.

%% file: sections/04_method.tex
\section{Factored contextual inference}\label{sec:model}

FCI answers the three questions of \cref{sec:problem} with one probabilistic model (\cref{fig:concept}a).

\subsection{Factored context prior and joint inference}\label{sec:prior}\label{sec:inference}
Each module follows an independent sticky Chinese-restaurant process (CRP). Given $c_{m,t-1}$, entry counts $n_{m,k}$ ($n_{m,1}=1$ for the base) and $N_m=\sum_{j\neq c_{m,t-1}}n_{m,j}$,
\begin{equation}
P(c_{m,t}=k\mid c_{m,<t})=
\begin{cases}
1-\rho_m, & k=c_{m,t-1},\\
\frac{\rho_m n_{m,k}}{N_m+\alpha_m}, & k\neq c_{m,t-1},\\
\frac{\rho_m\alpha_m}{N_m+\alpha_m}, & k=\new,
\end{cases}\label{eq:crp}
\end{equation}
with switch probability $\rho_m$, concentration $\alpha_m$ and $\theta_{m,\new}\sim\N(0,\Sigma_m^{\new})$. In practice we enumerate change sets $\cS_t=\{m:c_{m,t}\neq c_{m,t-1}\}$ with $|\cS_t|\le2$ and renormalise $\prod_m P(c_{m,t}\mid c_{m,<t})$. Optionally, an active context drifts or carries an inferred drift class (\cref{tab:ablations}). With $M=1$, FCI reduces to a cue-free COIN-like learner. Sharing one context across all modules gives the \emph{global} baseline (switching at $\rho$, or \emph{matched} at $1-(1-\rho)^M$), whereas one drifting context per module without memory gives an always-on Kalman learner (\emph{single-context}).

Under Assumption~\ref{as:additive}, inference uses Rao--Blackwellised sequential Monte Carlo ($N_p$ particles). Particle $i$ holds a joint context assignment and Gaussian $(\mu^{(i)},P^{(i)})$ over its created contexts. For each enumerated pair $(c_t,o_t)$ with outlier state $o_t\in\{0,1\}$ ($P(o_t=1)=\eta$), with stacked signature $H_t=[H_{1,t},\dots,H_{M,t}]$, setting $\hat y_t^{(i)}(c_t)=H_t\mu_{t|t-1}^{(i)}(c_t)$ and $S_t^{(i)}(c_t,o_t)=H_tP_{t|t-1}^{(i)}(c_t)H_t^\top+\lambda^{o_t}R$ yields the Kalman predictive
\begin{equation}
p(y_t\mid c_t,o_t,\cD_{t-1}^{(i)})=\N\!\big(y_t;\,\hat y_t^{(i)}(c_t),\,S_t^{(i)}(c_t,o_t)\big).\label{eq:pred}
\end{equation}
Particle $i$'s weight is multiplied by $Z_t^{(i)}=\sum_{c_t,o_t}P(c_t\mid c_{<t}^{(i)})P(o_t)\,p(y_t\mid c_t,o_t,\cD_{t-1}^{(i)})$, one pair $(c_t^{(i)},o_t^{(i)})$ is drawn from this local posterior, and active contexts receive a conjugate Kalman update. Systematic resampling runs when $(\sum_i w_i^2)^{-1}<N_p/2$, and every 5 trials contexts within Mahalanobis distance $\sqrt{p_m}$ of a locked base or each other are folded or precision-merged (\cref{app:engine}).

\subsection{Decision rule}\label{sec:decision}
An action $a$ that pays off under hypothesis $\mathcal{H}_a$ (gain $G_a$, harm $L_a$, cost $C_a$) has positive expected value iff $P(\mathcal{H}_a\mid\cD_t)>\tau_a=(L_a+C_a)/(G_a+L_a)$. This sets the form of the retrieval and creation thresholds $\tau_{\mathrm{ret}}$ and $\tau_{\mathrm{create}}(m)$. The base is \emph{locked} at $0$ and never updated. Once the threshold is met, the agent \emph{commits} to that context's setting instead of expressing the posterior mean on every trial; Lemma~\ref{lem:persist} (supplementary material) bounds single-error context creation. In the experiments $\tau_{\mathrm{ret}}=\tau_{\mathrm{create}}=0.8$, fixed in advance or selected on development seeds (\cref{tab:provenance}); an optional value-of-information probe or abstention rule is explored in the idealised arm (\cref{app:probing}).

\subsection{Gated fast correction (FCI-F)}\label{sec:fcif}
FCI-F adds gated online correction under the lock and expresses $\bar\theta_t=\theta^c_t+\xi_t$ (Algorithm~\ref{alg:trial}). Module $m$ unlocks while committed off base or while its off-base posterior $1-\pi_m(\text{base})\ge\tau$ (activation threshold). On unlocked modules $\mathcal{U}_t$, a Kalman tracker (random-walk variance $q$) predicts $P_\xi^-=P_\xi+qI$, computes the outlier probability $p_{\mathrm{out},t}$ of $e_t=y_t-H_t(\theta^c_t+\xi_{t-1})$ under predictive covariances $H_{\mathcal{U}_t,t}P_\xi^-H_{\mathcal{U}_t,t}^\top+\lambda^{o_t}R$ ($o_t\in\{0,1\}$), and updates $\xi_t$ with moment-matched covariance $\tilde R_t=((1-p_{\mathrm{out},t})+p_{\mathrm{out},t}\lambda)R$ (zeroing cross-module blocks in the per-module variant). Resetting $\xi_m$ whenever a commitment changes or a module relocks leaves memory and attribution to FCI. With $|\cS_t|\le2$ and at most $\bar K$ stored contexts per module, enumerating $O(M^2\bar K^2)$ candidates per particle costs $O(N_pM^2\bar K^2(Dp^2+D^3))$ operations per trial ($p=\sum_m p_m$, $D$ channels; timing in \cref{sec:discussion,app:scaling}).

\begin{algorithm}[t]
\caption{One trial of FCI-F}\label{alg:trial}
\footnotesize
\begin{algorithmic}[1]
\REQUIRE residuals $r_t$, signatures $H_t$, committed $\theta^{c}$, tracker $\xi$, particles
\STATE $y_t\leftarrow r_t+H_t(\theta^{c}+\xi)$ \hfill (compensation-corrected signal)
\FOR{each particle $i=1,\dots,N_p$}
\STATE enumerate $|\cS|\le2$ change sets with sticky-CRP prior \eqref{eq:crp} and $\N(0,\Sigma^{\new}_m)$
\STATE score \eqref{eq:pred} for $o_t\in\{0,1\}$; $w_i\leftarrow w_i Z_t^{(i)}$; draw $(c_t^{(i)},o_t^{(i)})$; Kalman-update active contexts
\ENDFOR
\STATE normalise $w$; resample if $(\sum_i w_i^2)^{-1}<N_p/2$; every 5 trials merge/fold within $\sqrt{p_m}$
\FOR{each module $m$, with context masses $\pi_m$ and mean $\hat\theta_m$}
\STATE commit $\theta^{c}_m\leftarrow\hat\theta_m$ if a validated context (5 confident trials; base validated) has mass $\ge\tau_{\mathrm{ret}}$, or mass $\ge\tau_{\mathrm{create}}$ stays off validated contexts for $k$ trials
\STATE unlock if off base or $1-\pi_m(\text{base})\ge\tau$; reset $\xi_m$ on commitment change or lock
\ENDFOR
\STATE outlier-robust Kalman update ($q,\tilde R_t$) of $\xi$ on unlocked modules; \textbf{return} $\theta^{c}+\xi$
\end{algorithmic}
\end{algorithm}

\subsection{Safeguards for learned modules and realistic data}\label{sec:safeguards}\label{sec:selfmeasure}
When modules are learned, their signatures are not known: the agent estimates $H(\theta)$ by self-calibration, applying small random adapter settings on unperturbed data, and uses three safeguards that it measures itself (\cref{app:arm-protocol}). (i)~\emph{Observable directions:} only eigen-directions of $\E[H^\top H]$ above 25\% of the largest of their module are adapted, since a poorly observed direction would otherwise drift. (ii)~\emph{Trust region with validated jumps:} the per-trial change of a setting is capped, and jumps into validated contexts (Algorithm~\ref{alg:trial}) are exempt, so retrieval stays one-shot. (iii)~\emph{Self-model error budget:} the likelihood noise is $R=(\sigma^2+\kappa^2)I$, with $\sigma$ the sensor noise and $\kappa$ the error of the agent's linear self-model, measured at the scale of one trust-region step; sensor noise alone would split one change into several similar contexts.

On robot data (\cref{sec:setup}), four further corrections are calibrated on clean episodes (\cref{fig:robot,tab:provenance}), (a)--(c) for all learners and (d) for context-memory learners: (a)~phase zero points and noise scales known online; (b)~a long-run inflation factor for perception noise; (c)~a scale mixture for contact bursts fitted on dynamics channels and applied to all; and (d)~a \emph{persistence window} (Algorithm~\ref{alg:trial}) that expresses a new setting only after $k$ trials (one above the 95th percentile of clean burst lengths), since Lemma~\ref{lem:persist}'s precondition does not hold there.

%% file: sections/05_theory.tex
\section{Theoretical analysis}\label{sec:theory}

The lock--unlock principle rests on three intuitions: the module to unlock can be read from prediction errors, recombining known internal models is inexpensive, and a single error should not create a memory. We state when each holds; the third statement, Lemma~\ref{lem:persist}, is in the supplementary material. Proposition~\ref{prop:ident}, Corollaries~\ref{cor:design} and~\ref{cor:sparse} and Proposition~\ref{prop:spread} instantiate known results (Bayesian model selection, fault isolability, 1-sparse uniqueness, the minimum-norm bias of gradient flow) for module signatures; Proposition~\ref{prop:compose} and Lemma~\ref{lem:persist} apply standard Gaussian bounds to this setting. The assumptions are idealised; on LIBERO data the agent measures its own departures from them (\cref{sec:safeguards}). Proofs are in \cref{app:proofs}. Throughout, $V_\cS=\col(H_\cS)$ is the signature subspace of a change set $\cS$ and $k_\cS=\dim V_\cS$.

\begin{assumption}[Linear-Gaussian persistent change]\label{as:lg}
From a change point onwards, $\cS_t\equiv\cS^*$ and $y_t=H_{\cS^*}\delta^*_{\cS^*}+\varepsilon_t$ with $\varepsilon_t\stackrel{\text{iid}}{\sim}\N(0,R)$, $R\succ0$, fixed design $H$, no outliers. Each hypothesis $\cS$ places a prior $\delta_\cS\sim\N(0,\Sigma_\cS)$, $\Sigma_\cS\succ0$, and $\pi(\cS)>0$. The true $\delta^*$ is generic (drawn from a density).
\end{assumption}

\begin{proposition}[Identifiability]\label{prop:ident}
Under Assumption~\ref{as:lg}, let $\mu^*=H_{\cS^*}\delta^*$, let $d_R(\mu,V)^2=\min_{v\in V}(\mu-v)^\top R^{-1}(\mu-v)$, and let $\cD_T$ be $T$ trials. Almost surely in $\delta^*$:
\begin{enumerate}[label=(\alph*)]
\item if $V_{\cS^*}\not\subseteq V_\cS$: $\log\frac{P(\cS\mid\cD_T)}{P(\cS^*\mid\cD_T)}=-\tfrac{T}{2}\,d_R(\mu^*,V_\cS)^2+O_p(\sqrt T)$ (exponential elimination);
\item if $V_{\cS^*}\subsetneq V_\cS$: the log-ratio is $-\tfrac12(k_\cS-k_{\cS^*})\log T+O_p(1)$ (polynomial elimination);
\item if $V_\cS=V_{\cS^*}$: the ratio converges to a finite positive constant.
\end{enumerate}
Hence $P(\cS^*\mid\cD_T)\to1$ in probability if and only if no $\cS\neq\cS^*$ has $V_\cS=V_{\cS^*}$.
\end{proposition}

\begin{corollary}[Design for identifiability]\label{cor:design}
If $H_m\neq0$ for all $m$ and $\rank H=\sum_m\rank H_m$, every change set is identifiable. If some $V_j\subseteq\sum_{m\neq j}V_m$, two change sets share a subspace.
\end{corollary}
\noindent Channels or probes are added until the condition holds~\citep{krysander2008sensor,campbell2004auxiliary}; for state-dependent designs, the stacked design over a window plays the analogous role empirically (\cref{sec:attribution}). When two change sets share a subspace (case c), FCI's posterior plateaus, which licenses \texttt{probe} or \texttt{abstain}.

\begin{corollary}[Sparse attribution with fewer channels than modules]\label{cor:sparse}
Let every module be one-dimensional with signature column $h_m\neq0$. Every single-module change set is identifiable iff the columns are pairwise non-collinear, which needs only $D\ge2$ channels for any $M$. If $D<M$, a learner whose estimate lies in $\mathrm{range}(\Lambda H^\top)$, for per-module rates $\Lambda$, generically assigns compensation to unchanged modules (for example the gradient learner of Proposition~\ref{prop:spread} or a single Gaussian context).
\end{corollary}

\begin{proposition}[Outcome-driven learners spread compensation]\label{prop:spread}
Let a learner adapt all module parameters by gradient flow on $\tfrac12\|y-H_{\mathrm{obs}}\hat\theta\|_W^2$ ($W\succ0$, noiseless $y=\mu^*\in\col(H_{\mathrm{obs}})$), with per-module learning rates $\Lambda=\mathrm{diag}(\nu_m I_{p_m})$, $\nu_m>0$, from $\hat\theta(0)=0$, where $H_{\mathrm{obs}}$ holds only the channels in its loss. Then $\hat\theta(\infty)=\Lambda H_{\mathrm{obs}}^\top(H_{\mathrm{obs}}\Lambda H_{\mathrm{obs}}^\top)^{+}\mu^*$. The task residual vanishes. When the observed channels underdetermine the parameters ($\rank H_{\mathrm{obs}}<\sum_m p_m$), every module $j\notin\cS^*$ that shares observed channels with the perturbed modules is generically changed. Under any other design that reads module $j$ alone, this shows up as a module-selective aftereffect.
\end{proposition}
\noindent Compensation therefore distributes according to learning rates and sensitivities rather than the location of the change, as seen in competing learners in human adaptation~\citep{albert2022}. A gradient learner using \emph{all} module-specific channels that satisfy Corollary~\ref{cor:design} also recovers $\delta^*$; FCI's localisation advantage lies with outcome-only channels or fewer informative channels than parameters (Corollary~\ref{cor:sparse}), and its memory and persistence hold throughout.

\begin{proposition}[Composition: identification versus estimation]\label{prop:compose}
Under Gaussian noise $\varepsilon_t\stackrel{\text{iid}}{\sim}\N(0,R)$ ($\eta=0$) and exogenous designs $H_t$ with at most $D$ channels, let each module $m$ have $K_m$ stored contexts with known parameters, and let the truth be an unseen joint context $c^*$ of stored components. Assume persistent excitation: $\sum_{t\le T}\|H_t(\theta_c-\theta_{c^*})\|^2_{R^{-1}}\ge\gamma T$ for every stored $c\neq c^*$. Let $K_{\mathrm{tot}}=\prod_m K_m$ and use uniform priors.
\begin{enumerate}[label=(\alph*)]
\item A factored learner errs with probability at most $(K_{\mathrm{tot}}-1)e^{-\gamma T/8}$ after $T$ trials (non-asymptotic). Hence $T\ge 8\gamma^{-1}\log(K_{\mathrm{tot}}/\beta)$ trials suffice for error $\beta$, logarithmic in the repertoire and independent of parameter dimension.
\item A global learner has no stored joint context equal to $c^*$, so it must estimate a new one; the bound concerns that new-context branch (its mixture over stored contexts expresses $c^*$ only partially, \cref{app:theory-extra}). With prior $\N(0,s_0^2I_p)$, $p=\sum_m p_m$, its Bayes risk is at least $s_0^2(p-DT)_+$, so low error requires about $p/D$ trials.
\end{enumerate}
\end{proposition}
\noindent Under FCI's sticky-CRP prior instead of a uniform one, each term of (a) gains a factor $\sqrt{\pi(c)/\pi(c^*)}$, which adds $\tfrac12\log(\pi_{\max}/\pi(c^*))$ to the logarithm (\cref{app:proofs}); new-context hypotheses and the particle approximation lie outside the proposition. Proposition~\ref{prop:compose} bounds the error in the parameters. A task needs only their projection on the current design $H_t$; when $H_t$ changes slowly between trials (a low \emph{turnover of states}), an estimator can track that projection and the advantage of identification shrinks (\cref{sec:composition}). \cref{app:theory-extra} gives a behavioural compensation-fraction test.

\noindent A single outlier creates a context only with bounded probability (Lemma~\ref{lem:persist}, \cref{app:proofs}), but a large spike aligned with a module's signature can still trigger one. Both the idealised arm and LIBERO (\cref{sec:setup}) fall outside the lemma's sufficient precondition, so the measured persistence window (\cref{sec:safeguards}) takes its place. Retrieval is asymmetric: the single-trial evidence for a stored context with mean $\mu_k$ grows like $\exp(\|\mu_k\|^2_{R^{-1}}/2\lambda)$, so large familiar perturbations can be recalled in one trial whereas novel ones need several; only repeated errors create a context, as \citet{mathis2026} proposed for revising internal models.

%% file: sections/06_experiments.tex
\section{Experiments}\label{sec:experiments}

Six settings test FCI, from linear systems to a VLA and classifier.

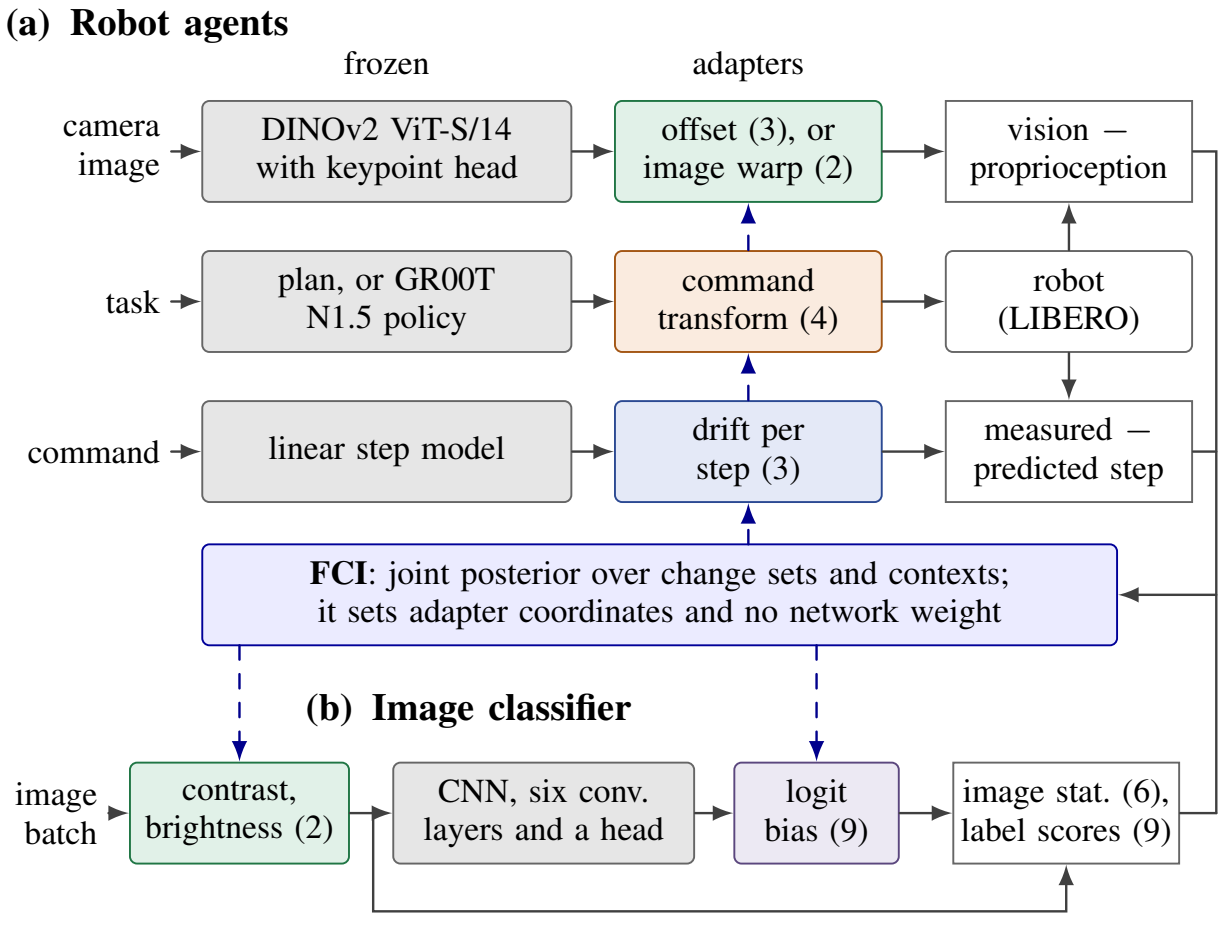
\begin{figure}[t]
\centering
\resizebox{0.93\columnwidth}{!}{\input{figures/agents}}
\caption{FCI is placed around frozen networks and sets only low-dimensional adapters. (a) The robot agents (22\,M parameters in the frozen DINOv2 ViT-S/14; policy: \cref{sec:vla}); raw adapter coordinates in parentheses. (b) The image classifier of \cref{sec:image} (0.65\,M parameters), with a photometric input adapter and a logit bias. Dashed arrows: settings chosen by FCI.}\label{fig:agents}
\end{figure}

\subsection{Experimental setup}\label{sec:setup}\label{sec:idealised}\label{sec:learned}\label{sec:robot}

\subsubsection{Idealised arm} A 2D point-mass arm reaches targets in closed loop with three perturbable modules (visual rotation for perception, command rotation for actuator, velocity-dependent force for world) and three channels (launch direction, visual--proprioceptive discrepancy, path curvature) with known signatures.

\subsubsection{Learned modules} We replace the known modules with networks trained on the unperturbed arm (a perception CNN and actuator and world MLPs), each given a $2\times2$ output adapter with self-calibrated signatures and a step cap of 0.3 (\cref{sec:safeguards}). Under sensor-level noise, one change splits into two or three contexts; with measured self-model error $\hat\kappa=0.126\pm0.021$ (mean $\pm$ s.d.\ over seeds), each change is stored roughly once, between fragmentation ($\kappa=0.015$) and over-merging ($0.24$). A second variant freezes an ImageNet ResNet18 with a keypoint head on textured scenes ($\hat\kappa=0.111\pm0.023$).

\subsubsection{Modular linear systems} In this benchmark (\cref{app:linear,fig:linear}), $M$ modules of $p$ parameters act on $D$ channels through random unit signatures and trial-dependent state features. From the base cell ($M=D=p=3$), we vary one factor at a time: $D$, state turnover, $p$ or outlier rate.

\subsubsection{LIBERO} We replay all 500 LIBERO-spatial demonstrations~\citep{liu2023libero} (10 tasks $\times$ 50; Franka arm, 20\,Hz operational-space control) in simulation with known-module perturbations; LIBERO-goal and LIBERO-10 are held-out suites.
The \textbf{perception} module (\cref{fig:agents}a) is a frozen DINOv2 ViT-S/14~\citep{oquab2023dinov2} with a keypoint head estimating hand position from the $128\times128$ front camera (demonstrations 0--39; median error 0.56\,cm). The \textbf{actuator and world} modules form a linear autoregressive step model (0.45\,mm error in $x,y$ and 0.7\,mm in $z$ on an 8.5\,mm mean step). Channels are vision minus proprioception and measured minus predicted step, averaged over 5-step trials (0.25\,s). Linear adapters (exact $H$) are a perception offset (or affine map), a 4-coordinate command transform and a per-step drift, adapting well-observed directions (2 or 6, 4, 2). Perturbations shift the camera by 5\,cm, rotate commands by 0.5\,rad or apply a 15\,N force; dimmed lighting and a re-tinted table are nuisances (\cref{tab:perturbations}). Calibration on demonstrations 40--44 sets eight phases ($7\times$ larger dynamics errors near gripper events), long-run factors (5.1 closed loop, 4.3 offline) and persistence window $k=5$ offline or $6$ in closed loop (\cref{sec:safeguards}). Offline streams concatenate held-out demonstrations 45--49 identically across learners (\cref{tab:offline}). In closed loop, the agent tracks each demonstration's action plan with its own modules (vision--proprioception fusion, visual feedback, drift cancellation and actuator pre-inversion). On evaluation episodes (10 seeds), perturbations drop unadapted success from 0.92 to 0.00, 0.62 and 0.45, while oracle compensation restores 0.80--0.90 (44 episodes/seed, 24 perturbed). Later LIBERO-spatial closed-loop evaluations reuse these 50 episodes (10 tasks $\times$ demonstrations 45--49), where FCI-F's settings were developed, with fresh streams across seeds (\cref{app:prereg}), including a 30-episode \emph{switch stream} changing at every boundary (\cref{app:switch}). Episodes are first exposures, re-exposures, compositions (simultaneous or staggered) or clean episodes (before or after a change).

\subsubsection{Compared methods} We compare FCI with the single-context learner and global posterior (\cref{sec:prior}); independent single-module learners with memory, factorial switching (fswitch) with and without memory, change detection and a nominal-error gate; gradient learners in the arm (task channels or all channels; 20 seeds, 10 in the dimension sweep; \cref{app:arm-protocol,app:probing}); and a learned adaptation module around the VLA. FCI-F uses the default $q=0.002$ and $\tau=0.99$ (chosen on seeds 0--9 from five thresholds at the grid edge and replicated on seeds 10--19; \cref{fig:frontier,tab:provenance}), with per-module trackers from LIBERO-goal onwards.

\subsubsection{Metrics and statistics} We report success and deviation, the mean distance per control step between the hand and its position in the unperturbed rollout of the same plan, paired across learners, with 95\% intervals from the two-way bootstrap over seeds and (task, demonstration) clusters unless marked. Offline we report the leak, or wrong-module share (the fraction of the expressed correction contributed by unperturbed modules), the error of the expressed settings relative to the change and the trials to 20\% relative error. Nineteen evaluations were pre-registered in internal plans, seventeen with code frozen by hash (fourteen of the hashes recompute; \cref{app:prereg}); their tests are cited by a letter for the evaluation and a number (for example S3), \cref{tab:prereg} lists the primary tests, and results without a plan are marked exploratory. A test is \emph{confirmed} if significant in the predicted direction by its plan's rule, \emph{secondary} if the development rule moved it out of the primary family, and \emph{post hoc} if descriptive after the test; Holm $p$ refers to the cluster bootstrap and `over seeds' to the two-way bootstrap.

\begin{table*}[t]
\centering\scriptsize
\caption{Primary tests of the pre-registered evaluations (\cref{app:prereg})}\label{tab:prereg}
\renewcommand{\arraystretch}{0.80}\setlength{\aboverulesep}{0.2ex}\setlength{\belowrulesep}{0.35ex}\setlength{\tabcolsep}{5pt}
\begin{tabular*}{\textwidth}{@{\extracolsep{\fill}}llll@{}}
\toprule
comparison & estimate $[95\%]$ & $p$ (clusters) & $p$ (two-way)\\
\midrule
\multicolumn{4}{l}{\emph{Ablation, LIBERO-spatial (1{,}100 pairs), cm}}\\
H2 detection + reset & $\mathbf{-0.11}$ $[-0.24,-0.04]$ & $<$.0005 & .002\\
H3 global posterior gate$^\ddagger$ & $-0.07$ $[-0.13,+0.02]$ & .10 & .09\\
H4 energy gate + reset & $\mathbf{-0.51}$ $[-0.62,-0.42]$ & $<$.0005 & $<$.0005\\
\midrule
\multicolumn{4}{l}{\emph{Recurring contexts (20 seeds) and matched global posterior (M), LIBERO-spatial, cm}}\\
R1 no memory, re-exp.\ (160) & $\mathbf{-0.16}$ $[-0.23,-0.09]$ & $<$.0005 & $<$.0005\\
R2, R3 global$^\ddagger$ comp., det.\ all & $-0.14$, $-0.06$ & .21, .13 & .39, .19\\
R4 single-ctx., compos.\ (60; clusters) & $\mathbf{-0.25}$ $[-0.48,+0.06]$ & .03 & .10\\
D1, D2 (R1, R2, affine) & $\mathbf{-0.20}$, $-0.11$ & $<$.0005, .23 & .004, .41\\
M1--M3 matched rate (as H3, R2, D2) & $-0.03$, $-0.09$, $-0.16$ & $\ge$.24 & $\ge$.19\\
\midrule
\multicolumn{4}{l}{\emph{Rich contexts, LIBERO-spatial (F 120, replication 1{,}200 pairs), cm}}\\
F1, F2 global, single-context & $-0.29$, $-0.37$ & .02, .02 & .14, .07\\
F1, F2, replication & $-0.11$, $\mathbf{-0.24}$ $[-0.36,-0.09]$ & .12, .004 & .17, .009\\
\midrule
\multicolumn{4}{l}{\emph{New suite, LIBERO-goal (P1, P2: 270 pairs, cm; P3: 30 offline pairs, mean share)}}\\
P1, P2 single-context; detection + reset & $\mathbf{-0.52}$ $[-0.88,-0.18]$, $-0.21$ & $<$.002, .11 & .004, .34\\
P3 leak (FCI) & $\mathbf{-0.14}$ $[-0.21,-0.09]$ & $<$.002 & $<$.0005\\
\midrule
\multicolumn{4}{l}{\emph{Long horizon, LIBERO-10 (G1, G2: 470 pairs; G3: 260; G4: 40 offline pairs, share)}}\\
G1--G4 single-ctx.; det., global$^\ddagger$, leak & $+0.17$; $-0.07$, $-0.06$, $-0.035$ & .08; $\ge$.68 & .07; $\ge$.38\\
\midrule
\multicolumn{4}{l}{\emph{Turnover, offline, global posterior (1{,}200 pairs each), rel.\ error}}\\
T1, T2; T$'$: U1, U2 (shuffled, vs natural; states, minus resid.) & $\mathbf{-0.060}$, $\mathbf{-0.034}$; $\mathbf{-0.024}$, $\mathbf{-0.008}$ & $<$.0005 & $<$.0005; $<$.0005, .01\\
\midrule
\multicolumn{4}{l}{\emph{Learned VLA policy, LIBERO-spatial (3{,}600 pairs), success}}\\
V1, V3 single-ctx., detection & $+0.031$, $+0.018$ & .10, .14 & .14, .31\\
V2 RMA-style module & $-0.029^\dagger$ $[-0.062,+0.003]$ & .04 & .08\\
N1--N3 non-inferiority (0.05) & $+0.031$, $-0.029$, $+0.018$ & $<$.0005, .048, $<$.0005 & $<$.0005, .10, $<$.001\\
\midrule
\multicolumn{4}{l}{\emph{Ancestors, offline (A; 1{,}200 pairs rel.\ error; 50 seeds, seed bootstrap)}}\\
A1, A2 fswitch, group lasso, novel & $\mathbf{-0.043}$, $\mathbf{-0.084}$ & $<$.0005 & $<$.0005\\
A3, A4 fswitch trials; lasso leak (FCI) & $\mathbf{-8.7}$, $-0.22$ $[-0.24,-0.20]$ & $<$.0005, -- & --\\
\midrule
\multicolumn{4}{l}{\emph{VLA, outside the module's range (O; 400 pairs each), success}}\\
O1 RMA-style, 1.0\,rad & $\mathbf{+0.172}$ $[+0.069,+0.271]$ & $<$.0005 & .001\\
O2, O3 minus 0.5\,rad; curl & $\mathbf{+0.297}$, $-0.062$ & $<$.0005, .052 & $<$.0005, .18\\
non-inferiority (0.05), A, B & $+0.172$, $-0.062$ & $<$.0005, .66 & $<$.0005, .60\\
\midrule
\multicolumn{4}{l}{\emph{VLA, composition with one component outside the range (C; 400 pairs), success}}\\
C1 RMA-style & $\mathbf{+0.435}$ $[+0.338,+0.531]$ & $<$.0005 & $<$.0005\\
C2, C3 detection; global & $+0.062$, $+0.062$ & .014, .005 & .14, .11\\
C-D, C-G non-inferiority (0.05) & $+0.062$, $+0.062$ & $<$.0005, $<$.0005 & .004, .002\\
\midrule
\multicolumn{4}{l}{\emph{One mechanism at a time (S), LIBERO-spatial: closed loop (80 seeds), cm; offline}}\\
S1 no memory, re-exposures (400) & $\mathbf{-0.10}$ $[-0.18,-0.05]$ & $<$.0005 & $<$.0005\\
S2, S3 matched global, staggered, first (320) & $\mathbf{-0.26}$, $\mathbf{-0.30}$ & $<$.0005 & $<$.001, $<$.0005\\
S4 learnable base, clean after (880) & $\mathbf{-0.07}$ $[-0.11,-0.04]$ & $<$.0005 & .001\\
S7, S8 tracker always on, clean; no tracker, first & $\mathbf{-0.18}$, $\mathbf{-0.80}$ & $<$.0005 & $<$.0005\\
OM1 no memory, novel (1{,}200, rel.\ error) & $\mathbf{-0.077}$ $[-0.085,-0.069]$ & $<$.0005 & $<$.0005\\
OM2, OF no memory; matched global (FCI, trials) & $\mathbf{-12.8}$, $\mathbf{-18.0}$ & $<$.0005 & --\\
\midrule
\multicolumn{4}{l}{\emph{Modular linear systems (L; 40 seeds), contrast over a condition, rel.\ error}}\\
L1, L2 channels, first (pred.\ $+$); states, comp. & $-0.151$, $-0.019$ & $<$.0005, 1.00 & --\\
L3--L5 $p$, comp.; outliers, clean; $p$, re-exp. & $\mathbf{-0.205}$, $+0.004$, $\mathbf{-0.194}$ & $<$.0005, 1.00, $<$.0005 & --\\
\midrule
\multicolumn{4}{l}{\emph{Frozen image classifier, CIFAR-10.1 (I; 40 seeds), accuracy, FCI}}\\
I1, I3, I5 global, single-ctx., compos.; single-ctx., clean after & $\mathbf{+4.0}$, $\mathbf{+2.1}$, $\mathbf{+0.5}$ & $<$.0005 & --\\
\midrule
\multicolumn{4}{l}{\emph{Joint posterior vs independent memory (J, J$'$): linear systems (100 seeds), rel.\ error, share; offline (300 seeds); closed loop (80 seeds), cm}}\\
J1--J3 linear, first; share; channels (pred.\ $+$) & $+0.005$, $\mathbf{-0.044}$, $-0.047$ & .35, $<$.0005, $<$.0005 & --\\
J4, J5, J9$^\S$ offline, first; share; all (600, 600, 4{,}800) & $\mathbf{-0.153}$, $\mathbf{-0.105}$, $\mathbf{-0.068}$ & $<$.0005 & $<$.0005\\
J6, J7 closed loop, first; a dynamics module joins (160) & $\mathbf{-0.58}$, $\mathbf{-0.15}$ & $<$.0005, $<$.001 & .012, .049\\
J8$^\S$ closed loop, all episodes (2{,}400) & $\mathbf{-0.39}$ $[-0.64,-0.25]$ & $<$.0005 & $<$.0005\\
J$'$1 bounded, closed loop, all (1{,}200; 40 seeds) & $\mathbf{-0.18}$ $[-0.28,-0.05]$ & $<$.0005 & .020\\
\bottomrule
\end{tabular*}

\smallskip\parbox{\textwidth}{\scriptsize FCI-F (FCI for P3, G4, A3, A4, OM2, OF, I) minus comparison; J, J$'$: minus independent per-module memory (J$'$: bounded). Deviation in cm or share (negative favours FCI-F); T, T$'$: error relative to its RMS (negative: the lead widens); V, O, C: success, I: accuracy points (positive favours FCI); L: last-minus-first-level contrast in relative error (L1 predicted positive). 95\% intervals: two-way bootstrap over seeds and (task, demonstration) clusters (P3, G4, A3, A4, OM2, OF, L, I, J1--J3: over seeds); $p$ (clusters): Holm within each block, cluster bootstrap; $p$ (two-way): over seeds and clusters; $<$.0005: no resample of 4{,}000 crossed zero (bound $m\times0.0005$ after Holm over $m$ tests). Bold: superiority significant in FCI-F's favour by the plan's rule (R4: over clusters only). Non-inferiority (N1, N3, O-A, C-D, C-G pass): one-sided $p$ against the margin (rule $p<.025$ in both columns); A4: equivalence at $\pm$.02. Both intervals and $p$: \cref{tab:ledger,tab:ledger2}. $^\ddagger$Prior change rate a third of FCI's (matched elsewhere). $^\dagger$Comparison ahead. $^\S$Added after J's development, before its LIBERO test data. H1: \cref{tab:mechanism}.}
\end{table*}

\subsection{Attribution of changes to modules}\label{sec:attribution}
\begin{figure*}[t]
\centering
\includegraphics[width=6.75in]{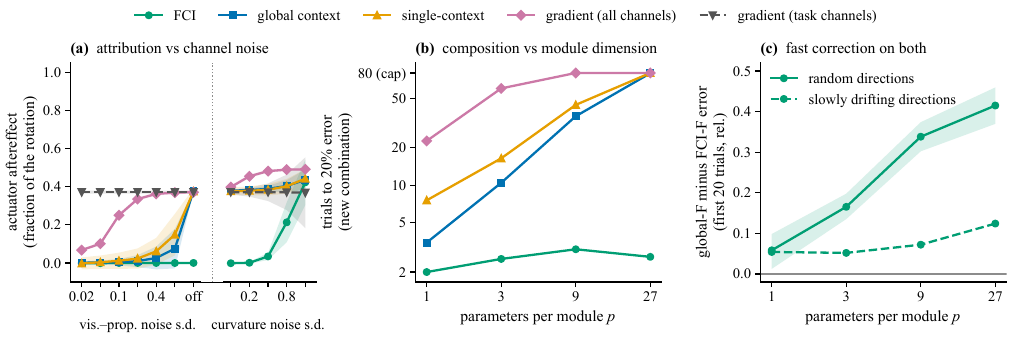}
\caption{In the idealised arm (20 seeds), FCI keeps the actuator aftereffect at zero with two channels for three modules while path curvature is informative and composes stored contexts in 2--3 trials at every module dimension. (a) Actuator aftereffect after a purely visual rotation as the visual--proprioceptive channel becomes noisier until it is switched off (left of the dotted line), and then as the remaining separating channel, path curvature, becomes noisier (two channels, three modules; right); here the global learner switches at FCI's per-module rate, not at the matched rate of the other panels, at which the point with the channel off is unchanged (0.378); bands: 95\% intervals of the mean over seeds. (b) Trials to $20\%$ relative error on a never-seen combination as the module dimension $p$ grows (log axes; capped at 80); means; the global learner switches at the matched rate, and FCI's difference to it has a 95\% interval excluding zero at every $p$ (gradient learner: 10 seeds; \cref{app:matched-arm}). (c) Both with FCI-F's gated tracker (test seeds 200--219): compensation error at the current reach direction over the combination's first 20 trials, global-F minus FCI-F, relative to the field (positive: FCI-F lower); band: 95\% interval of the mean.}\label{fig:arm}
\end{figure*}

We test attribution with underdetermined channels, learned signatures and robot streams.

\subsubsection{Fewer channels than modules} In the arm (Corollary~\ref{cor:sparse}), we remove the discrepancy channel, which leaves two channels for three modules, and rotate vision only. FCI attributes the change to perception, with an actuator aftereffect of $0.00$. All other learners assign 37--38\% of the compensation to the actuator (\cref{fig:arm}a, \cref{app:matched-arm}). As the remaining separating channel (path curvature) gets noisier, FCI's aftereffect grows gradually ($0.00\to0.03\to0.21\to0.42$, meeting other learners at the highest noise). In modular linear systems, FCI-F's first-change error is 0.09 above the always-on learner at two channels for three modules and 0.06 below it at six (L1; at $D=2<M$ one- and two-module hypotheses separate only polynomially by Proposition~\ref{prop:ident}b, and the metric scores prediction error rather than attribution, \cref{app:linear}).

\subsubsection{Learned and pretrained modules} 
\begin{figure*}[t]
\centering
\includegraphics[width=6.75in]{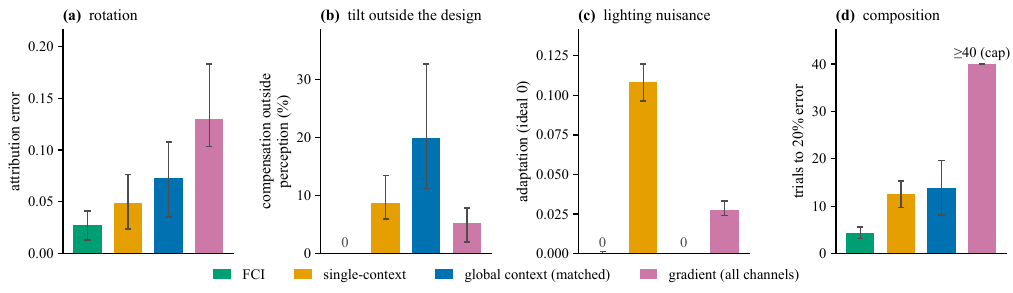}
\caption{With pretrained, frozen perception on textured scenes (10 seeds), FCI attributes rotations most accurately, keeps a tilt inside perception, leaves a lighting nuisance unadapted and composes known contexts about three times faster. (a) Attribution error under a rotation. (b) Share of the compensation outside perception under a camera tilt outside the perception adapter's family. (c) Adaptation under a lighting change (ideal 0). (d) Trials to 20\% error on the first combination of two known contexts (capped at 40). (a)--(c): medians over seeds with 95\% seed-bootstrap intervals; (d): means with 95\% $t$-intervals (FCI minus the global learner $-9.5$ $[-14.4,-5.5]$ trials). The global learner switches at the matched change rate.}\label{fig:learned}
\end{figure*}

With learned modules the attribution error is 0.03 against 0.04--0.07: direction-dependent signatures give the stacked design full rank, so every learner attributes correctly (Corollary~\ref{cor:design}) and FCI's advantage lies in composition. With pretrained perception (\cref{fig:learned}), FCI's rotation attribution error is 0.028 against 0.049--0.130. It keeps a tilt outside the adapter's design entirely inside perception (others: 5--20\% outside) and creates no context under a lighting nuisance.

\subsubsection{Robot data} In offline replay on LIBERO (\cref{tab:offline}), FCI assigns no adaptation to unperturbed modules and returns to its base after washout; the locked global posterior at the matched change rate nearly does the same (leak $\le$0.009), whereas always-on learners leak up to 0.09, retain 35--91\% of their adaptation and shift other modules by 0.13--0.21 under light and tint nuisances (locked learners 0.00--0.02). On LIBERO-goal FCI's mean leak is 0.10 against the always-on learner's 0.25 (P3; medians at most 0.005 against 0.04--0.35).

\subsection{Recall and composition of stored contexts}\label{sec:composition}

Proposition~\ref{prop:compose} predicts logarithmic composition cost in repertoire size, moderated by state turnover.

\subsubsection{Composition in the arm} After learning a visual rotation and a force field separately, FCI meets their first combination with a compensation-fraction sum (the compensated fractions of the two perturbations, summed) of 1.78 after one trial. A global learner can exceed 1 only by learning the combination afresh (\cref{app:theory-extra}); with one coefficient per module that is cheap, so the global learner reaches 1.45 and at higher noise exceeds FCI (1.35 against 1.01), consistent with noisier channels delaying attribution of the second change (latency grows as separation falls relative to noise, \cref{cor:latency}). With direction-dependent module fields of $p=1,3,9,27$ coefficients, FCI reaches 20\% relative error within 2.0--3.1 trials, while the global learner requires $3.5$, $10$, $36$ and about 80 trials, the cap (\cref{fig:arm}b).

Giving both learners FCI-F's gated tracker, with tracker variances tuned per condition on development seeds (\cref{app:matched-arm}), preserves this advantage. On fresh seeds, over the first 20 trials of the new combination, FCI-F's compensation error at the current reach direction is lower by 0.17, 0.34 and 0.42 of the field's size ($p=3,9,27$; Holm $p<0.001$, pre-specified; \cref{fig:arm}c). When the reach direction instead drifts slowly (0.1\,rad per trial), a tracker can follow the local value and the advantage shrinks to 0.05--0.12 (Holm $p<0.001$ for $p=9,27$).

\subsubsection{Learned modules and linear systems} With the measured $\kappa$, FCI composes two known contexts in 3.8 trials, against 11.7 for the best single-context learner and 17.6 for the best matched global posterior; with pretrained perception it composes in 4.4 trials against 12.5 (single-context) and 13.9 (global, matched change rate). In modular linear systems, relative to perturbation size, FCI-F's error minus the matched global posterior on new compositions and minus a memoryless FCI-F on re-exposures shifts from $+0.03$ at $p=1$ to $-0.18$ and $-0.16$ at $p=9$ (L3, L5), matching Proposition~\ref{prop:compose}. Across the turnover of states the composition difference changes by $-0.019$ $[-0.090,+0.055]$ (L2), and across outlier rates the clean-block difference to the always-on learner ($-0.22$) by $+0.004$ $[-0.011,+0.018]$ (L4).

\subsubsection{Recurring contexts on LIBERO} In a separate stream that changes the agent at every episode boundary (20 seeds; \cref{tab:recur}), FCI-F deviates 0.16\,cm $[0.09,0.23]$ less on re-exposures than a no-memory learner (R1; affine perception adapter: 0.20\,cm, D1) and 0.36\,cm less on compositions (against the single-context learner $-0.25$\,cm over clusters only, R4). Offline, composing two known contexts on separate channels takes FCI 6.9 trials against 22--26 for other learners.

\subsubsection{Rich contexts that recombine} In a stream with state-dependent perception errors (\cref{app:factor}), camera turns of $\pm0.1$\,rad make the perception error depend on hand position; each turn, the rotation and the force appear twice before four new combinations. Against the matched global posterior FCI-F's deviation on them is $-0.29$\,cm $[-0.90,+0.09]$ in F (30 seeds) and $-0.11$\,cm $[-0.24,+0.07]$ in a 300-seed replication (F1, Holm $p=0.12$; \cref{app:factor-rep}); the gain over the single-context learner is confirmed ($-0.24$\,cm, F2), and FCI-F leads the matched global posterior on first exposures ($-0.31$\,cm).

\subsubsection{Turnover of states} LIBERO's turnover of states lies mostly in the slowly drifting regime of the arm (\cref{app:turnover}). In two offline replays, shuffling the trials of new combinations widens FCI-F's lead over the matched global posterior from 0.03 to 0.06 of the RMS compensation (T1, T2), through the states turning over (U1, U2, the tests of the replication T$'$), and widens it as much on re-exposures ($-0.042$), so turnover widens FCI-F's lead across classes.

\subsection{Closed-loop adaptation on LIBERO}\label{sec:closedloop}
In closed loop, adaptation should be fast without disturbing clean behaviour.

\subsubsection{LIBERO-spatial} On held-out seeds 10--19 of the evaluation stream, FCI deviates less than the single-context learner on clean episodes ($-0.34$\,cm $[-0.46,-0.25]$), and with its persistence window success on the first episode of each change is 0.64 over seeds 0--19 (single-context 0.74). There FCI-F raises FCI's perturbed success by $+0.08$ $[+0.01,+0.17]$ and its first-episode success by $+0.17$ $[+0.03,+0.33]$. Over all episodes it deviates 0.13\,cm $[0.06,0.20]$ less than the single-context learner, mostly on clean ones; across seeds 0--19 it reaches success 0.86 and deviation 0.88\,cm (no adaptation 0.59 / 2.44, oracle setting 0.89 / 0.80; \cref{tab:closed}). Against the single-context learner at its best process noise (seeds 0--9, cluster intervals), FCI-F differs by $-0.06$\,cm $[-0.12,+0.02]$ overall (LIBERO-goal $-0.93$\,cm), lower on clean episodes and higher under perturbation; a descriptive model favours it while at most half the episodes change (\cref{fig:regime}).

\subsubsection{Held-out suites} On the LIBERO-goal suite the advantage over the single-context learner (P1) arises on clean episodes, as on LIBERO-spatial; on long-horizon LIBERO-10 FCI-F is 0.17\,cm $[-0.01,+0.40]$ behind the single-context learner (G1), while differing from detection with reset and the global posterior by $-0.07$ and $-0.06$\,cm, and in leak by $-0.035$ (G2--G4, Holm $p\ge0.08$; \cref{tab:prereg}). Traces show unmodelled slow state-dependent dynamics residuals ($3.4\times$ clean energy) activate a second module in 87\% of rotation episodes, which a residual validity monitor flags (\cref{app:libero10,app:validity}).

\subsection{Comparison with other inference schemes}\label{sec:alternatives}
We compare FCI-F with detectors, global posteriors, ancestors, independent learners and factorial switching.

\subsubsection{Detection, a global posterior and ancestor methods} On LIBERO-spatial (\cref{tab:prereg,tab:mechanism}), FCI-F is ahead of change detection with a reset (H2, the difference lying on clean episodes; R3, P2, G2, V3 and C2: over seeds $p\ge0.14$) and of a nominal-error energy gate with a reset (H4; cf.~\citep{lee2026salt}). Against a global posterior with the matched change rate and FCI-F's trackers the differences are $-0.03$, $-0.09$ and $-0.16$\,cm (M1--M3, Holm $p\ge0.24$; \cref{app:matched}), and on first changes factoring responds faster (by 0.37--0.52\,cm; \cref{tab:recur}), which \cref{sec:ablation} confirms. Against its offline ancestors (A; \cref{app:ancestors}), factorial chains without lock or memory and a windowed group lasso, FCI-F leads on novel compositions and FCI composes 8.7 trials faster (A1--A3, confirmed).

\subsubsection{Independent per-module memory} Evaluation J (\cref{app:joint}) replaces the joint posterior by one single-module FCI-F per module with the same trackers, window and calibration, updated in turn on the residual the others leave. On the switch stream FCI-F deviates less on first exposures of a dynamics module (J6, 0.58\,cm $[0.08,1.71]$), when one joins a changed module (J7, 0.15\,cm, over seeds $p=0.049$) and over all episodes (J8, 0.39\,cm; added after development); offline it lowers the error and the wrong-module share (J4, J5, J9), through the joint likelihood of the change set rather than the cross-module covariance or the change-set prior (shown in a later evaluation, W; \cref{tab:wc}). J6's lead comes from rare runaways of the independent settings (10 of 2{,}400 episodes; median difference 0.00\,cm).

With each independent setting bounded at twice its module's largest oracle norm (J$'$, \cref{app:jprime}; active on 1.1\% of trials), FCI-F still deviates 0.18\,cm $[0.05,0.28]$ less over all episodes (J$'$1; 36 of 40 seeds, success $+0.05$), mostly on clean episodes after a change (0.32\,cm), where the independent learners keep a module off its base on 25\% of trials (FCI-F 6\%; post hoc). On first exposures of a dynamics module, where the modules share the step channel, the lead is 0.31\,cm $[-0.02,0.74]$ (J$'$2, secondary; over seeds $p=0.066$, 21 of 40 seeds). In linear systems the joint posterior lowers wrong-module share (J2) rather than first-exposure prediction error (J1, J3; at $D=2$ independent learners move faster along the unseparated subspace).

\subsubsection{Factorial switching with memory} Against factorial switching that keeps its regimes, which also infers jointly and has 0.03 lower offline error than FCI-F (J, W), FCI-F differs in closed loop by $+0.056$\,cm with FCI-F's tracker (the comparator lower; over seeds $p=0.14$) and $0.000$ without (J$'$3, J$'$4; secondary). In W (150 new seeds, \cref{tab:w}; all tests secondary, minimum detectable differences 0.04--0.19\,cm), with a calibrated base prior and merging into its base, factorial switching with memory and FCI-F's tracker is equivalent to FCI-F within 0.10\,cm on the switch stream ($+0.025$\,cm, 90\% $[-0.021,+0.059]$; W1). In a $2\times2$ comparison against a learnable base with prior $\mathcal N(0,I)$, the lock lowers deviation by 0.050\,cm $[0.008,0.099]$ with commitment and 0.043\,cm $[0.017,0.073]$ without (W2, W3; interaction $-0.007$), mostly on clean episodes, while commitment raises it by about 0.05\,cm overall and lowers it on the first clean episode. FCI-F deviates 0.14\,cm $[0.04,0.31]$ less than change detection that returns a module to its base after three quiet trials (W5).

\subsection{Contribution of each mechanism}\label{sec:ablation}
\begin{figure*}[t]
\centering
\includegraphics[width=6.75in]{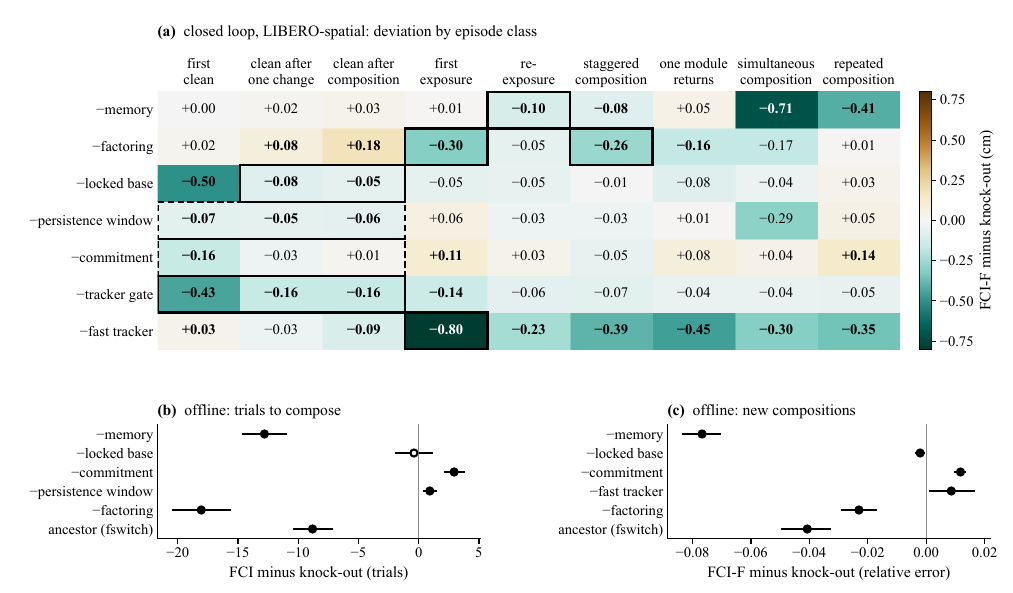}
\caption{Each mechanism lowers deviation where predicted, and predicted costs appear for factoring, the window and commitment (evaluation S, \cref{app:switch}). (a) Closed loop on LIBERO-spatial, 80 seeds: FCI-F minus the variant with one switch removed, mean deviation in cm by episode class; negative: FCI-F lower. Bold: the two-way 95\% interval over seeds and (task, demonstration) clusters excludes 0 (descriptive outside the frames). Solid frames: the six pre-registered primary tests, all confirmed (\cref{tab:prereg}). Dashed frames: the two tests that the development rule moved to the secondary family. (b) Offline suite, 100 seeds: FCI minus each variant in trials to compose (seed bootstrap; open marker: the interval includes 0). The ancestor fswitch lacks memory, lock and commitment. (c) Offline, F's stream (\cref{app:factor}), 300 seeds, seed bootstrap: FCI-F minus each variant in compensation error on new combinations, relative to its RMS.}\label{fig:switch}
\end{figure*}

Evaluation S removes one switch of FCI-F at a time, with everything else frozen, and tests each mechanism on its predicted episode class (\cref{fig:switch}; \cref{app:switch}).

\subsubsection{Closed-loop ablations} On the switch stream, a development power rule set 80 test seeds and placed six of eight registered predictions in the primary family; all six were confirmed. Memory lowers FCI-F's deviation on re-exposures by 0.10\,cm $[0.05,0.18]$ (S1). Factoring lowers it on first exposures by 0.30\,cm $[0.21,0.41]$, with success $+0.09$ (S3). It also lowers it by 0.26\,cm $[0.15,0.37]$ on staggered compositions, where one module joins a module that is already changed (S2). Factoring costs 0.18\,cm when two modules return to their base at once, where the global posterior makes a single switch; over the whole stream FCI-F is 0.07\,cm $[0.02,0.11]$ lower.

The locked base lowers deviation on clean episodes after a change by 0.07\,cm against a learnable base with prior $\mathcal N(0,I)$ (S4; $-0.02$\,cm against W's comparator with a calibrated base prior, \cref{app:w}) and on the first clean episode, where a cost was predicted, by 0.50\,cm. The tracker gate lowers it on clean episodes by 0.18\,cm (S7), and the fast tracker lowers it on first exposures by 0.80\,cm, with success $+0.20$ (S8). The persistence window lowers clean deviation by 0.06\,cm $[0.02,0.10]$ and costs 0.06\,cm on first exposures (S5); commitment alone changes clean deviation by $-0.03$\,cm $[-0.09,+0.02]$ (S6; both secondary; offline: \cref{tab:switch}). The window keeps contact bursts from being expressed as settings (offline, false settings on 1.5\% of clean trials, 9.6\% with a window of one trial; \cref{tab:switch}).

On the switch stream FCI-F deviates 1.10\,cm overall against 3.02 without adaptation (success 0.86 against 0.53); removing one switch adds 0.05--0.12\,cm (memory, factoring, lock, gate) or 0.28\,cm (tracker), and success moves by at most 0.015 except without the tracker ($-0.05$).

\subsubsection{Memory and the lock, offline and in the arm} Removing memory alone from FCI slows composition from 9.2 to 22.0 trials (OM2) and raises FCI-F's error on new combinations by 0.077 of the RMS compensation (OM1), both confirmed on new seeds; removing the lock alone changes composition time by $+0.4$ trials $[-1.2,+2.0]$, and expressing the posterior mean every trial instead of committing speeds it (6.3 trials). The gain over memoryless ancestors (\cref{sec:alternatives}) comes from storing per-module contexts (\cref{app:switch}). In the arm, a learnable base absorbs slow drift and overwrites the original model; a locked base stores it as a separate context. Without error feedback after a washout, FCI's compensation relaxes back to 20\% of the perturbation, a form of spontaneous recovery (single-context learner: 1\%). FCI tolerates 10\% errors in $H$; 30 self-calibration trials repair larger ones.

\subsection{A frozen policy and a frozen classifier}\label{sec:frozen}\label{sec:vla}\label{sec:image}
We place the same inference around a frozen VLA policy and a frozen classifier (\cref{fig:agents}).

\subsubsection{Vision-language-action policy} In evaluation V (\cref{app:vla}) a frozen VLA policy, GR00T N1.5~\citep{nvidia2025gr00tn15,bjorck2025gr00t} post-trained on LIBERO-spatial, replaces the demonstration plans, and the agent corrects a turned camera by warping the image back, with a perception signature it estimates itself (about 40\% low in gain) instead of an exact one. Each of 150 seeds runs 24 episodes with a 0.3\,rad camera turn, the command rotation, the force, two compositions, dimmed light and a 10\,cm camera shift outside every adapter family. FCI-F, unchanged, is compared with the single-context learner (process noise chosen on development seeds), detection with reset, and a module in the style of rapid motor adaptation (RMA)~\citep{kumar2021rma}, trained on the perturbation family to map the same channel history to the same adapters (unlike VLA test-time methods that alter policy weights or latents; \cref{app:vla}); as development effects were within $\pm0.04$, a non-inferiority family (margin 0.05) was added before the test.

\begin{figure*}[t]
\centering
\includegraphics[width=6.4in]{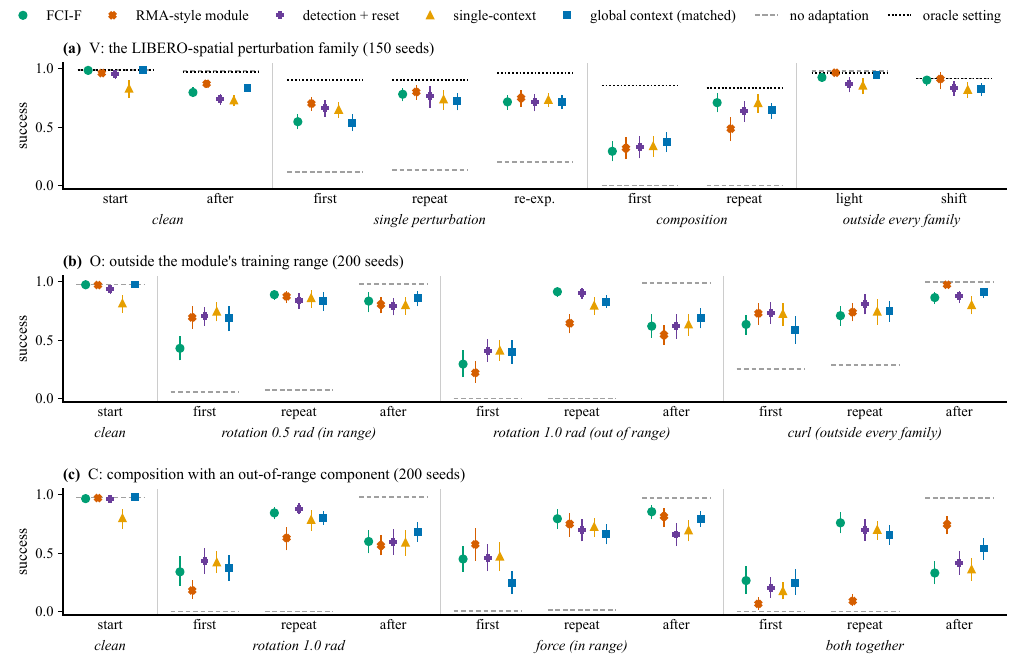}
\caption{Around the frozen VLA policy, FCI-F is non-inferior to the single-context learner and to detection, and beyond the learned module's training range it leads the module under a rotation and in compositions. Success by episode class with 95\% intervals from a bootstrap over (task, demonstration) clusters; \emph{first}, \emph{repeat}: first and repeated exposure to a perturbation; \emph{after}: the clean episode after a block; horizontal marks: no adaptation (dashed) and the oracle setting (dotted). (a) The pre-registered evaluation V (\cref{app:vla}; light and the camera shift lie outside every adapter family). (b) Evaluation O (\cref{app:oof}): the rotation at 0.5 and 1.0\,rad and the curl. (c) Evaluation C (\cref{app:oofc}): the 1.0\,rad rotation and the in-range force, then both together.}\label{fig:vla}
\end{figure*}

Success is 0.53 without adaptation, 0.93 with the oracle setting and 0.74 for FCI-F, against 0.71 (single-context), 0.73 (detection), 0.77 (module) and 0.74 (matched global) (\cref{fig:vla}a). FCI-F, whose adapters and constants were designed for the perturbation families, is non-inferior to the single-context learner and to detection (N1, N3); the RMA-style module, trained on those families, leads it by 0.029 (V2; Holm $p=0.04$, over seeds $p=0.08$; N2 in \cref{tab:prereg}). Consistent with its persistence window (S5), FCI-F gives up 0.10--0.16 success on first exposures against the single-context learner, detection and the module, while staying 0.065--0.077 above the single-context learner and detection on out-of-family light and shift episodes. On clean episodes after a change FCI-F gives up 0.18 against no adaptation (0.07 against the module), a cost analysed below. FCI-F and the matched global posterior differ by $+0.003$ overall and $-0.005$ on compositions.

\subsubsection{Outside the learned module's training range} Evaluation O (200 seeds; \cref{app:oof}, \cref{fig:vla}b) applies the command rotation at 0.5\,rad, inside the RMA-style module's training range (0.2--0.7\,rad), where the module leads FCI-F by 0.13, and at 1.0\,rad, outside it, and a velocity-dependent curl force outside every adapter family. At 1.0\,rad FCI-F achieves 0.17 $[0.07,0.27]$ higher success than the module (O1), 0.30 $[0.16,0.44]$ more than its difference at 0.5\,rad (O2); both are confirmed over seeds. Every online learner reaches the required setting (median 0.97--0.99\,rad; FCI-F 0.98); the module's estimate stops at 0.60\,rad (\cref{app:oof}). On the clean episode after this rotation FCI-F's success is 0.62 (no adaptation 0.99) while it confirms the return to its base. Under the curl, which every adapter partly compensates, FCI-F and the module differ by $-0.06$ (O3, Holm $p=0.052$), and detection-and-reset is 0.10 ahead of FCI-F (\cref{tab:oof}).

Composing the 1.0\,rad rotation with the in-family force, each met twice before (C, 200 seeds; \cref{app:oofc}, \cref{fig:vla}c), gives the same picture: every online learner reaches the composed setting and leads the module, whose estimate stops short on both modules, by 0.36--0.44 (FCI-F 0.44, C1, confirmed over seeds); FCI-F's margins over detection-and-reset and the matched global learner are $+0.06$ each (C2, C3; over seeds $p=0.14$ and $0.11$), both non-inferior (margin 0.05).

\subsubsection{Release after a change} Around the VLA, FCI-F's success on clean episodes after a change is 0.80 (no adaptation 0.98; \cref{app:release}). Besides the carried-over setting, which every online learner shares, in 45\% of these episodes FCI-F holds a perception setting: the keypoint head responds to the agent's own image warp (1.7\,cm for a 0.001\,rad correction, 0.04\,cm predicted; development seeds), a path the signature omits, so the compensation-corrected signal (\cref{sec:problem}) keeps part of the agent's own correction. As with the forecaster of \cref{app:probes}, a module whose channel sees its own correction this way may not return to its base.

\subsubsection{Image classifier} Evaluation I (\cref{app:image}) places FCI around a convolutional classifier trained on CIFAR-10~\citep{krizhevsky2009cifar} and frozen; the test images (CIFAR-10.1, below) were not used in development. An input module corrects contrast and brightness, and an output module adds a logit bias (\cref{fig:agents}b). After each 32-image batch, revealed labels give 15 channels: class-conditioned image statistics (input module only) and label scores (both modules). Streams include a photometric shift (A), a class-prior shift (B), re-exposures and their first combination. The agent measures its observable directions, noise model and self-model error on clean images (\cref{sec:safeguards}). The test uses the 2{,}000 images of CIFAR-10.1 (v6)~\citep{recht2018cifar}, where the frozen network's clean accuracy is 0.78 (0.88 on CIFAR-10).

All three primary tests are confirmed (\cref{tab:prereg}; levels in \cref{tab:image}). On first compositions FCI is 4.0 points more accurate than the matched global posterior (I1) and 2.1 points more than the tuned single-context learner (I3), and on clean blocks after a change it leads that learner by 0.5 points (I5); on clean blocks it is 0.16 points below the frozen network. With fast correction on both, FCI-F leads the matched global posterior on compositions by 0.8 points $[0.4,1.2]$; with all correction frozen for their first five batches, FCI leads by 4.4.

Independent per-module memory leads FCI by 0.7 points on compositions and 0.2--0.4 on re-exposures and clean blocks. After out-of-family Gaussian pixel noise, carried settings cost FCI 2.5 points (matched global 0.5--0.7, single-context 6.1; \cref{app:image}).

%% file: figures/agents.tex
\hyphenpenalty=10000 \exhyphenpenalty=10000
\definecolor{modP}{HTML}{2A9D5C}\definecolor{modA}{HTML}{D9731A}\definecolor{modW}{HTML}{3B63C4}\definecolor{modO}{HTML}{7A5FA8}
\begin{tikzpicture}[
  font=\scriptsize, >=latex, line cap=round,
  frozen/.style={draw=black!60, fill=black!10, rounded corners=1.5pt, align=center, text width=26mm, minimum height=7.4mm, inner sep=1.5pt},
  tab/.style={draw=#1!75!black, fill=#1!14, rounded corners=1.5pt, align=center, text width=18.5mm, minimum height=7.4mm, inner sep=1.5pt},
  ext/.style={draw=black!60, fill=white, rounded corners=1.5pt, align=center, text width=17mm, minimum height=7.4mm, inner sep=1.5pt},
  chan/.style={draw=black!60, fill=white, align=center, text width=17mm, minimum height=7.4mm, inner sep=1.5pt},
  flow/.style={->, line width=0.5pt, black!75},
  setline/.style={->, dashed, line width=0.5pt, blue!55!black},
  inp/.style={align=right, anchor=east, inner sep=1pt}]
\def\yP{-0.85}\def\yA{-1.95}\def\yW{-3.05}\def\yF{-4.1}\def\yC{-5.7}
\node[font=\footnotesize\bfseries, anchor=base west, inner sep=0pt] at (0, 0) {(a)\enspace Robot agents};
\node[anchor=base, inner sep=0pt] at (2.8, -0.28) {frozen};
\node[anchor=base, inner sep=0pt] at (5.45, -0.28) {adapters};
\node[inp] at (1.18, \yP) {camera\\image};
\node[inp] at (1.18, \yA) {task};
\node[inp] at (1.18, \yW) {command};
\node[frozen] (bP) at (2.8, \yP) {DINOv2 ViT-S/14\\with keypoint head};
\node[frozen] (bA) at (2.8, \yA) {plan, or GR00T\\N1.5 policy};
\node[frozen] (bW) at (2.8, \yW) {linear step model};
\node[tab=modP] (tP) at (5.45, \yP) {offset (3), or\\image warp (2)};
\node[tab=modA] (tA) at (5.45, \yA) {command\\transform (4)};
\node[tab=modW] (tW) at (5.45, \yW) {drift per\\step (3)};
\node[chan] (c1) at (7.8, \yP) {vision $-$\\proprioception};
\node[ext] (rob) at (7.8, \yA) {robot\\(LIBERO)};
\node[chan] (c2) at (7.8, \yW) {measured $-$\\predicted step};
\foreach \y/\b/\t in {\yP/bP/tP, \yA/bA/tA, \yW/bW/tW} {
  \draw[flow] (1.22, \y) -- (\b.west);
  \draw[flow] (\b.east) -- (\t.west);
}
\draw[flow] (tP.east) -- (c1.west);
\draw[flow] (tA.east) -- (rob.west);
\draw[flow] (tW.east) -- (c2.west);
\draw[flow] (rob.north) -- (c1.south);
\draw[flow] (rob.south) -- (c2.north);
\node[draw=blue!60!black, fill=blue!8, rounded corners=1.5pt, align=center, text width=66mm, minimum height=7.4mm, inner sep=1.5pt]
  (fci) at (4.8, \yF) {\textbf{FCI}: joint posterior over change sets and contexts;\\it sets adapter coordinates and no network weight};
\draw[black!75, line width=0.5pt] (c1.east) -- (8.88, \yP) -- (8.88, \yC);
\draw[black!75, line width=0.5pt] (c2.east) -- (8.88, \yW);
\draw[flow] (8.88, \yF) -- (fci.east);
\draw[setline] (5.45, \yF+0.37) -- (tW.south);
\draw[setline] (tW.north) -- (tA.south);
\draw[setline] (tA.north) -- (tP.south);
\node[font=\footnotesize\bfseries, anchor=base west, inner sep=0pt] at (2.2, \yF-0.92) {(b)\enspace Image classifier};
\node[inp] at (0.72, \yC) {image\\batch};
\node[tab=modP, text width=15mm] (tI) at (1.72, \yC) {contrast,\\brightness (2)};
\node[frozen, text width=21mm] (bC) at (3.95, \yC) {CNN, six conv.\\layers and a head};
\node[tab=modO, text width=11mm] (tO) at (5.95, \yC) {logit\\bias (9)};
\node[chan, text width=15.5mm] (c3) at (7.78, \yC) {image stat.\ (6),\\label scores (9)};
\draw[flow] (0.76, \yC) -- (tI.west);
\draw[flow] (tI.east) -- (bC.west);
\draw[flow] (bC.east) -- (tO.west);
\draw[flow] (tO.east) -- (c3.west);
\draw[flow] (2.7, \yC) -- (2.7, \yC-0.72) -| (c3.south);
\draw[black!75, line width=0.5pt] (c3.east) -- (8.88, \yC);
\draw[setline] (1.72, \yF-0.37) -- (tI.north);
\draw[setline] (5.95, \yF-0.37) -- (tO.north);
\end{tikzpicture}

%% file: sections/08_discussion.tex
\section{Discussion}\label{sec:discussion}

\begin{table}[t]
\centering\scriptsize
\caption{Principles, mechanisms, predictions and outcomes (units as in \cref{tab:prereg})}\label{tab:principles}
\setlength{\tabcolsep}{3.5pt}\renewcommand{\arraystretch}{0.79}
\begin{tabular}{>{\raggedright\arraybackslash}p{0.43\linewidth}>{\raggedright\arraybackslash}p{0.51\linewidth}}
\toprule
prediction & outcome\\
\midrule
\multicolumn{2}{>{\raggedright\arraybackslash}p{0.97\linewidth}}{\emph{Factored posterior}: errors select the model to revise~\citep{berniker2008,haith2008}}\\
a change is credited to its module (Prop.~\ref{prop:spread}) & confirmed: share $-0.14$ (P3); exploratory: aftereffect 0.00 vs 0.37 (arm)\\
faster on a first change and when a module joins a changed one & confirmed: $-0.30$, $-0.26$ (S3, S2)\\
beyond independent memory on a shared channel & bounded: $-0.18$ (J$'$1), most after a change; first exposures $-0.31$, over seeds $p=0.07$ (J$'$2); unbounded: $-0.58$, $-0.15$, $-0.39$ (J6--J8; J6 from rare runaways); linear: share $-0.04$ (J2), error $+0.005$ (J1)\\
\dots\ more so with more overlap & 0.04 behind with two channels, level with six: $-0.05$ (J3)\\
with too few channels, the first-change lead over an always-on learner falls as channels are added (Cor.~\ref{cor:sparse}) & 0.09 behind with two channels for three modules, 0.06 ahead with six (L1)\\
\addlinespace[2pt]
\multicolumn{2}{>{\raggedright\arraybackslash}p{0.97\linewidth}}{\emph{Factored contexts}: models are composed~\citep{krakauer1999,flanagan1999}}\\
stored contexts compose faster than a combination is estimated (Prop.~\ref{prop:compose}) & confirmed: $-18.0$ trials (OF), $+4.0$ points (I1); exploratory: trials 3.8 vs 17.6 (learned modules)\\
\dots\ more so with more parameters per module & confirmed: $+0.03$ to $-0.18$ (L3)\\
\dots\ and with the turnover of states & $-0.02$ $[-0.09,+0.06]$ (L2); shuffling widens it as much on re-exposures (T)\\
a lead on LIBERO's compositions (2--6 parameters) & $-0.09$ to $-0.29$, over seeds $p\ge0.14$ (M2, M3, F1); VLA $-0.005$\\
\addlinespace[2pt]
\multicolumn{2}{>{\raggedright\arraybackslash}p{0.97\linewidth}}{\emph{Sticky CRP memory}: contexts are stored and recalled~\citep{heald2021coin}}\\
lower error on re-exposures, more so with more parameters & confirmed: $-0.16$, $-0.20$, $-0.10$ (R1, D1, S1); $+0.03$ to $-0.16$ (L5)\\
without feedback, relaxation to a stored context (spontaneous recovery) & exploratory: 0.20 vs 0.01 (arm)\\
\addlinespace[2pt]
\multicolumn{2}{>{\raggedright\arraybackslash}p{0.97\linewidth}}{\emph{Outlier model, commitment}: transient errors are not stored~\citep{mathis2026}}\\
the clean-block lead grows with the outlier rate & $+0.004$ $[-0.01,+0.02]$ (L4)\\
commitment lowers clean deviation (Lemma~\ref{lem:persist}) & secondary: $-0.03$ $[-0.09,+0.02]$ (S6); over all episodes it raises deviation, $+0.05$ (W)\\
\addlinespace[2pt]
\multicolumn{2}{>{\raggedright\arraybackslash}p{0.97\linewidth}}{\emph{Locked base, gate} (design): accurate models remain locked~\citep{mathis2026}}\\
lower deviation on clean episodes after a change & confirmed against a base with prior $\mathcal N(0,I)$: $-0.07$ (S4), $-0.18$ (S7); against a calibrated base prior $-0.02$ (W). Cost: $-0.18$ success vs none after a change (VLA)\\
lock and commitment lower deviation against factorial switching with memory & secondary, comparator lower: $+0.056$ (J$'$3, cluster interval excludes 0), $0.000$ (J$'$4); with a calibrated base, equivalent within 0.10\,cm (W1); lock alone, against a base with prior $\mathcal N(0,I)$, $-0.050$, $-0.043$ (W2, W3)\\
\addlinespace[2pt]
\multicolumn{2}{>{\raggedright\arraybackslash}p{0.97\linewidth}}{\emph{Fast tracker, window} (design): persistent errors revise the model}\\
the tracker speeds the onset of a change; the window keeps error bursts out & confirmed: $-0.80$ (S8); window secondary: $-0.06$ clean, $+0.06$ first exposures (S5); false settings 1.5\% vs 9.6\%\\
\bottomrule
\end{tabular}

\smallskip\raggedright Labels as in \cref{sec:setup} (\cref{app:prereg}); FCI-F (FCI for trials, I) minus comparison, or levels (vs), \cref{tab:prereg} units, two-way intervals. Global learners use matched rates.
\end{table}

\paragraph{Findings} \cref{tab:principles} pairs predictions (\cref{sec:model,sec:theory}) with outcomes. Whole-stream point estimates of success or accuracy lie within 0.05 of the best adaptive comparison (\cref{tab:wholestream}), while gains appear in episode classes. Factoring's lead on new compositions grows with module dimension (L3, arm, learned modules; Proposition~\ref{prop:compose}). With LIBERO's 2--6 parameters per module, FCI-F minus matched global on simultaneous compositions is $-0.09$ to $-0.29$\,cm (M2, M3, F1; over seeds $p\ge0.14$) and $-0.005$ in success on the VLA.

\paragraph{Design guidance} Guidelines with evidence levels: keep context memory when changes recur (confirmed); factor when modules change singly, join a changed module (confirmed) or recombine with many parameters (linear systems). Prefer a joint posterior to independent learners for returning modules to base (confirmed; location post hoc), though independent memory led by 0.7 points on the classifier, whose input has its own channels (secondary). Protect the base with a hard lock or a calibrated prior without commitment and a window (secondary); gate the tracker on nominal episodes and keep it for onsets (confirmed). Weigh commitment against change frequency (secondary), and keep corrections out of unmodelled channel paths (post hoc).

\paragraph{Scope and conditions of use} Robot perturbations are simulated over short episodes, classifier shifts are synthetic, and LIBERO-spatial closed-loop tests share the 50 development episodes (\cref{sec:setup}); LIBERO-object and LIBERO-goal replications remain at feasibility checks (W, \cref{app:y}). LIBERO and VLA agents use adapters matched to the perturbation families (estimated perception signature on the VLA). FCI suits agents with identifiable, locally linear signatures and a few well-observed directions (2--6 per module on LIBERO; on LIBERO-object, the oracle recovers half of a vertical camera shift, W). Enumerating $|\cS|\le2$ scales as $M^{3.6}$ (0.017\,s at $M=3$, 0.49\,s at $M=9$; \cref{app:scaling}) and fits about seven modules in LIBERO's 0.25\,s trials. Higher dimension amplifies factoring's gain but demands more per-trial observability. Self-measured checks (\cref{sec:safeguards}) test static validity and miss drifting signatures (\cref{app:probes}). Turnover was varied offline (closed-loop test K: \cref{app:reach}). On 8.5\,mm steps, mechanism effects are millimetres or success points, while adaptation lifts success from 0.53 to 0.86 and by 0.17--0.44 beyond a learned adapter's range.

\paragraph{Other domains} Outside embodied agents (\cref{app:probes}), FCI-F matched baselines on a chemical process. In a forecaster and sensor network, signatures drifted during changes; around three frozen predictors, one module was weakly observed per batch, redundant with an output bias or absorbed by the network. FCI thus needs per-batch observability and steady signatures during a change.

\section{Conclusion}\label{sec:conclusion}

We have formalised motor learning's lock--unlock principle as factored contextual inference (FCI), combining per-module sticky-CRP memory, signature-weighted joint change-set inference, a locked base and gated fast correction (FCI-F). Our theory shows when shared channels separate module changes and why composing stored contexts scales logarithmically with repertoire size rather than parameter dimension. Pre-registered evaluations across linear systems, closed-loop manipulation, a frozen VLA policy and a frozen classifier confirm memory, factoring, the lock, the gate and the tracker; with FCI-F's tracker and a calibrated base prior, factorial switching with memory matches FCI-F within 0.10\,cm (secondary). Together, the model, bounds and boundaries give an external probabilistic layer for where, when and whether to reuse adaptation around frozen modules, with checks for assumption failure. Next steps are approximate inference for more modules, tracking drifting or nonlinear signatures, and physical robot tests (\cref{app:theory-extra} gives a human prediction). Code, plans with logs and hashes, and results will be released with the published version.

%% file: supp/A_proofs.tex
\section{Proofs}\label{app:proofs}

\paragraph{Proof of Proposition~\ref{prop:ident}.}
Given $\delta$, the sample mean $\bar y_T$ is sufficient, $\bar y_T\sim\N(\mu^*,R/T)$, and marginalising $\delta_\cS$ gives $p(\cD_T\mid\cS)\propto\N(\bar y_T;0,C_\cS+R/T)$ with $C_\cS=H_\cS\Sigma_\cS H_\cS^\top$ and a constant shared by all $\cS$. Whiten so that $R=I$ (invertible maps preserve the subspace relations and turn $d_R$ into Euclidean distance). Since $\col(C_\cS)=V_\cS$, the matrix $C_\cS+I/T$ is block diagonal on $V_\cS\oplus V_\cS^\perp$, so
\begin{gather*}
(C_\cS+I/T)^{-1}=(C_\cS|_{V_\cS}+I/T)^{-1}\oplus T\,I_{V_\cS^\perp},\\
\log\det(C_\cS+I/T)=\textstyle\sum_{i\le k_\cS}\log\lambda_i(C_\cS)-(D-k_\cS)\log T+o(1).
\end{gather*}
Therefore $\log p(\cD_T\mid\cS)=\tfrac12(D-k_\cS)\log T-\tfrac T2\|P_{V_\cS^\perp}\bar y_T\|^2-\tfrac12\bar y_T^\top C_\cS^{+}\bar y_T+O(1)$. Write $\bar y_T=\mu^*+\bar\varepsilon$ with $\bar\varepsilon=O_p(T^{-1/2})$.
(a) Genericity makes $\mu^*$ have a density on $V_{\cS^*}$, so $\mu^*\notin V_\cS$ a.s.\ and $T\|P_{V_\cS^\perp}\bar y_T\|^2=T\,d(\mu^*,V_\cS)^2+O_p(\sqrt T)$, while for $\cS^*$ the same term is $T\|P^\perp\bar\varepsilon\|^2=O_p(1)$.
(b) Both projection terms are $O_p(1)$; the log-determinants differ by $\tfrac12(k_{\cS^*}-k_\cS)\log T$.
(c) Equal $k$ and equal projections; the log-posterior difference converges to $\log\frac{\pi(\cS)}{\pi(\cS^*)}-\tfrac12\big[\sum\log\lambda_i(C_\cS)-\sum\log\lambda_i(C_{\cS^*})\big]-\tfrac12\mu^{*\top}(C_\cS^+-C_{\cS^*}^+)\mu^*$, which is finite.
Every $\cS\neq\cS^*$ falls under (a) or (b), unless it falls under (c).

\paragraph{Proof of Corollary~\ref{cor:design}.}
Under independence $V_\cS=\bigoplus_{m\in\cS}V_m$. If $V_\cS=V_{\cS'}$ with $m\in\cS\setminus\cS'$, then $\{0\}\neq V_m\subseteq\bigoplus_{j\in\cS'}V_j$, contradicting independence. For the converse take $\cS=\{j\}\cup\cS'$ and $\cS'$ minimal with $V_j\subseteq V_{\cS'}$.

\paragraph{Proof of Corollary~\ref{cor:sparse}.}
$V_{\{m\}}=\mathrm{span}(h_m)$ has dimension 1. Any $\cS$ containing two non-collinear columns has $\dim V_\cS\ge2$, and any other singleton spans a different line; so no $\cS\neq\{m\}$ shares $V_{\{m\}}$, and Proposition~\ref{prop:ident} applies. Conversely, a collinear pair gives two singletons with the same subspace. For the linear learners, $\mathrm{range}(\Lambda H^\top)$ is a $D$-dimensional subspace of $\R^M$ with $D<M$; for generic $H$ it does not contain the coordinate vector $e_m$, so the estimate of a change $\delta^*e_m$ cannot equal it.

\paragraph{Proof of Proposition~\ref{prop:spread}.}
Substitute $z=\Lambda^{-1/2}\hat\theta$ and $G=H_{\mathrm{obs}}\Lambda^{1/2}$: $\dot z=G^\top W(\mu^*-Gz)$. Fixed points solve $Gz=\mu^*$: if $G^\top Wv=0$ for $v\in\col(G)$, then $v^\top Wv=0$, so $v=0$. The trajectory stays in $\mathrm{range}(G^\top W)=\mathrm{range}(G^\top)$, and the unique solution of $Gz=\mu^*$ in that range is $G^+\mu^*$. Map back: $\hat\theta=\Lambda^{1/2}G^+\mu^*=\Lambda H_{\mathrm{obs}}^\top(H_{\mathrm{obs}}\Lambda H_{\mathrm{obs}}^\top)^+\mu^*$.

\paragraph{Proof of Proposition~\ref{prop:compose}.}
(a) For $c\neq c^*$, let $\Delta_T(c)^2=\sum_{t\le T}\|H_t(\theta_c-\theta_{c^*})\|^2_{R^{-1}}\ge\gamma T$. Then $\log\frac{p(\cD_T\mid c)}{p(\cD_T\mid c^*)}=-\tfrac12\Delta_T(c)^2+\Delta_T(c)\,Z$ with $Z\sim\N(0,1)$ under the truth, so $P(\text{odds}>1)=\bar\Phi(\Delta_T/2)\le e^{-\Delta_T^2/8}\le e^{-\gamma T/8}$; take a union bound. With a prior $\pi$ over the stored joint contexts, as under FCI's factored sticky CRP, the posterior odds of $c$ against $c^*$ exceed one with probability at most $\E\big[(\pi(c)\,p(\cD_T\mid c)/\pi(c^*)\,p(\cD_T\mid c^*))^{1/2}\big]=\sqrt{\pi(c)/\pi(c^*)}\,e^{-\Delta_T(c)^2/8}$ (Markov's inequality on the square root of the odds), so the error probability is at most $\sum_{c\neq c^*}\sqrt{\pi(c)/\pi(c^*)}\,e^{-\gamma T/8}$ and $T\ge8\gamma^{-1}\big(\log(K_{\mathrm{tot}}/\beta)+\tfrac12\log(\pi_{\max}/\pi(c^*))\big)$ trials suffice. The engine also weighs new contexts and approximates the posterior with particles; neither is covered by the bound. (b) The Bayes risk of the conjugate posterior mean equals the trace of the posterior covariance; the information matrix has rank at most $DT$, so at least $p-DT$ eigendirections keep variance $s_0^2$.

\input{supp/S_lemma}

\paragraph{Proof of Lemma~\ref{lem:persist}.}
Under \eqref{eq:obs} the outlier component is independent of the contexts, so the predictive of ``new'' is $(1-\eta)\N(r;0,C^{\new})+\eta\N(r;0,C^{\new}_\lambda)$ with $C^{\new}_\lambda=H_m\Sigma^{\new}_mH_m^\top+\lambda R$, and the predictive of ``no change'', $(1-\eta)\N(r;0,R)+\eta\N(r;0,\lambda R)$, is at least $\eta\N(r;0,\lambda R)$. For zero-mean Gaussians,
\[\N(r;0,P)/\N(r;0,Q)=\sqrt{\det Q/\det P}\,\exp\!\big(-\tfrac12r^\top(P^{-1}-Q^{-1})r\big).\]
With $P=C^{\new}\preceq Q=\lambda R$ the exponent is non-positive, which bounds the first branch by $A$. With $P=C^{\new}_\lambda\succeq Q=\lambda R$, $\det Q/\det P\le1$ and, by the Woodbury identity, $(\lambda R)^{-1}-(C^{\new}_\lambda)^{-1}=(\lambda R)^{-1}H_m\big((\Sigma^{\new}_m)^{-1}+H_m^\top(\lambda R)^{-1}H_m\big)^{-1}H_m^\top(\lambda R)^{-1}$, which bounds the second branch by $e^{s_m^2(r)/2}$; multiplying by the prior odds gives \eqref{eq:createbound}. For $r\sim\N(0,\lambda R)$ let $u=(\lambda R)^{-1/2}r\sim\N(0,I)$ and $G=(\lambda R)^{-1/2}H_m$. Then $s_m^2=u^\top G\big((\Sigma^{\new}_m)^{-1}+G^\top G\big)^{-1}G^\top u$, whose matrix has rank at most $k_m$ and eigenvalues in $[0,1)$, so $s_m^2\le u^\top\Pi u\sim\chi^2_{k_m}$ with $\Pi$ the projector onto $\col(G)$. The posterior of ``new'' exceeds $1/2$ only if its odds against ``no change'' exceed one, which by \eqref{eq:createbound} requires $s_m^2\ge2\log((1-\rho_m)/\rho^{\new}_m-A)$.

\section{Further theoretical results}\label{app:theory-extra}

\begin{conjecture}\label{conj:bounded}
Under identifiability and responsibility-weighted updates, for $j\notin\cS^*$, $\|\hat\theta_j\|\le c\sum_t P(j\in\cS_t\mid\cD_t)\,\|\E[y_t-\hat y_t]\|<\infty$.
\end{conjecture}

\begin{corollary}[Attribution latency]\label{cor:latency}
To reach $P(\cS^*\mid\cD_T)\ge1-\beta$ against the inconsistent alternatives requires
$T\gtrsim 2\big[\log\tfrac{1-\beta}{\beta}+\max_\cS\log\tfrac{\pi(\cS)}{\pi(\cS^*)}\big]\big/\min_{\cS:\,V_{\cS^*}\not\subseteq V_\cS}d_R(\mu^*,V_\cS)^2$.
Since $d_R$ scales with $\|\delta^*\|$, attribution latency scales as $\|\delta^*\|^{-2}$. Eliminating ``an extra module also changed'' needs $T\gtrsim\big(\tfrac{\pi(\cS)}{\pi(\cS^*)}\tfrac{1-\beta}{\beta}\big)^{2/(k_\cS-k_{\cS^*})}$, so the prior over the size of change sets matters in practice.
\end{corollary}

\paragraph{Compensation-fraction test ($M=2$).} Let $f_m=\langle\hat\theta_m,\theta^*_m\rangle/\|\theta^*_m\|^2$. For a global learner whose stored contexts are $A=(\theta^*_1,0)$ and $B=(0,\theta^*_2)$, $f_1+f_2=w_A+w_B+w_{\new}(f^{\new}_1+f^{\new}_2)$. Exceeding $1$ requires the from-scratch branch to have learned more than one full perturbation. A factored learner reaches $f_1+f_2\to2$ as soon as identification completes. (Proof: the global learner's posterior-mean expression is $w_A A+w_B B+w_0\cdot0+w_{\new}\hat\theta^{\new}$; take inner products with $\theta^*_m$.) This is a behavioural test independent of savings, which context-free networks also show~\citep{shahbazi2026,wang2025ivry}. \citet{flanagan1999} trained a visuomotor rotation and a viscous curl field separately and then combined them. Their combined-block design admits this test. The scope of Proposition~\ref{prop:compose}(b) is learners with independent parameters per context; a shared hypernetwork~\citep{benad2026}, whose parameters are shared across contexts, lies outside this scope.

\paragraph{Sparse attribution as structured sparsity.} The change-set prior acts as a structured sparsity prior: single-module changes need distinct signature subspaces rather than full column rank, as in sparse recovery. Multi-module changes still need more channels.

\paragraph{Retrieval asymmetry.} For a stored context with mean $\mu_k$, the single-trial likelihood ratio at $r=\mu_k$ is $\N(0;0,R)/[(1-\eta)\N(\mu_k;0,R)+\eta\N(\mu_k;0,\lambda R)]$, which grows like $\exp(\|\mu_k\|^2_{R^{-1}}/2\lambda)$. With $n$ consistent trials, the evidence for creating a context grows roughly as $\tfrac n2\|\bar y\|^2_{R^{-1}}$ minus an Occam term, so the number of trials needed falls with error size.

%% file: supp/S_lemma.tex
\paragraph{A bound on context creation (cited in Section~\ref{sec:theory})}
\begin{lemma}[A single outlier creates a context only with bounded probability]\label{lem:persist}
Consider one trial with residual $r$ under \eqref{eq:obs} and two hypotheses: ``module $m$ switched to a new context'', with prior $\rho^{\new}_m=\rho_m\alpha_m/(n_m+\alpha_m)$ ($n_m$ the total use count of the module's stored contexts other than the current one), and ``no change'', with prior $1-\rho_m$. Let $C^{\new}=H_m\Sigma^{\new}_mH_m^\top+R$, $A=\frac{1-\eta}{\eta}\sqrt{\det(\lambda R)/\det C^{\new}}$, and let $s_m^2(r)=r^\top(\lambda R)^{-1}H_m\big((\Sigma^{\new}_m)^{-1}+H_m^\top(\lambda R)^{-1}H_m\big)^{-1}H_m^\top(\lambda R)^{-1}r$ be the size of $r$ along the module's signature. If $\lambda R\succeq C^{\new}$, then
\begin{equation}
\frac{P(\new\mid r)}{P(\text{no change}\mid r)}\le\frac{\rho^{\new}_m}{1-\rho_m}\Big(A+e^{s_m^2(r)/2}\Big).
\label{eq:createbound}
\end{equation}
If $r$ is drawn from the outlier component, $s_m^2(r)$ is stochastically dominated by $\chi^2_{k_m}$ with $k_m=\operatorname{rank}H_m$, so a single outlier lifts the posterior of a new context above $1/2$ with probability at most $P\big(\chi^2_{k_m}\ge2\log((1-\rho_m)/\rho^{\new}_m-A)\big)$, which is informative when $(1-\rho_m)/\rho^{\new}_m-A>1$.
\end{lemma}
\noindent The ``no change'' predictive $\mathcal N(0,R)$ assumes that the module sits at a context whose parameters equal the expressed setting (zero at the base) and are known exactly, and the two-hypothesis ratio bounds the engine's posterior over all hypotheses because adding hypotheses can only lower $P(\new\mid r)$. The second term, from a switch that coincides with an outlier, grows with the error along the signature. A single error of moderate size therefore leaves the memory unchanged under any creation threshold $\tau_{\mathrm{create}}\ge1/2$, but a large one can create a context, which is why the agents also use a persistence window that expresses a new setting only after it has persisted (\cref{sec:safeguards}). Retrieval is asymmetric: the single-trial evidence for a stored context with mean $\mu_k$ grows like $\exp(\|\mu_k\|^2_{R^{-1}}/2\lambda)$, so large familiar perturbations can be recalled in one trial whereas novel ones need several, the distinction between one-time and repeated errors proposed by \citet{mathis2026}. The precondition $\lambda R\succeq C^{\new}$ is sufficient rather than necessary. The arm ($\lambda R=0.125$, $\Sigma^{\new}=0.25$) and the LIBERO data lie outside it, and there the measured persistence window takes the lemma's place.

%% file: supp/B_details.tex
\section{Inference engine and implementation details}\label{app:engine}

\paragraph{Particles and merging.} Each particle stores the Gaussian over every context it created. Every five updates, contexts whose posteriors are indistinguishable are merged. A context indistinguishable from a locked base (squared Mahalanobis distance of its mean below its dimension) is folded into the base. Two contexts are merged when the distance between their means, under the summed covariance, is below the dimension. The merged posterior has precision $\Sigma_a^{-1}+\Sigma_b^{-1}$ and the corresponding precision-weighted mean; since both posteriors started from the new-context prior, this counts that prior twice, which makes the merged context slightly more certain than a joint fit of both contexts' data (by the prior's precision, 1 in whitened units, against data precisions that grow with every trial), and its covariance with the other modules' parameters is set to zero.

\paragraph{Engine versions.} All main results use the current engine, in which a merged context releases its parameter slots and every new context starts from a fresh identifier and the prior; both behaviours are covered by tests. The first three ablations of \cref{app:ablations} (the first three rows of \cref{tab:ablations}) use the preceding engine version, which keeps the slots of merged contexts and can pass a merged context's identifier and posterior to the next new context, and are compared, paired, against FCI on that same version. Learners without merging (single-context, gradient) are unaffected, and the LIBERO results of the global learner are bit-for-bit identical; in the pretrained-perception experiment of \cref{sec:learned}, its attribution error changes from 0.058 to 0.073. Between the versions, the results of FCI move by less than their confidence intervals:
\begin{itemize}
  \item closed-loop perturbed success 0.746 $\to$ 0.767;
  \item composition 4.0 $\to$ 4.4 trials with pretrained perception;
  \item composition 4.3 $\to$ 4.0 trials with learned modules at a fixed $\kappa=0.12$ (3.8 with $\hat\kappa$ measured per seed, as in \cref{sec:learned}).
\end{itemize}

\paragraph{Simulation harness.} When several simulators share a process, each owns an EGL rendering context and MuJoCo renders through the most recently created one. On LIBERO-spatial, all tasks share one asset set and the renders are pixel-identical in either case, which we verified. On LIBERO-10, whose scenes differ, each simulator activates its own context before rendering, and a regression test covers two simulators in one process.

\paragraph{Scaling with the number of modules.}\label{app:scaling} Synthetic linear-Gaussian channels with $M$ modules of dimension 2, $D=2M$ channels, random signatures and five seeds (\cref{tab:scaling}); FCI as in the arm's dimension sweep (100 particles, change sets of at most two modules). In the median, attribution and composition stay exact in this well-observed setting, with one of the ten single-change blocks at wrong-module share 0.92 ($M=3$) and 0.51 ($M=6$), and the time per trial grows faster than quadratically (least-squares log-log slope 3.6 over $M=3$--12, 3.8 between the end points and 5.2 from 6 to 12; 0.49\,s per trial at $M=9$ and 3.1\,s at $M=12$): the enumerated change sets grow quadratically, and each costs more as the state grows.

\begin{table}[ht]
\centering\small
\caption{Scaling of FCI with the number of modules $M$ (synthetic, five seeds).}\label{tab:scaling}
\begin{tabular}{lcccc}
\toprule
$M$ & change sets & s per trial & median wrong-module share & composition trials\\
 & per particle & & (single / composition) & to rel.\ error 0.2\\
\midrule
3 & 7 & 0.017 & $2\cdot10^{-5}$ / $1\cdot10^{-5}$ & 0.6\\
6 & 22 & 0.083 & $2\cdot10^{-5}$ / $7\cdot10^{-6}$ & 0.2\\
9 & 46 & 0.49 & $6\cdot10^{-6}$ / $1\cdot10^{-5}$ & 0.4\\
12 & 79 & 3.1 & $5\cdot10^{-5}$ / $3\cdot10^{-5}$ & 0.0\\
\bottomrule
\end{tabular}
\end{table}

\paragraph{Constants and how they were set.} \Cref{tab:provenance} lists every constant of FCI-F in closed loop on LIBERO. Only one continuous constant, the activation threshold $\tau$, was chosen by comparing outcomes. When per-module trackers with rebasing are enabled (\cref{tab:provenance}), committing a module to an unvalidated context shifts $\xi_m$ so that $\theta^c_m+\xi_m$ stays continuous instead of resetting to zero, while commits to validated contexts and relocking still reset $\xi_m$.

\begin{table*}[ht]
\centering\scriptsize
\caption{Constants of FCI-F in closed loop on LIBERO-spatial and how they were set. \emph{Measured}: by the agent on its own clean calibration episodes (closed-loop calibration; offline values in parentheses). \emph{Fixed}: set in advance by a stated rule or carried over unchanged from the idealised and learned-module experiments, never varied on LIBERO. \emph{Shared}: identical to the single-context baseline. \emph{Selected}: chosen by comparing outcomes on development seeds. All are frozen across suites; measured values are re-measured per suite and recompute from the stored calibration residuals in the code release (\texttt{cache/closed\_calib.npz} for LIBERO-spatial). Closed-loop sensitivity (LIBERO-spatial, seeds 0--9): with a window of 4 or 9 trials or a hazard of 0.0025 or 0.01, FCI-F's deviation changes by at most 0.04\,cm, and against the single-context learner it stays better on clean episodes ($-0.29$ to $-0.30$\,cm) and within $-0.01$ to $+0.04$\,cm of it under perturbation.}\label{tab:provenance}
\setlength{\tabcolsep}{3pt}\renewcommand{\arraystretch}{1.05}
\begin{tabular}{>{\raggedright\arraybackslash}p{0.11\linewidth}>{\raggedright\arraybackslash}p{0.23\linewidth}>{\raggedright\arraybackslash}p{0.29\linewidth}>{\raggedright\arraybackslash}p{0.31\linewidth}}
\toprule
group & constant & value & how set\\
\midrule
self-measurement & phase zero points and noise scales & 8 phases (speed quartile $\times$ recent gripper event) & measured\\
 & long-run noise factor (perception, dynamics) & 5.1, 1.0 (4.3, 1.0) & measured\\
 & outlier probability $\eta$, scale $\lambda$, core variance & 0.18, 9.0, 0.41 (0.16, 9.2, 0.43) & measured (EM)\\
 & persistence window $k$ & 6 (5) & measured: 95th percentile of clean burst lengths $+1$\\
 & observable adapter directions & 2 / 4 / 2 of 3 / 4 / 3 (goal 2 / 4 / 3; LIBERO-10 2 / 3 / 3) & measured: eigenvalues $\ge25\%$ of the module's largest (rule fixed)\\
context prior & switch hazard $\rho$ & 0.005 per trial & fixed (per-reach hazard of the arm, rescaled to 0.25\,s trials)\\
 & CRP concentration $\alpha$, new-context variance $\Sigma^{\new}$ & 1, $I$ & fixed\\
inference & particles; change sets enumerated & 200; at most two modules & fixed\\
 & merging & every 5 updates, squared Mahalanobis distance below the dimension & fixed\\
decision layer & commitment confidence; validation & 0.8; 5 confident trials & fixed (learned-module experiments)\\
fast layer & tracker variance $q$; reset variance & 0.002; 1.0 & shared with single-context (its default) and with the detection baselines\\
 & activation threshold $\tau$ & 0.99 & selected on seeds 0--9 (five thresholds), replicated on seeds 10--19\\
 & per-module trackers with rebasing & off in \cref{tab:closed}, the ablation and LIBERO-10; on for LIBERO-goal and recurring contexts & selected by a pre-stated non-inferiority rule on development data\\
agent & trial length; feedback gain; fusion weight & 5 steps; 8; 0.8 & fixed (the gain in a probe without learners)\\
\bottomrule
\end{tabular}
\end{table*}

\section{FCI and related methods}\label{app:related}
\Cref{tab:related} places FCI among the methods of \cref{sec:related}. Adapter-bank retrieval and fusion lie outside the baseline set. Prompt pools retrieve with keys learned during supervised training on each task, and adapter fusion weights adapters trained for known tasks using labelled data of the target task (a few examples in LoraHub); neither infers which module of a fixed agent changed. The robot agents receive no task identity and no labelled example of a change, and around the classifier the labels of a batch arrive only after its prediction, with no adapter trained for any change before deployment. In both, stored contexts are created online from prediction errors. The comparators that infer contexts from prediction errors without labels were run: the global context posterior, factorial switching with and without memory, independent per-module memory and detection with reset.

\input{supp/related_table}

\section{Ablations on LIBERO}\label{app:ablations}

All ablations run in closed loop on seeds 0--9 and are compared paired against FCI with constant contexts, on the same engine version. Under perturbation the single-context learner stays ahead of FCI with each variant (\cref{tab:ablations}).

\begin{table}[ht]
\centering\small
\caption{Closed-loop ablations (LIBERO-spatial).}\label{tab:ablations}
\resizebox{\linewidth}{!}{\begin{tabular}{lll}
\toprule
variant & change & paired result against FCI\\
\midrule
per-module persistence windows & windows 4 / 10 / 7, calibrated on false off-base runs & perturbed success $+0.012$; camera up, force down\\
uniform within-context drift & active context drifts, variance 0.002 & camera deviation $-0.52$\,cm; rotation $+0.34$\,cm; net within the interval\\
inferred drift class & static or drifting, inferred per context & every measure within its interval; rotation and force called drifting, camera static\\
affine perception adapter & offset plus a linear map of hand position & oracle camera $-1.0$\,cm; FCI camera success $-0.18$\\
\bottomrule
\end{tabular}}
\end{table}

\paragraph{Variants evaluated in development.} Besides the four variants of \cref{tab:ablations}, three further changes to FCI-F were evaluated against pre-stated development gates, which set them aside: an unattributed six-channel misfit regime with a fall-back to non-factored tracking (detection on LIBERO-10 slowed from 3 to 7 trials, and one misfit switch absorbed compositions); gating the fast correction on a global ``whether'' posterior with factored ``where'' (washouts on LIBERO-goal $-0.20$\,cm, LIBERO-spatial $+0.05$\,cm overall); and an early commitment gate based on context identity, replaced by the persistence of posterior mass off validated contexts.

\begin{figure}[ht]
\centering
\includegraphics[width=0.55\linewidth]{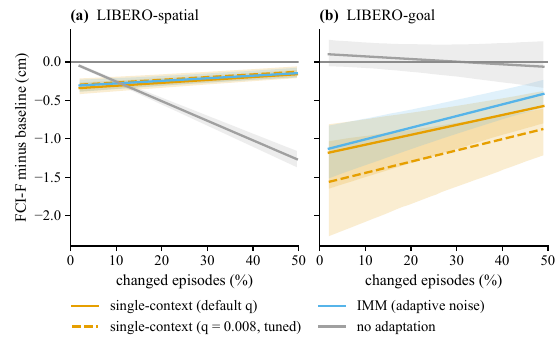}
\caption{FCI-F's expected deviation lies below every always-on learner's while at most about half the episodes carry a single-module change. Descriptive deployment model: expected deviation of FCI-F minus each baseline against the share of episodes with a single-module change, on (a) LIBERO-spatial and (b) LIBERO-goal (cycle: clean episodes from a fresh start, a change of 4 (spatial) or 3 (goal) episodes, one washout). Negative favours FCI-F; bands: 95\% cluster-bootstrap intervals; seeds: 20 against single-context on spatial, else 10 (on spatial, those used to choose $\tau$).}\label{fig:regime}
\end{figure}

\paragraph{Deployment regimes: sensitivity.} The analysis of \cref{fig:regime} takes the clean cost from the first episode of a stream, when no learner has adapted yet. Taking it instead from the second clean episode after a change (LIBERO-spatial, where the streams contain one), FCI-F's expected advantage at change shares of 5--50\% becomes 0.14--0.09\,cm against the default single-context learner, 0.21--0.10\,cm against $q=0.008$ and 0.10--0.07\,cm against IMM (intervals excluding zero up to 25\%), and 0.12--1.27\,cm against no adaptation.

\section{Pre-registered evaluations}\label{app:prereg}

Nineteen evaluations were specified before their data were generated: hypotheses, analysis, decision rules and frozen settings. \emph{Pre-registered} here means pre-specified in internal plans written into the project record before the data concerned existed; the plans are held in the project record and the code release rather than an external registry, and \cref{tab:amend} lists every change made after a plan was written. Plans were written into the project record before each run, with code hashes for all but the ablation and LIBERO-10; for P, R with D, and M the hashes refer to the tree of their date, as the shared engine files changed for F, and the later hashes (F and its replication, T, T$'$, V, O, C, A, the two arms of S, L, I, J with its amendment, J$'$, and W's closed-loop arm; fourteen of the nineteen evaluations) recompute from the original files. One further evaluation, K (\cref{app:reach}), consists of a plan, development runs and frozen code, and a further plan, Y (\cref{app:y}), of feasibility checks; neither is counted among the nineteen. References to the code release denote the archive to be released with the published version. From F on, a test also required the two-way bootstrap over seeds and clusters to count as confirmed. The LIBERO tests pair episodes across learners and use a bootstrap over (task, demonstration) clusters with Holm correction; L, I, J's linear arm and the offline-suite tests use a seed bootstrap. The two-way bootstrap was applied afterwards to every primary test of the earlier evaluations in \cref{tab:prereg} (the two-way $p$; a seed bootstrap for the offline tests P3 and G4). The LIBERO-spatial comparison of FCI-F with the single-context learner ($-0.11$\,cm) also holds over seeds ($p=0.015$). The plans, execution logs and analysis scripts are in the code release. \Cref{tab:ledger} lists every primary test with its interval and both $p$-values.

\paragraph{Labels} \emph{Pre-registered}: specified in a plan as above, before the data concerned existed. \emph{Pre-specified}: an analysis or secondary named in such a plan, or fixed before it was computed, outside the primary family. \emph{Exploratory}: without a plan written before the data (the arm and learned-module experiments of \cref{sec:experiments}, the self-measurements and the development probes). \emph{Post hoc} or \emph{descriptive}: computed after the data concerned were seen; no verdict is drawn from it. For a test, \emph{confirmed} means significant in the predicted direction by the plan's rule, and \emph{secondary} moved out of the primary family by the development rule or named as a secondary in the plan.

\paragraph{Statistics} A bootstrap $p$ is twice the smaller share of the 4{,}000 resamples that fall on either side of zero (non-inferiority: the share at or below the margin), so it resolves 0.0005 (one-sided 0.00025); a share of zero is printed as $<$.0005 before Holm, and after Holm over $m$ tests its bound is $m\times0.0005$. The cluster bootstrap resamples the (task, demonstration) clusters of the paired episodes; the two-way bootstrap multiplies multinomial weights over seeds and over clusters, so it also resamples the seeds, whose streams carry the learners' state across episodes.

\paragraph{Episodes shared by the LIBERO-spatial evaluations} Every closed-loop evaluation on LIBERO-spatial (H, R with D, M, F and its replication, S, J, J$'$, W, V, O, C) draws its episodes from the same 50 held-out (task, demonstration) pairs, and FCI-F's settings that were chosen by outcome (the activation threshold, per-module trackers with rebasing) were chosen on earlier evaluations of these pairs. New seeds give new streams, orders and cluster draws over these 50 pairs, so these evaluations replicate over streams; LIBERO-goal (P), LIBERO-10 (G), CIFAR-10.1 (I) and the offline evaluations' streams (T, T$'$, A, the offline arms of S and J) are data on which no setting was chosen. The activation threshold was chosen on seeds 0--9, which H also uses. On seeds 10--19 alone, FCI-F minus the single-context learner is $-0.336$\,cm on clean episodes (two-way $[-0.433,-0.255]$), $-0.016$ $[-0.091,+0.065]$ on perturbed episodes and $-0.131$ $[-0.196,-0.060]$ over all episodes, and FCI-F minus FCI is $+0.083$ $[+0.011,+0.166]$ in perturbed success (\cref{fig:frontier,tab:closed}; \texttt{libero/reporting\_checks.py}).

\paragraph{Reporting checks (post hoc)} \Cref{tab:reporting} gives, for the closed-loop tests of S, J and J$'$, both intervals, Holm applied to the two-way $p$ within each family, a seed-level sign-flip randomisation test, the pair dispersion in development and on test, and the power of the registered rule recomputed with the test dispersion. With Holm on the two-way $p$ every confirmation stands, J7 at 0.049. The pair standard deviation on test was 1.6 to 7.0 times its development value in J and J$'$ (S: 0.6 to 1.6 times), so power at the test dispersion is below the planned value there: J$'$1 0.34 (planned 0.91) and J8 0.14 (planned 0.84); in S, S1 and S4 have 0.73 and 0.62. At the test dispersion the J$'$ design detects differences of about 0.15\,cm over all episodes with power 0.8, which is the resolution of J$'$3 and J$'$4. The sign-flip test of the per-seed means gives $p=0.010$ for J$'$3 in the comparator's favour (FCI-F lower in 14 of 40 seeds) and $p=0.010$ for J$'$2 in FCI-F's favour (21 of 40). Of the registered predictions, the development rule entered six of the eight closed-loop predictions of S, all six confirmed (of the two moved, the window's effect on test is $-0.057$\,cm $[-0.085,-0.031]$ and commitment's $-0.027$ $[-0.066,+0.007]$; \cref{tab:switch}), the two of J's closed-loop arm by its fallback (J8 added; all three confirmed), and one of the four of J$'$ (J$'$1, confirmed). Across all 74 primary tests of the eighteen evaluations with a primary family (W's development rule left it empty; the ledger's rows without the quiet check Q and the equivalence statement A4) (\cref{tab:ledger,tab:ledger2}; $p$ from the normal approximation to the half of each interval that faces the null, the larger of the cluster and two-way values), Benjamini--Hochberg at 0.05 keeps 43 of the 45 confirmations (not R4, which holds over clusters only, and J7) and Benjamini--Yekutieli keeps 40 (nor U2, J6 and J$'$1; \texttt{paper/fdr\_sensitivity.py}). For J's sensitivity, a second exclusion rule, the 7 seeds with an independent-memory episode deviating more than 10\,cm, gives $-0.358$, $-0.119$ and $-0.251$\,cm for J6, J7 and J8 (two-way $p$ 0.026, 0.087 and $<$0.0005), beside the first rule's values in \cref{app:joint}.

\input{supp/reporting_table}

\paragraph{Plan texts} The plans are text files in the project record, with their execution logs appended below the frozen part; their SHA-256 values at submission, and those of the files that record each development rule's outcome, are listed in \texttt{PLAN\_HASHES.txt} of the code release.

\begin{table}[ht]
\centering\scriptsize
\caption{Changes made after a plan was written, with the data seen at the time and whether the change could favour FCI.}\label{tab:amend}
\setlength{\tabcolsep}{3pt}\renewcommand{\arraystretch}{1.05}
\begin{tabular}{>{\raggedright\arraybackslash}p{0.11\linewidth}>{\raggedright\arraybackslash}p{0.39\linewidth}>{\raggedright\arraybackslash}p{0.2\linewidth}>{\raggedright\arraybackslash}p{0.24\linewidth}}
\toprule
evaluation & change & data seen & could it favour FCI?\\
\midrule
H, G & code not frozen by hash & none & no (provenance only)\\
P, R with D, M & hashes refer to the tree of their date (shared engine files changed for F) & none & no (provenance only)\\
H to P (earlier evaluations) & two-way bootstrap over seeds and clusters added to every primary test; required for confirmation from F on & their test data & no; it can only remove a confirmation (R4 is confirmed over clusters only)\\
F replication & new evaluation after F's result & F's test data; none of its own & no; new seeds\\
T$'$ & new evaluation after T's result & T's test data; none of its own & no; new data\\
V & non-inferiority family (margin 0.05) added & development & yes: its tests pass when effects are small; the superiority family was kept and reported\\
C & new evaluation after O & O's test data; none of its own & no; new data\\
I & stationarity feasibility check redefined, with the values known & development & no effect on the tests; it decided whether the test ran\\
L & tuning grid extended for every learner; error measured relative to the nominal size of a change & development tuning & no; both apply to every learner alike\\
S & S5 and S6 moved to the secondary family & development & no; by the pre-specified development rule\\
S & the family and $N$ are recorded in \texttt{switch\_power.json}, written by the development rule's script and not covered by the closed-loop hash & development & no; the rule was fixed before the data, and the file's SHA-256 is listed in the release\\
J & definitions fixed in code before any development result was seen: a trial with no expressed compensation counts as wrong-module share 0, and the sanity condition as implemented (boundedness against the oracle norms; deviation not above no adaptation's, taken from S's development streams) & none & no; fixed before any data\\
J & comparator changed to the plan's alternative design (sequential updates) after the registered design exceeded the sanity bound on 3 of 360 development episodes; the alternative was written into the plan before any data & development & no; the alternative design deviated less (1.28 against 1.87\,cm over all development episodes)\\
J & J8 and J9 (all episodes) added & closed-loop development & yes: added where development showed FCI-F's lead; J4 to J7 were kept and are reported under both families\\
J$'$ & the offline radius (the closed-loop rule on the offline stream), power under the full confirmation rule, and seeds with a zero mean difference left out of the sign test, specified after the plan & none & no; fixed before any data\\
W & the calibrated comparator's base-prior variance defined per episode instead of per trial (the actuator's one-trial estimate has variance $2.4\times10^{8}$) & none (before any development run) & no; it sets the comparator's prior\\
W & W-B's third feasibility check given a numeric rule (half the smallest to twice the largest value of the three earlier suites) & none of LIBERO-object & no; it decided whether W-B ran\\
W & development rule's code brought in line with the plan's text (tests below power 0.8 move to the secondary family) and a minimum detectable difference added & development & no; it can only remove tests from the primary family\\
Y & LIBERO-goal's actuator and world perturbations lowered success by 0.12 (required 0.15) and were replaced once, as the plan allows, by S's perturbations at S's sizes; the force's oracle setting restored 65\% (required 70\%), and Y is reported up to this check & feasibility episodes & no; Y is reported up to its feasibility stage\\
I & feasibility check C1 computed as the plan states (median over drawn class-prior changes) after the first computation, from one fitted setting, gave a value below the threshold of 2 (printed 2.0) & development & no effect on the tests; it decided whether the test ran\\
I & I1's comparator fixed as the matched global posterior with trust region, the primary FCI's machinery, after the development check C7 had shown all-batch accuracies (the plan named the matched global posterior with trust region and with trackers) & development (C7) & yes: against the variant with trackers the composition lead is 1.3 points instead of 4.0; both are reported (\cref{tab:image})\\
\bottomrule
\end{tabular}
\end{table}

\input{supp/ledger_table}

\subsection{Ablation (LIBERO-spatial)}\label{app:ablation-prereg} Four variants of FCI-F differ in one ingredient each (\cref{tab:mechanism}). The streams are the six closed-loop experiments plus a memory suite with re-exposures, over 20 seeds and 1{,}100 paired episodes. The detection threshold (99th percentile of the clean per-module GLR statistic) and the energy gate (95th percentile) are calibrated on clean calibration episodes. The global posterior's single joint context uses the per-module hazard, so its prior change rate is a third of FCI's. This applies to H3, G3, R2 and D2, \cref{tab:closed-more} and \cref{fig:frontier,fig:paired}; evaluation M removes it for H3, R2 and D2 (below), F, T, T$'$, V, O, C and A use the matched rate, and the offline replays are reported at the matched rate (\cref{tab:offline}, which also gives the unmatched values). The 95th percentile for the energy gate was chosen offline, before any closed-loop run, from its opening rates on clean and perturbed replay streams (the 99th opened on 38\% of force trials).

\subsection{FCI against its ancestors (evaluation A)}\label{app:ancestors} Specified before any of its learners was run, with the code frozen and hashed; offline on LIBERO-spatial. Two ancestors of the engine run in their own form on the paper's offline streams. \emph{fswitch} is the engine's filter with one discrete chain per module and no lock, memory or gate: the base is estimated rather than pinned, a context the module leaves is forgotten, and the posterior mean is expressed every trial (hazard 0.005 as FCI, new-context prior $\N(0,I)$ in the observable basis, calibrated outlier model, change sets of at most two modules, 200 particles). \emph{fswitch-lock} pins the base at zero. \emph{Group lasso} minimises $\tfrac12\sum_{k}w_k\|y_k-H_k\theta\|^2_{R^{-1}}+\lambda\sum_m\|\theta_m\|_2$ over the last $K$ trials with the OSI baseline's outlier weights $w_k$, expressed every trial, plain and behind the energy gate; $K=5$, $\lambda=0.3$ were chosen on development seeds by the lowest composition time (grid $K\in\{5,10\}$, $\lambda\in\{0.3,1,3,10\}$: 14--42 trials, leak 0.09--0.26). Tests: on F's stream in recorded order (T's 300 seeds, 1{,}200 novel-composition pairs, metric and pairing as T) A1 FCI-F minus fswitch and A2 FCI-F minus group lasso, predicted negative; on the offline suite (50 new seeds, seed bootstrap) A3 FCI minus fswitch in trials to relative error 0.2 on the first composition, predicted negative, and A4 FCI minus group lasso in leak after single perturbations, an equivalence statement at $\pm0.02$; Holm over A1--A3, with the two-way bootstrap for A1 and A2. \Cref{tab:ancestors} gives the results. A1, A2 and A3 are confirmed, and on A4 the group lasso leaks more than FCI, outside the equivalence margin (0.22 against 0.002). Of the pre-specified secondaries, fswitch leads FCI-F on first exposures by 0.022 $[0.016,0.029]$ (fswitch-lock 0.033), since FCI-F expresses a new context only after its persistence window and fswitch expresses its posterior mean from the first trial, and FCI-F leads on re-exposures ($-0.015$ $[-0.022,-0.009]$). With the lock, novel-composition error moves by $-0.001$ $[-0.003,+0.002]$ and composition time by $+0.1$ trials $[-1.4,+1.6]$ (fswitch minus fswitch-lock, Holm $p=1.00$ for both), and the lock lowers false settings on clean streams (0.21 to 0.13), nuisance settings (0.13 to 0.07) and the aftereffect (0.14 to 0.05; FCI 0.05). The matched global posterior with trackers also leads fswitch on novel compositions ($-0.016$ $[-0.028,-0.006]$). Descriptively, fswitch's novel-composition error in T's shuffled order is 0.033 below its natural-order error.

\subsection{One mechanism at a time (evaluation S)}\label{app:switch} Specified before any of its data, with the code frozen and hashed (offline arm before its run, closed-loop arm after development and before the test). Each variant differs from FCI-F in one switch: \emph{no memory} (a module forgets a context when it leaves it, as R1), \emph{factoring} (the matched global posterior with FCI-F's per-module trackers, as M), \emph{lock} (every base context learnable with prior $\N(0,I)$), \emph{window} (a setting off the validated contexts is expressed after one trial instead of six), \emph{commitment} (the posterior mean is expressed every trial), \emph{gate} (the tracker acts on every module on every trial) and \emph{tracker} (FCI-F's filter and window without the tracker). A check before any data confirmed that the rebuilt FCI-F reproduces the frozen one trial by trial and that each variant changes only its switch.

\emph{Closed loop.} LIBERO-spatial with the paper's agent and closed-loop calibration. One 30-episode stream per seed changes the agent at every boundary: four first exposures, five re-exposures, four staggered compositions (one module joins a changed module, to a stored context, into a new combination), three returns of one module, one simultaneous new composition and its repeat, and twelve clean episodes. Each test pairs FCI-F with one variant on the episode class where its mechanism was predicted to act (\cref{tab:switch}); the prediction is negative for all. Holm over the family, cluster and two-way bootstraps, and the rule of F apply. A development stream (20 seeds, calibration demonstrations 40--44) fixed the family and $N$ by a pre-specified rule: a test enters if its developed estimate is at most $-0.02$\,cm and its simulated power reaches 0.8 at 150 seeds. The development estimates were $-0.06$ to $-0.79$\,cm for six tests, $-0.05$\,cm for the window (power 0.53 at 150 seeds) and $-0.015$\,cm for commitment, so the family is S1--S4, S7, S8. $N$ is the smallest seed count in $\{40,60,80,100,150\}$ at which every entered test reaches that power, here $N=80$ (seeds on held-out demonstrations 45--49). Predicted costs, stated before the data, were tested as secondaries. For factoring, these were the release when two modules return at once and the simultaneous repeat, where the global posterior retrieves its stored joint context. For the window and commitment, the cost was first exposures. For the lock it was the first clean episode, and for the gate first exposures and re-exposures.

\emph{Offline.} Evaluation A's streams and metrics in its affine perception layout, on new seeds (T stream 300, offline suite 100), with FCI-F (T stream) or FCI (offline suite) as reference. The family is OM1 (no memory, T stream, novel compositions), OM2 (no memory, offline suite, trials to compose) and OF (matched global, offline suite, trials to compose); the other variants and fswitch are secondaries. All nine primary tests are confirmed (\cref{tab:switch}).

Among the secondaries, the global posterior is 0.18\,cm $[0.14,0.23]$ better after a composition, when two modules return at once, and the difference on the simultaneous repeat is $+0.01$\,cm $[-0.11,+0.13]$. Over all 30 episodes FCI-F is lower by 0.066\,cm $[0.032,0.099]$ (two-way $[0.024,0.107]$) (clean episodes $+0.10$, global lower). The window and commitment cost 0.06 $[0.02,0.10]$ and 0.11\,cm $[0.05,0.16]$ on first exposures, and the lock and the gate showed no cost: FCI-F is lower than the learnable base on the first clean episode by 0.50\,cm and than the always-on tracker on first exposures by 0.14\,cm. Commitment latency after the boundary, on staggered compositions, is 2.6 trials for FCI-F, 5.7 for the global posterior and 5.9 without memory; on re-exposures it is 2.6, 1.2 and 6.3. Task success differs by at most 0.015 over all episodes except without the tracker ($+0.048$); on first exposures factoring and the tracker add 0.087 and 0.203. Offline, removing the lock changes composition time by $+0.4$ trials $[-1.2,+2.0]$, and the lock lowers the aftereffect from 0.19 to 0.06, false settings from 0.12 to 0.015 and nuisance settings from 0.10 to 0.02. Commitment and the window lower false settings from 0.12 and 0.10 to 0.015 at 2.9 and 0.9 trials of composition. The global posterior's aftereffect is lower (0.001 against 0.058).

\subsection{Joint posterior against independent memory (evaluation J)}\label{app:joint} Specified before any of its data, to test whether the joint posterior adds to one contextual learner per module where modules share channels, with the code frozen and hashed after the closed-loop development and before any test data; one test in each LIBERO arm was added after that development and before their test data (below, hashed again). \emph{Comparator.} Independent per-module memory (indep-F) is one single-module FCI-F per module with FCI-F's hazard, prior variance, outlier mixture, persistence window, gated tracker (activation 0.99, rebase, per-module tracker) and particle count, and change sets of one module. Each learner observes all channels with its own signature columns, so it subtracts the settings the others express. The registered design updated every learner on the residual at the joint expression; in closed-loop development its end settings exceeded the plan's sanity bound (five times the oracle's norm) on 3 of 360 perturbed episodes, where the actuator and world settings grew to norms of 5.7 and 7.6 (oracle at most 0.68 and 1.18) and cancelled on the shared step channel. The plan's alternative design, in which the learners update in turn within a trial on the residual the earlier ones leave, starting with a module that rotates every trial, stayed within the bound (largest ratio 4.5) and is the comparator of every primary test; the first design is a secondary comparator in the offline arms. A check before any data confirmed that with one module both designs reproduce FCI-F trial by trial.

\emph{Arms and tests} (FCI-F minus indep-F; every prediction negative except J3). \emph{Linear systems:} L's generator, stream and metric in the cells base, D2, D6 and M6, on 100 new seeds; indep-F's tracker variance by L's rule on L's development seeds; seed bootstrap and Holm over J1--J3. J1 is the relative error on first exposures in the base cell; J2 the wrong-module share there, per trial the share of the expressed compensation energy $\sum_m\|G_m\theta_m\|^2$ on modules that did not change; J3 the change of J1's difference from two to six channels, predicted positive because the lead should shrink as signatures overlap less. \emph{Offline:} F's stream on 300 new seeds with T's metric, Holm over J4, J5 and J9. J4 and J5 are the error and the wrong-module share at the episode's end on first exposures of the rotation or the force, which share the step channel after whitening, and J9 the error over all episodes. \emph{Closed loop:} S's stream, statistics and rule of F, Holm over J6--J8. J6 covers first exposures of a dynamics module, J7 staggered compositions in which a dynamics module joins, and J8 all 30 episodes. S's development rule kept neither J6 (developed $+0.08$\,cm) nor J7 ($-0.05$, power 0.08 at 150 seeds), so both stayed in the family at $N=80$ (seeds on demonstrations 45--49). Over all episodes the development difference was $-0.20$\,cm $[-0.25,-0.14]$, mostly from releases and recall; J8 and J9 were added then, before the test data of either LIBERO arm, and J8's simulated power at $N=80$ was 0.84.

\emph{Results} (\cref{tab:ledger2}). In closed loop J6 ($-0.58$\,cm $[-1.19,-0.17]$), J7 ($-0.15$ $[-0.24,-0.07]$, two-way $p=0.049$) and J8 ($-0.39$ $[-0.51,-0.30]$) are confirmed; success over all episodes differs by $+0.052$ $[0.037,0.066]$ (deviation 1.09 against 1.49\,cm, success 0.85 against 0.80). The differences are heavy-tailed. On J6's episodes the median is $+0.004$\,cm and FCI-F is lower in 49\% of pairs, with 12 of 160 pairs below $-2$\,cm and none above $+2$; over all episodes the median is $-0.044$ (64\%), and on releases, recall and compositions $-0.04$ to $-0.27$ (62--79\%). On the test seeds indep-F's end setting exceeded five times the oracle norm on 10 of 2{,}400 episodes (8 seeds, at most 10.8 times; 0 of 600 development episodes), with deviations up to 70.7\,cm; FCI-F's stayed within 2.6 times and 5.5\,cm. Without the 8 seeds that contain such an episode (post hoc), J6, J7 and J8 are $-0.31$, $-0.13$ and $-0.28$\,cm (two-way $p$ 0.043, 0.030 and $<0.001$). Perception first exposures, on channels of their own and predicted near zero, differ by $-0.14$\,cm (median $-0.01$). Offline, J4 ($-0.153$ $[-0.193,-0.117]$), J5 ($-0.105$ $[-0.138,-0.075]$) and J9 ($-0.068$ $[-0.076,-0.059]$) are confirmed (medians $-0.013$, 0.000 and $-0.005$); perception first exposures differ by $-0.023$. Factorial switching that keeps its regimes, with joint inference, a learnable base and the posterior mean expressed (fswitch with memory, secondary), has lower offline error than FCI-F by 0.030 $[0.026,0.034]$ over all episodes (0.019--0.039 by class; on first exposures of perception FCI-F is lower by 0.019) and a wrong-module share higher by 0.009. In the linear systems J2 is confirmed ($-0.044$ $[-0.069,-0.020]$), J1 is $+0.005$ $[-0.005,+0.017]$ (Holm $p=0.35$), and J3, predicted positive, is $-0.047$ $[-0.071,-0.023]$ (Holm $p<0.0005$): indep-F is ahead on first exposures with two channels ($+0.044$) and level with six ($-0.003$). FCI-F leads on re-exposures ($-0.023$ to $-0.038$ by cell), compositions ($-0.033$ to $-0.069$) and over all blocks ($-0.013$ to $-0.020$). Over seeds (post hoc; per-seed mean differences, sign test), FCI-F is lower in 44 of 80 seeds on J6's episodes ($p=0.43$), 51 of 80 on J7's ($p=0.018$) and 77 of 80 over all episodes (J8, $p<0.001$), and offline in 205 of 300, 197 of 299 (one seed without a difference) and 281 of 300 seeds for J4, J5 and J9 (each $p<0.001$).

\subsection{Bounded independent memory and factorial switching with memory (evaluation J$'$)}\label{app:jprime} Specified after J's results and before any of its own data, to test whether FCI-F's closed-loop lead over independent per-module memory remains when the independent settings cannot grow without bound, and how FCI-F compares in closed loop with factorial switching that keeps its regimes; the code was frozen and hashed after the development stage and before any test data. \emph{Learners.} Bounded independent memory is J's comparator (sequential updates) with each module's expressed setting, committed context plus tracker, projected inside each single-module learner onto a ball in physical adapter coordinates, so that the learner's compensation-corrected signal uses the projected setting. The radius is twice the module's largest oracle-setting norm over the stream's conditions (perception 1.00, actuator 1.36, world 2.36), and the adapter map is block-diagonal by module, so the projection is Euclidean. Factorial switching with memory (fswitch with memory) is J's secondary comparator (joint inference over per-module chains, regimes kept, learnable base, posterior mean expressed every trial); with FCI-F's gated per-module tracker added (fswitch with memory and tracker) it is FCI-F with the lock and commitment, and with them the window, removed. Checks before any data confirmed that without a cap the bounded learner reproduces J's comparator trial by trial, that a binding cap keeps every setting within its ball, and that fswitch with memory and tracker reproduces fswitch with memory when its tracker is held at zero.

\emph{Tests} (FCI-F minus comparison, deviation in cm, all predicted negative). S's stream, statistics and rule, with a co-criterion: a test is confirmed only if, in addition, the per-seed mean differences favour FCI-F in a majority of seeds with a two-sided sign test $p<0.05$. J$'$1 compares bounded independent memory over all 30 episodes, J$'$2 the same on first exposures of a dynamics module (J6's class), J$'$3 fswitch with memory and tracker over all episodes, and J$'$4 fswitch with memory over all episodes. In development (seeds 3200--3219, with FCI-F's rows from J) every comparator passed the sanity condition: perturbed episodes deviated 1.25--1.35\,cm (no adaptation 4.82), and no end setting exceeded five times the oracle norm. The development rule of S, with power computed under the full rule, kept J$'$1 (developed $-0.145$ $[-0.191,-0.101]$, power 0.91 at 40 seeds) and moved J$'$2 (developed $+0.105$), J$'$3 ($-0.032$, power 0.09 at 150 seeds) and J$'$4 ($-0.033$, 0.17) to the secondary family; the test ran on 40 new seeds (3400--3439, demonstrations 45--49).

\emph{Results} (\cref{tab:jprime}). J$'$1 is confirmed: $-0.184$\,cm $[-0.244,-0.109]$, two-way $p=0.020$, FCI-F lower in 36 of 40 seeds (sign test $p<0.001$, median seed difference $-0.205$); mean deviation is 1.14 against 1.32\,cm and success 0.86 against 0.81. The difference lies on clean episodes after a change ($-0.317$, 39 of 40 seeds), first exposures ($-0.222$), one module's return ($-0.189$), the simultaneous repeat ($-0.368$) and in onset deviation ($-0.160$); on the first clean episode, before any change, it is $+0.002$ (post hoc). The projection was active on 1.1\% of trials (actuator 0.8\%, world 0.3\%, perception 0.0\%; 4.6\% on first exposures of a dynamics module). J$'$2 is $-0.308$ $[-0.529,-0.117]$ over clusters, with two-way interval $[-0.742,+0.021]$ and two-way $p=0.066$ (FCI-F lower in 21 of 40 seeds). Against factorial switching with memory FCI-F differs by $+0.056$ with the tracker (J$'$3; cluster interval $[+0.001,+0.139]$, two-way $[-0.011,+0.196]$, two-way $p=0.14$, FCI-F lower in 14 of 40 seeds) and by $0.000$ without it (J$'$4; cluster $[-0.035,+0.041]$, two-way $[-0.073,+0.116]$; 21 of 40). With the same tracker, FCI-F deviates more at the onset of a change (first exposures $+0.147$, two-way $p=0.011$; re-exposures $+0.166$; onset deviation $+0.168$, FCI-F lower in none of the 40 seeds) and less on the first clean episode ($-0.438$ $[-0.536,-0.349]$, 40 of 40 seeds; post hoc) and on clean episodes after a change ($-0.031$ $[-0.059,-0.005]$, two-way $p=0.13$); success differs by $-0.001$. S measured these costs and benefits one switch at a time, each with the other switches on: commitment and the window cost 0.11 and 0.06\,cm on first exposures, and the locked base lowers deviation on the first clean episode by 0.50\,cm and on clean episodes after a change by 0.07\,cm (\cref{app:switch}). Over all episodes, removing the lock alone raised deviation by 0.066\,cm in S, while removing it together with commitment and the window lowers deviation by 0.056\,cm here (on other seeds); W measured both switches on the same seeds and found the lock's effect the same with and without commitment (interaction $-0.007$\,cm), with commitment raising deviation by about 0.05\,cm (\cref{app:w}). No comparator's end setting exceeded five times the oracle norm (0 of 1{,}200 episodes each); FCI-F's did once (5.1 times, on a simultaneous camera shift and rotation, deviation 20.3\,cm). Offline, on J's stream and metric (300 new seeds, secondary), FCI-F's error is lower than bounded independent memory's by 0.043 $[0.038,0.049]$ (276 of 300 seeds; J's unbounded comparator 0.068), with the projection active on 1.7\% of scored trials, and higher than fswitch with memory and tracker's by 0.010 $[0.007,0.013]$ (fswitch with memory 0.030). That metric scores perturbed episodes only, so it omits the clean episodes on which the lock acts.

\emph{Post hoc, descriptive.} Against fswitch with memory and tracker, FCI-F's difference is $-0.031$ on the 440 clean episodes after a change and $+0.137$ $[+0.033,+0.365]$ (two-way) on the 720 changed episodes. In a mix of these two classes the two learners are level when 19\% of episodes contain a change (seed bootstrap $[5\%,37\%]$; 60\% in this stream), and over the 29 episodes after the first clean one FCI-F deviates 0.073\,cm $[0.004,0.217]$ more (two-way $p=0.029$; lower in 9 of 40 seeds). Without the tracker, fswitch with memory is level with FCI-F in both classes ($-0.021$ and $+0.036$). On clean episodes after a change, some module is committed off its base on 5.8\% of FCI-F's trials and at 3.2\% of its episode ends, against 24.5\% and 17.0\% for bounded independent memory, whose modules are all back at their base after 7.8 trials on average (FCI-F 2.6). On changed episodes, a module that the condition leaves at its base is committed off it on 4.1\% of FCI-F's trials and on 17.3\% of the independent learners'. For fswitch with memory and tracker the two shares are 27.2\% and 18.5\%, but its base is learnable and is not merged with nearby contexts, so a context other than its base need not express a different setting.

\input{supp/jprime_table}

\subsection{Lock and commitment against a calibrated comparator, detection with a return, and engine checks (evaluation W)}\label{app:w} Specified after J$'$'s results and before any of its own data, in three arms; the closed-loop arm's code was frozen and hashed after its development and before its test data.

\emph{Closed loop on LIBERO-spatial (W-A).} S's agent, closed-loop calibration, 30-episode stream and statistics, on 150 new seeds (3700--3849, demonstrations 45--49; development seeds 3600--3619 on demonstrations 40--44). Six learners: FCI-F; FCI-F without the lock (every base learnable, prior $\mathcal N(0,I)$; S4's variant); FCI-F without commitment (the posterior mean expressed every trial; S6's variant); fswitch with memory and tracker (J$'$3's comparator); the same with a calibrated base prior and merging into the base; and detection with a return. The calibrated base prior is $\mathcal N(0,s_m^2I)$, with $s_m^2$ the variance over the 50 clean closed-loop calibration episodes of the least-squares setting that module $m$'s channels support over one episode (perception $5.7\times10^{-5}$, actuator $1.3\times10^{-3}$, world $2.6\times10^{-3}$ in whitened units, against the frozen prior's 1), and contexts whose mean lies within Mahalanobis distance below the dimension of the base's mean are merged into the base by FCI's rule. The plan defined $s_m^2$ over single trials; on one trial the actuator's four coordinates are seen through three channels, so that estimate has variance $2.4\times10^{8}$, and the per-episode definition replaced it before any development run (\cref{tab:amend}). Detection with a return is H2's per-module GLR detection with a reset, plus a return of a module to its base, with its tracker released, once the GLR statistic at the base setting has stayed below its threshold for $w$ consecutive trials; it was tuned on seeds 3600--3609 over thresholds at the 95th, 99th and 99.9th percentile of the clean statistic and $w\in\{3,6,12\}$ by the lowest mean deviation (chosen: 99th, $w=3$, 1.10\,cm; the other eight 1.17--1.51\,cm).

\emph{Tests} (\cref{tab:w}): W1, FCI-F minus the calibrated comparator, with a registered decision: FCI-F lower if the two-way 95\% interval lies below zero, the comparator lower if it lies above, otherwise equivalent within 0.10\,cm if the 90\% interval lies within $\pm0.10$\,cm, otherwise inconclusive; W2 and W3, the lock with commitment (FCI-F minus no lock, predicted negative) and without it (no commitment minus fswitch with memory and tracker, two-sided); W4, their interaction (predicted negative); W5, FCI-F minus detection with a return (two-sided); W6, the calibrated comparator minus fswitch with memory and tracker on the first clean episode (predicted negative), a check that the calibration acts. \emph{Power rule:} S's development rule with the simulated pair differences at twice the development dispersion (the test-to-development ratio was 1.6 to 7.0 in J and J$'$), a seed random effect with the development seeds' between-seed variance, and $N$ at least 80; a test whose power stays below 0.8 at 150 seeds moves to the secondary family with its minimum detectable difference. In development W1 to W6 were $+0.025$, $-0.047$, $-0.019$, $-0.028$, $-0.043$ and $-0.289$\,cm. The probability of W1's ``equivalent'' outcome at a true difference of zero was 0.29 at 150 seeds, and the confirmation power of W2 to W6 was at most 0.10, because the simulated cluster effect does not shrink with $N$ over the 50 test clusters; $N$ was therefore the cap, 150, and the primary family is empty. With 50 test clusters the simulated cluster term alone sets a floor of about 0.1\,cm on the difference the rule can detect (planned minimum detectable differences 0.11 to 0.17\,cm against developed effects of 0.02 to 0.05\,cm); on test, W3, W5 and W6 have two-way $p\le0.005$ and sign-flip $p<0.001$. Before the freeze the rule's code was brought in line with the plan's text (tests below power 0.8 move to the secondary family); the power table is unchanged (\cref{tab:amend}).

\emph{Results} (\cref{tab:w}; all secondary). W1 is $+0.025$\,cm, two-way 95\% $[-0.035,+0.067]$ and 90\% $[-0.021,+0.059]$, so by its registered rule FCI-F and the calibrated comparator are equivalent within 0.10\,cm (FCI-F lower in 56 of 150 seeds), and W6 shows the calibration acting ($-0.347$\,cm on the first clean episode, 145 of 150 seeds). The lock lowers deviation by 0.050\,cm with commitment (W2, two-way $p=0.026$, 115 of 150 seeds) and by 0.043\,cm without it (W3, $p=0.005$, 112 of 150), with an interaction of $-0.007$ $[-0.060,+0.043]$ (W4). Commitment raises the mean deviation by 0.049\,cm with the lock and 0.056\,cm without it (levels in \cref{tab:w}; descriptive): it lowers deviation on the first clean episode (0.45 against 0.54\,cm with the lock) and raises it on first exposures (1.30 against 1.17\,cm). The lock acts on clean episodes (W2: first clean episode $-0.481$, all clean episodes $-0.094$; W3: $-0.356$, $-0.071$). Against the calibrated comparator, FCI-F deviates 0.098\,cm $[0.041,0.166]$ less on the first clean episode and 0.140 $[0.067,0.206]$ more on first exposures, 0.233 $[0.070,0.612]$ more on repeated simultaneous compositions and 0.190 $[0.160,0.220]$ more at the onset of a change, with success $-0.004$ $[-0.020,+0.013]$; in a mix of clean episodes after a change ($-0.022$\,cm) and changed episodes ($+0.060$) the two are level when 27\% of episodes contain a change (seed bootstrap $[10\%,66\%]$; 60\% in this stream; J$'$'s post hoc value for the uncalibrated comparator was 19\%). FCI-F deviates 0.138\,cm $[0.043,0.310]$ less than detection with a return (W5, $p<0.001$, 115 of 150 seeds), on every class except the repeated simultaneous composition (clean episodes $-0.106$, re-exposures $-0.171$), with success $+0.014$ $[-0.008,+0.037]$. On changed episodes the detector keeps a module that the condition leaves at its base off it on 52\% of trials (FCI-F 4\%, calibrated comparator 10\%), and on clean episodes after a change 30\% (FCI-F 6\%, calibrated comparator 15\%). At the test's dispersion the design detects differences of 0.04 to 0.19\,cm with power 0.8 (\cref{tab:w}).

\input{supp/w_table}

\emph{Engine checks offline (W-C; descriptive).} (i) \emph{Calibration of the change-set posterior.} In L's base cell (100 new seeds), the posterior probability of each of the eight sets of modules off their base was compared with the truth (the modules the stream's condition changes) over 400-trial streams. Its expected calibration error (ten bins) is 0.017 $[0.013,0.021]$ with FCI-F's 100 particles and 0.034 $[0.031,0.036]$ with 2{,}000 (Brier 0.41, 0.35); above a stated probability of 0.4 the observed frequency exceeds it (100 particles: 0.55 stated, 0.63 observed; 0.85, 0.91), and in the 0.1--0.2 bin it is lower (0.14, 0.09). The switch event (the engine's change set) has an expected calibration error of 0.009 with either particle count. On six-trial windows around a first change, compared with exact enumeration of assignment and outlier histories (at most $10^5$ histories, discarded mass at most $10^{-4}$ per stream), the total variation distance of the off-base posterior is 0.006--0.017 per trial with 2{,}000 particles and 0.022--0.072 with 100, and the expected calibration error there is 0.062 for the exact posterior, 0.062 with 2{,}000 particles and 0.063 with 100, so the miscalibration on these windows is the exact posterior's, not the particle approximation's. (ii) \emph{Particles and the new-context variance} (\cref{tab:wc}, top; J's offline stream, 100 new seeds). Between 50 and 400 particles FCI-F's error changes by at most 0.0015 of the RMS compensation (level 0.306); quartering or quadrupling the new-context variance changes it by $-0.004$ and $+0.007$. Factorial switching with memory moves by at most 0.005, and its error is 0.028 to 0.038 below FCI-F's at every configuration, while its share of false actuator and world settings on clean episodes is 0.20 to 0.26 against FCI-F's 0.09 to 0.14. (iii) \emph{What the joint posterior adds} (\cref{tab:wc}, bottom). Setting the cross-module covariance of the context update to zero changes FCI-F's error by $-0.002$, and giving the bounded independent learners FCI's change-set prior, computed from the other modules' single-module evidence before each update, changes theirs by $-0.0001$, while FCI-F without the covariance stays 0.040 below bounded independent memory. On this stream the joint likelihood of the change set therefore carries FCI-F's lead over independent learners, not the covariance or the shared prior. (iv) \emph{Per-seed values of \cref{fig:learned}.} The figure's intervals come from the per-seed output of its 40 runs, which reproduces every stored summary exactly.

\emph{Replication on LIBERO-object (W-B; feasibility checks).} The agent was built on LIBERO-object as on LIBERO-goal (keypoint head and step model on demonstrations 0--39, calibration on 40--44), and three checks were fixed before any of its data: (1) a median keypoint error below 1.0\,cm on clean calibration frames; (2) on demonstrations 40--44, each of S's four single perturbations lowers success without adaptation by at least 0.15, and the condition's oracle setting restores at least 70\% of the drop; (3) every module has an observable direction, and the closed-loop self-measurements lie within half the smallest and twice the largest value of the three earlier suites (a numeric rule set by the authors before any LIBERO-object data). Check 1 passed (0.46\,cm) and check 3 passed (dimensions 2, 3, 2; long-run factors 5.71 and 1.00, core variance 0.32, outlier probability 0.13, scale 17.3, window 5). In check 2, with clean success 0.98, the camera shift lowered success to 0.00 and its oracle setting restored 88\% of the drop, the rotation 0.32 and 97\%, the force 0.12 and 86\%, and the 5\,cm vertical camera shift (camera$_z$) 0.24 and 49\% (oracle success 0.60; deviation 4.34 to 1.66\,cm). On LIBERO-spatial, with the same perception adapter, the oracle setting restores 99\% of camera$_z$'s drop (R's stored rows: 0.23 without adaptation, 0.92 with the oracle setting, 0.93 clean). By its plan's rule W-B is reported up to check 2: on LIBERO-object the perception adapter's linear setting compensates half of a vertical camera shift.

\subsection{Replication on LIBERO-goal (evaluation Y; feasibility checks)}\label{app:y} Specified before any of its own data, Y was planned to replicate S's six primaries and J$'$1 on LIBERO-goal, on whose test episodes no setting was chosen, with the agent of P unchanged and S's stream mapped to LIBERO-goal's conditions, and to test the lock at deployment start against W's calibrated comparator. Its feasibility rule was W-B's: on demonstrations 40--44, each single condition lowers success without adaptation by at least 0.15 and its oracle setting restores at least 70\% of the drop. With clean success 0.86 (50 episodes per row), the camera shifts passed (diagonal 0.32 to 0.76 with the oracle, restoring 81\%; mirrored 0.24 to 0.82, 94\%; turned 0.14 to 0.78, 89\%), and LIBERO-goal's actuator and world perturbations (0.3\,rad rotation, 14\,N diagonal force) lowered success to 0.74 (a drop of 0.12). In the one substitution the plan allowed, made after these feasibility episodes, S's own perturbations replaced them: the 0.5\,rad rotation met the rule (0.62 to 0.86, restoring 100\%), and for the 15\,N force the oracle setting restored 65\% (0.52 to 0.74). Y is therefore reported up to its feasibility stage (\cref{tab:amend}); with W-B, the closed-loop mechanism and comparator results (S, J, J$'$, W) rest on LIBERO-spatial.

\subsection{Whole-stream outcomes by deployment}\label{app:wholestream} \Cref{tab:wholestream} gives each deployment's success or accuracy over all episodes or batches of its evaluation's stream. Over these streams FCI-F (FCI around the classifier) is within 0.05 of the best adaptive comparison in every deployment: behind it by 0.004 on S's stream (W), 0.029 (V) and 0.038 (O) around the VLA, 0.002 around the classifier and 0.049 on LIBERO-10 (against the single-context learner, two-way $[-0.134,+0.034]$), and ahead by 0.019 in C; it closes about half of the gap between no adaptation and the oracle around the VLA. The class-level effects of the main text arise in classes that these streams contain often by design (18 of 30 episodes of S's stream change the agent), so whole-stream levels depend on the mix of classes (\cref{fig:regime} gives a descriptive model of that dependence).

\input{supp/wholestream_table}

\subsection{A family of modular linear systems (evaluation L)}\label{app:linear} Its tests L1--L5 are stored as G1--G5 in the code release (\texttt{regime/}), unrelated to LIBERO-10's G1--G4. Specified before any of its data, with the code frozen and hashed after development and before the test, to test the conditions of \cref{sec:theory} in systems with no application attached. The agent has $M$ modules of $p$ parameters and $D$ channels. On trial $t$ a state $s_t$ on the circle modulates every module through the $p$ orthonormal Fourier features $f(s_t)$ of the arm's dimension sweep, module $m$ loads on the channels with a unit vector $h_m$ drawn per seed, and $y_t=\sum_m h_m f(s_t)^\top\theta^*_{m,t}+\varepsilon_t$ with $\varepsilon_t\sim(1-\eta)\N(0,I)+\eta\N(0,25I)$. A change of module $m$ draws $\theta^*_m\sim\N(0,(a^2/p)I)$, $a=2$, so that its effect has RMS $a$ for every $p$. Each stream has ten blocks of 40 trials (clean, A, clean, B, clean, A, B, clean, A+B, clean): first exposures, re-exposures and a first composition of the two stored settings. From a base cell ($M=3$, $D=3$, $p=3$, a new state on every trial, $\eta=0.05$) one condition changes at a time: $D\in\{2,6\}$; one state per block or a random walk of 0.1\,rad per trial; $p\in\{1,9\}$; $\eta\in\{0,0.2\}$. A benign corner ($D=6$, one state per block, $p=1$, $\eta=0$) and six modules ($D=6$) complete eleven cells. The learners are FCI-F as in the arm's dimension sweep (hazard 0.02 per module, change sets of at most two modules, 100 particles, window 3, per-module trackers), the matched global posterior with the same trackers, FCI-F without memory and the single-context learner, with two references: no adaptation, and an oracle that knows which modules are changed and when a context recurs and estimates their settings exactly. Every learner is given the generating noise mixture. Each learner's tracker variance $c\cdot0.002/p$ is chosen per cell on development seeds 100--109 by the lowest mean error over the stream, $c\in\{0.25,0.5,\dots,128\}$. The metric is $\|G_t(\hat\theta_t-\theta^*_t)\|/a$ with $G_t$ the trial's signature, the error of the expressed compensation relative to the size of a change (on clean trials the false compensation); changed blocks are averaged over their first 20 trials. Two rules of the plan were amended on development seeds before the test: the grid, registered up to $c=8$, where 29 of 44 choices lay, was extended, and the denominator, registered as the block's realised RMS signal, became $a$, because that signal approaches zero when the state is constant within a block or $p=1$.

Each primary test takes a paired difference at the three levels of one condition and tests its contrast, last level minus first, by a seed bootstrap (40 test seeds, Holm over five; \cref{tab:linear}). The predictions were that the first-exposure lead over the single-context learner shrinks as channels are added (L1, positive contrast), that the composition lead over the matched global posterior grows with turnover (L2) and with $p$ (L3), that the clean-block lead over the single-context learner grows with the outlier rate (L4), and that memory's lead on re-exposures grows with $p$ (L5). L3 and L5 are confirmed: the composition difference moves from $+0.03$ at $p=1$ to $-0.18$ at $p=9$, and memory's from $+0.03$ to $-0.16$. L1's contrast, predicted positive, is $-0.151$ $[-0.202,-0.101]$ (Holm $p<0.0005$): with two channels for three modules FCI-F is behind the single-context learner on first exposures by 0.09 $[0.05,0.12]$, and with six it is ahead by 0.06 $[0.03,0.10]$. With $D=2$ each module's signature lies in the span of the other two, so a single-module change is separated from a two-module change only polynomially (Proposition~\ref{prop:ident}b); Corollary~\ref{cor:sparse} concerns where compensation is placed, which this metric does not score. L2's contrast is $-0.019$ $[-0.090,+0.055]$ and L4's $+0.004$ $[-0.011,+0.018]$ (Holm $p=1.00$ for both). The composition difference is $-0.05$, $+0.05$ and $-0.07$ from constant to fast states, and the clean-block difference $-0.23$, $-0.22$ and $-0.23$ at the three outlier rates; the single-context learner, given the same outlier mixture, is as robust to outliers as FCI-F.

\begin{figure*}[tp]
\centering
\includegraphics[width=\linewidth]{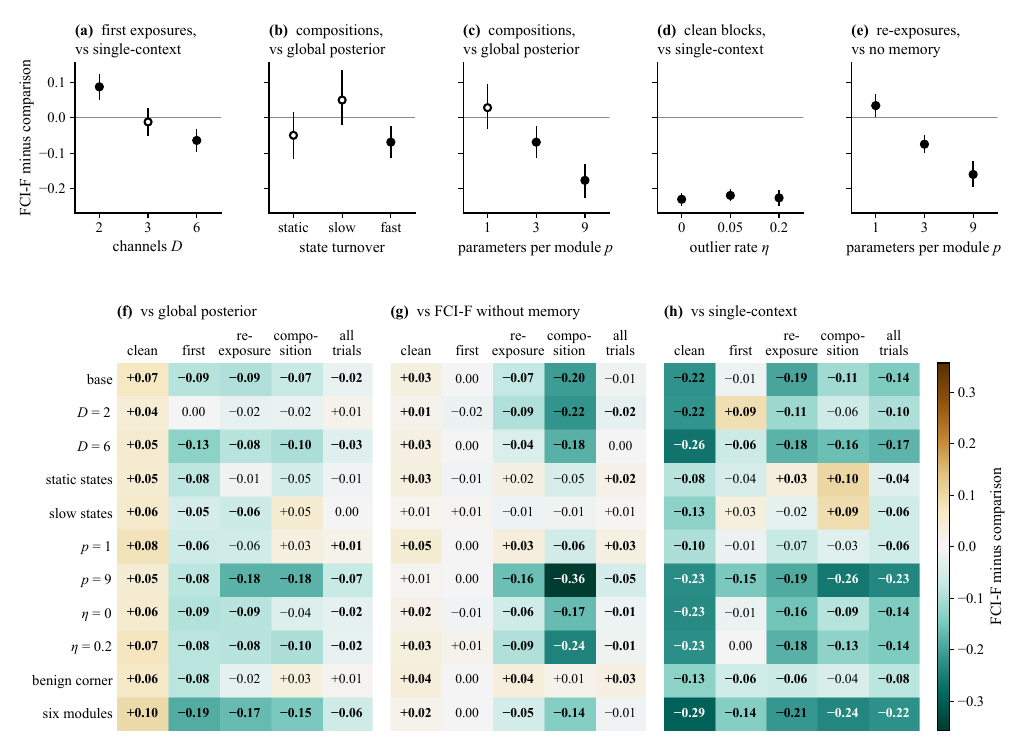}
\caption{Modular linear systems (evaluation L, \cref{app:linear}; 40 seeds). (a--e)~The five primary differences, FCI-F minus comparison, at the three levels of the swept condition (95\% seed-bootstrap intervals; filled where the interval excludes zero). (f--h)~FCI-F minus each comparison by cell and episode class (changed blocks over their first 20 trials, clean blocks whole, and all trials); bold where the interval excludes zero. Error of the expressed compensation relative to the size of a change; negative favours FCI-F.}\label{fig:linear}
\end{figure*}

Among the pre-specified secondaries (\cref{fig:linear}), in the benign corner FCI-F and the matched global posterior are equivalent over all trials at $\pm0.05$ ($+0.006$ $[-0.005,+0.018]$), and FCI-F is 0.08 below the single-context learner (0.13 on clean blocks). Over all trials FCI-F is below the single-context learner in every cell ($-0.035$ to $-0.235$) and below the matched global posterior in six cells ($-0.02$ to $-0.07$), level with it in four and above it at $p=1$ ($+0.014$ $[+0.001,+0.028]$). On first exposures it leads the global posterior in ten cells ($-0.05$ to $-0.19$), and on clean blocks the global posterior expresses less in every cell (by 0.04--0.10). Memory adds 0.006--0.047 of false compensation on clean blocks and lowers composition error in ten cells (the interval excludes zero in eight). With constant or slowly changing states the single-context learner composes better than FCI-F ($+0.10$ $[0.05,0.16]$, $+0.09$ $[0.02,0.17]$). With six modules FCI-F leads the global posterior by 0.19 on first exposures and 0.15 on compositions, at 115 against 15\,ms per trial. FCI-F remains 0.17--0.25 above the oracle over all trials and 0.25--0.54 on compositions.

\begin{table*}[tp]
\centering\footnotesize
\caption{Modular linear systems (evaluation L, \cref{app:linear}; 40 seeds, seed bootstrap, Holm over five). Each test is the paired difference FCI-F minus comparison, in error of the expressed compensation relative to the size of a change, at the three levels of one condition; the contrast is the difference at the last level minus that at the first. Bold: confirmed (Holm $p<0.05$ with the predicted sign).}\label{tab:linear}
\setlength{\tabcolsep}{2.5pt}
\begin{tabular}{lllcllc}
\toprule
test & condition & episodes, comparison & pred. & contrast $[95\%]$ & Holm $p$ & at the three levels\\
\midrule
L1 & $D$: 2, 3, 6 & first exp., single-context & $+$ & $-0.151$ $[-0.202,-0.101]$ & $<$.001 & $+0.087$, $-0.012$, $-0.064$\\
L2 & states: constant, slow, fast & compos., matched global & $-$ & $-0.019$ $[-0.090,+0.055]$ & 1.00 & $-0.049$, $+0.050$, $-0.069$\\
L3 & $p$: 1, 3, 9 & compos., matched global & $-$ & $\mathbf{-0.205}$ $[-0.285,-0.130]$ & $<$.001 & $+0.029$, $-0.069$, $-0.176$\\
L4 & $\eta$: 0, 0.05, 0.2 & clean blocks, single-context & $-$ & $+0.004$ $[-0.011,+0.018]$ & 1.00 & $-0.229$, $-0.219$, $-0.226$\\
L5 & $p$: 1, 3, 9 & re-exposures, no memory & $-$ & $\mathbf{-0.194}$ $[-0.244,-0.143]$ & $<$.001 & $+0.034$, $-0.074$, $-0.160$\\
\bottomrule
\end{tabular}
\end{table*}

\subsection{A frozen image classifier (evaluation I)}\label{app:image} Specified before any of its data, with a feasibility stage under a stop rule on development data, and the code frozen and hashed after tuning and before the test. \emph{System:} a convolutional classifier (three blocks of two $3\times3$ convolutions with 48, 96 and 192 channels, and a linear head) trained on the CIFAR-10 training set~\citep{krizhevsky2009cifar} and frozen (test accuracy 0.883). The input adapter changes contrast by a log-gain about the fixed per-channel training mean and brightness by a bias common to the colour channels (2 coordinates); the output adapter adds a logit bias in the 9-dimensional basis orthogonal to the constant vector. The labels of a batch of 32 images are revealed after its prediction, and the 15 channels are then computed: per colour channel, the batch-mean intensity and the log within-image standard deviation of the corrected images, each minus the clean value of its class (6), and the batch-mean label score on the output coordinates (9). The signature, at the expressed setting, is the Jacobian of these statistics with respect to the input coordinates and the Gauss--Newton rows of the output coordinates, which also load on the input coordinates. The agent measures its zero point, long-run factor, outlier mixture, persistence window and self-model error on a clean calibration pool (\cref{sec:safeguards}), and selects observable directions by the 25\% rule applied per component (contrast, brightness, output), as the LIBERO agent does for structured adapters; it keeps 1, 1 and 8 directions. \emph{Changes and streams:} A is photometric (contrast factor drawn from $U(0.4,0.7)$ and brightness offset from $U(-0.1,0.1)$ per seed), B a class-prior shift (three random classes carry 84\% of the images). Each stream has ten blocks of 40 batches (clean, A, clean, B, clean, A, B, clean, A+B, clean); a second stream inserts a block of Gaussian pixel noise (s.d.\ 0.08), outside both adapter families, after the first clean block. Development used the CIFAR-10 test set (5{,}000 images for calibration and 5{,}000 for streams), and the test used CIFAR-10.1 v6~\citep{recht2018cifar} (2{,}000 new images; 60 per class for calibration and 140 for streams), read only after the freeze. \emph{Learners:} FCI with the trust region and validated jumps of \cref{sec:safeguards}; FCI-F; the matched global posterior with the trust region and with trackers; independent per-module memory, one single-module FCI per module on its own channel group without the joint posterior; detection + reset; the single-context learner; Adam on all adapter coordinates; and a direct estimator that matches the moments of the class-conditioned statistics and corrects the logits by smoothed label frequencies. No adaptation and the oracle setting are references. Each tracker or process variance, learning rate or smoothing rate was chosen from a fixed grid on development seeds 100--109 by the mean accuracy over the stream.

\emph{Feasibility.} On development data all checks passed (\cref{tab:amend}). Computed as the plan specifies, over the median of drawn changes, the signal is 10.8 (input) and 3.9 (output) noise standard deviations per batch (a first computation from one fitted class-prior setting gave an output value below the threshold of 2, printed 2.0); the kept directions carry 100\% and 87\% of the change families; the self-model error is 17.9\%; separately fitted settings compose within 10\% of a joint fit; and the oracle gains 9.9 points on A+B. The stationarity check was changed on development data, before the test: the registered form (a half-block change within 20\%) measures the precision of a half-block estimate, and the form used requires no systematic change between the halves of a block ($\chi^2$ per dimension at most 2; observed 0.43--0.91) and a clean half-block spread consistent with sampling noise (at most 2; median 1.28); under A the label scores vary 6.9 times more than the clean noise model allows. On development streams FCI was more accurate than FCI-F over all batches (0.890 against 0.889), with clean accuracy within one point of the frozen network, and became the primary variant by the plan's rule. The development estimates placed I2 (against the direct estimator, $-0.4$ points) and I4 (against detection + reset on re-exposures, $-0.1$) in the secondary family, and the sample-size rule gave 40 seeds for the other three.

\emph{Results} (\cref{tab:image}). The three primary tests are confirmed: on first compositions FCI leads the matched global posterior by 4.0 points and the single-context learner by 2.1, and on clean blocks after a change it leads the single-context learner by 0.5. On compositions it leads the direct estimator by 1.0 points; on re-exposures it is level with detection + reset ($+0.2$). With trackers and trust-region updates frozen for the first five batches of the composition, so that only stored settings are recalled, FCI leads the matched global posterior by 4.4 points $[3.1,5.8]$, as predicted. For the noise stream the plan predicted that no learner gains more than 2 points over no adaptation on the noise block; the noise lowers the frozen network's accuracy from 0.78 to 0.23, and the adapters partly compensate it (FCI $+17.9$, FCI-F $+20.8$, the matched global posterior $+18.9$ and $+20.9$, Adam $+7.4$, the direct estimator $-0.1$ points). On the following clean block, FCI, FCI-F, independent memory and detection + reset are 2.4--2.6 points below no adaptation, the matched global posterior 0.5--0.7, the single-context learner 6.1 and Adam 9.2. Among the further comparisons named in the plan, independent per-module memory is ahead of FCI on compositions by 0.7 points, on re-exposures by 0.4 $[0.1,0.7]$ and on clean blocks after a change by 0.2 $[0.1,0.3]$, and level on first changes ($-0.1$ $[-0.4,+0.2]$); on the development seeds the two were level (compositions $-0.2$, all batches $0.0$). FCI leads FCI-F by 0.5 points on compositions $[0.0,1.0]$ and by 0.4 on clean blocks after a change, and FCI-F leads the matched global posterior with trackers by 0.8 on compositions $[0.4,1.2]$. On clean blocks FCI is 0.16 points below the frozen network $[0.06,0.25]$ and level with the matched global posterior. A run of 400 batches takes 48\,s for FCI, 26\,s for the matched global posterior and 29\,s for independent memory, against 4.5\,s for no adaptation, which computes the same channels. The 40 seeds draw their streams from the same 1{,}400 stream images. A two-way bootstrap over seeds and images (post hoc; the three primary comparisons with the frozen code and the image of each prediction recorded, block accuracies identical to the stored ones in all 120 runs; \texttt{vision/image\_perimage.py}) gives I1 $+4.0$ points $[2.9,5.3]$, I3 $+2.1$ $[1.1,3.1]$ and I5 $+0.5$ $[0.1,0.9]$ (two-way $p<0.0005$, $<0.0005$ and 0.012).

\input{supp/image_table}

\subsection{LIBERO-10 (long-horizon tasks, varied scenes)}\label{app:libero10} This evaluation covers ten tasks in kitchen, living-room and study scenes, new perturbation instances, and four perturbations outside the adapter families (velocity-dependent force, vertical load, camera yaw and a one-step command delay), with all procedures and settings frozen.

\begin{table}[ht]
\centering\small
\caption{LIBERO-10 primary tests (G1, G2: 470 paired closed-loop episodes; G3: 260; G4: 40 offline pairs; Holm over four).}\label{tab:libero10}
\begin{tabular}{lll}
\toprule
test & estimate (FCI-F minus comparison) & Holm $p$\\
\midrule
G1 vs single-context, deviation & $+0.17$\,cm $[+0.02,+0.36]$ & 0.08\\
G2 vs detection + reset, deviation & $-0.07$\,cm $[-0.18,+0.04]$ & 0.68\\
G3 vs global posterior, perturbed episodes & $-0.06$\,cm $[-0.23,+0.11]$ & 0.95\\
G4 offline wrong-module share, out-of-family perturbations & $-0.035$ $[-0.145,+0.071]$ & 0.95\\
\bottomrule
\end{tabular}
\end{table}

\Cref{tab:libero10} gives the four primary tests. Offline, module-specific adaptation was preserved for in-family perturbations (median wrong-module share 0.000--0.004, mean 0.003--0.073, against median 0.007--0.048 for the matched global learner, 0.008--0.017 at a third of the rate, and 0.016--0.148 for the single-context learner). Among the out-of-family perturbations, the velocity-dependent force field is assigned to the actuator, as predicted, and the command delay, which no module models, is split (share 0.50; matched global learner 0.33, 0.20 at a third of the rate). On LIBERO-goal the in-family share of the matched global learner reaches 0.25 (rotation; 0.10 at a third of the rate), against at most 0.005 for FCI.

Per-trial traces, which reproduce the stored runs exactly, identify the mechanism.
\begin{itemize}
  \item Detection is prompt: the true module reaches $P(\text{off})\ge0.99$ after 3 trials, in episodes of 52 trials.
  \item Actuator and world signatures are well separated in closed loop (largest principal-angle cosine 0.12).
  \item After the true module's least-squares setting is removed, the closed-loop residual carries slow, state-dependent structure. Under rotation this leftover is 3.4 times the clean energy, with a 10-trial slow-error ratio of 4.2, against 1.2 and 1.75 on LIBERO-spatial.
  \item The factored posterior assigns this structure to other modules (a second module is active in 87\% of rotation episodes, against 40\% on LIBERO-spatial), the fast layer then adapts those modules, and the validity monitor of \cref{app:validity} flags it.
\end{itemize}

\subsection{Recurring contexts (LIBERO-spatial)}\label{app:recur} Specified before its data, with the code frozen and hashed. One stream of 20 episodes changes the condition at every episode boundary: clean, camera, clean, force, rotation, clean, camera, camera$_z$, force, camera+force, clean, rotation, camera$_z$, camera, rotation+force, clean, force, camera$_z$, camera+force, rotation. A second stream has eight clean episodes. Tasks and demonstrations are drawn per seed (20 seeds) and shared by all learners and both adapter layouts. FCI-F is the LIBERO-goal variant. The no-memory learner differs from it only in that a module forgets every context it leaves. Primary tests used the offset layout (Holm over four), the dimension tests the affine layout (Holm over two). The quiet check required the 95\% upper bound of FCI-F's growth in cost against no adaptation (episodes 5--8 minus 1--4) to be at most 0.10\,cm; the growth was $-0.01$\,cm $[-0.07,+0.03]$. Secondary results (\cref{tab:recur}): the memory effect changes with adapter dimension by $-0.04$\,cm $[-0.10,+0.02]$; memory helps most on compositions; against the global posterior, FCI-F is faster on first exposures and the global posterior faster to release on clean episodes; against the single-context learner with tuned process noise ($q=0.008$), FCI-F is 0.30\,cm better on clean episodes and the tuned learner 0.17\,cm faster on first exposures ($-0.06$\,cm overall, $p=0.053$). The third composition repeats the first, so for the global posterior it is a re-exposure of a joint context. On the two novel compositions alone (descriptive), FCI-F differs from the matched global posterior by $+0.03$\,cm $[-0.17,+0.26]$ and from the single-context learner by $-0.02$\,cm $[-0.21,+0.20]$. Success differences on the primary tests lie within their intervals; uncorrected secondary success comparisons give $+0.09$ $[+0.03,+0.16]$ against the single-context learner on re-exposures, and $-0.07$ $[-0.14,-0.01]$ against the unmatched global posterior on clean episodes.

\begin{table}[ht]
\centering\footnotesize
\caption{Recurring contexts: FCI-F minus comparison, deviation in cm by episode class (offset layout unless marked; 95\% intervals, cluster bootstrap).}\label{tab:recur}
\setlength{\tabcolsep}{3pt}
\begin{tabular}{lllll}
\toprule
comparison & re-exposures (160) & compositions (60) & first exposures (80) & clean (100)\\
\midrule
no memory & $-0.16$ $[-0.21,-0.11]$ & $-0.36$ $[-0.53,-0.18]$ & $+0.03$ & $+0.01$\\
no memory, affine & $-0.20$ $[-0.25,-0.15]$ & $-0.69$ $[-1.08,-0.45]$ & $-0.01$ & $0.00$\\
global posterior & $-0.01$ & $-0.14$ $[-0.37,+0.08]$ & $-0.54$ $[-0.75,-0.35]$ & $+0.14$ $[+0.09,+0.19]$\\
global, matched (M) & $+0.02$ & $-0.09$ $[-0.26,+0.10]$ & $-0.37$ $[-0.51,-0.24]$ & $+0.15$ $[+0.10,+0.20]$\\
global, matched, affine & $0.00$ & $-0.16$ $[-0.35,+0.02]$ & $-0.52$ $[-0.66,-0.37]$ & $+0.15$ $[+0.11,+0.20]$\\
detection + reset & $-0.14$ $[-0.21,-0.08]$ & $+0.12$ & $+0.16$ $[+0.02,+0.29]$ & $-0.20$ $[-0.27,-0.12]$\\
single-context & $-0.36$ $[-0.43,-0.30]$ & $-0.25$ $[-0.40,-0.06]$ & $-0.02$ & $-0.49$ $[-0.60,-0.38]$\\
single-context, $q=0.008$ & $-0.09$ $[-0.15,-0.04]$ & $+0.12$ & $+0.17$ $[+0.05,+0.28]$ & $-0.30$ $[-0.39,-0.21]$\\
\bottomrule
\end{tabular}
\end{table}

\subsection{Matched global posterior (evaluation M)}\label{app:matched} Specified before its data, with the code frozen and hashed. The global learner's joint hazard is set to FCI's prior probability that some module switches, $1-(1-\rho)^3=0.0149$. On recurring contexts and LIBERO-goal it also gets FCI-F's rebasing and per-module trackers. Everything else is unchanged, so the posterior is the only remaining difference. FCI-F's runs are those of H, R and D; the new code reproduces one seed of each exactly. M1--M3 repeat H3, R2 and D2 (Holm over three): $-0.03$\,cm $[-0.08,+0.02]$, $-0.09$\,cm $[-0.26,+0.10]$ and $-0.16$\,cm $[-0.35,+0.02]$ (Holm $p=0.40$, 0.40, 0.24). The matched hazard moves the global learner's first-episode deviation by $-0.14$\,cm (clean $-0.002$\,cm), which accounts for the difference from H3. By episode class the trade-off of factoring is consistent (\cref{tab:recur}). FCI-F is faster on first exposures, with success $+0.09$ $[+0.01,+0.16]$ (offset) and $+0.18$ $[+0.05,+0.30]$ (affine), and on clean episodes the success difference is $-0.06$ $[-0.12,-0.01]$ (offset). On re-exposures its success is $-0.06$ $[-0.12,-0.01]$ (affine) and its onset deviation $+0.13$\,cm $[+0.03,+0.22]$ higher (offset). Over all recurring-context episodes the difference is $-0.04$\,cm (offset, $p=0.08$) and $-0.09$\,cm $[-0.14,-0.04]$ (affine). On LIBERO-goal it is $-0.29$\,cm $[-0.51,-0.11]$ (perturbed $-0.63$ $[-0.90,-0.39]$; clean $+0.15$); these are secondary results. On re-exposures the stored context is recalled in 0.67 of episodes by FCI-F and in 0.87 / 0.90 by the unmatched / matched global learner.

\subsection{Rich contexts recombined (evaluation F)}\label{app:factor} Specified before any learner was run on its streams, with the code frozen and hashed. A learner-free probe fixed the perturbation beforehand (deviation 12.8 / 6.2\,cm without adaptation, 4.6 / 3.2 with the best offset and 2.2 / 1.6 with the best affine setting; success 0.14 / 0.08 against 0.74): the agentview camera turned by $+0.1$ or $-0.1$\,rad about the vertical had to raise the deviation by at least 1\,cm over the best affine setting and to make the best affine setting at least 0.3\,cm better than the best offset setting; both turns met both criteria. The stream has 25 episodes: clean, P1, clean, A, P2, W, clean, P1, A, P2, W, clean, P1+A, clean, P2+W, P1, P1+W, clean, P2+A, A, clean, P1+A, clean, P2+W, clean (P1, P2: the two turns; A: command rotation; W: force). Every single-module context appears twice before the compositions, the four compositions at positions 13, 15, 17 and 19 are new to every learner, and no boundary changes more than two modules. Tasks and demonstrations are drawn per seed (30 seeds) and shared by all learners and both layouts. FCI-F is the LIBERO-goal variant; global-F is evaluation M's learner (matched rate, rebasing, per-module trackers). The primary tests (affine layout, novel compositions, 120 pairs, Holm over two) counted as confirmed only if the two-way bootstrap also gave $p<0.05$. Secondary results, FCI-F minus comparison in cm: by position against global-F (descriptive), $-0.69$ (P1+A), $-0.08$ (P2+W), $-0.41$ (P1+W), $0.00$ (P2+A); onset deviation (first 8 trials) on new combinations against global-F $-0.10$ $[-0.22,+0.03]$ (affine) and $+0.16$ $[+0.05,+0.27]$ (offset, two-way $p=0.11$), on first exposures $-0.35$ and $-0.30$, on repeated combinations $+0.20$ (affine, $p=0.051$) and $+0.28$ (offset, two-way $p=0.04$), on re-exposures $+0.29$ (offset, two-way $p=0.12$); all episodes against global-F $-0.13$ in both layouts (cluster $p=0.13$ and $0.32$), success $+0.02$ and $-0.01$; offset layout against global-F $-0.68$ $[-2.54,+0.38]$ and against the single-context learner $-0.52$ $[-0.88,-0.04]$; layout interaction for F1 $+0.39$ $[-0.56,+1.96]$. Against global-F on success, FCI-F is $+0.14$ on first exposures (affine, two-way $p=0.057$) and $-0.12$ $[-0.21,-0.02]$ on new combinations (offset; two-way $p=0.14$). Against the single-context learner with tuned process noise ($q=0.008$), FCI-F is $-0.20$\,cm over all episodes (affine, two-way $p=0.054$) and $-0.15$ on new combinations. At the onset of first exposures the single-context learners lead: $+0.21$ ($q=0.002$, two-way $p=0.02$) and $+0.31$ $[+0.18,+0.44]$ ($q=0.008$, two-way $p=0.003$; affine). Mean deviation on new combinations (affine / offset): FCI-F 3.07 / 3.60, global-F 3.37 / 4.28, single-context 3.44 / 4.12, $q=0.008$ 3.22 / 3.47, no adaptation 9.79, oracle 2.15 / 4.07; with the offset adapter, FCI-F's deviation (3.60) is below the fixed offset oracle's (4.07) on these state-dependent errors. The compositions' oracle combines each module's block of its component's oracle setting. Descriptively, at the end of a new combination FCI-F's committed perception context is the one stored for that turn in 94\% (affine) and 66\% (offset) of episodes, and both modules' contexts are the stored ones in 70\% and 51\%.

\subsection{Replication of F}\label{app:factor-rep} Specified after F and before any new data, with the code frozen and hashed. Everything is as in F except the seeds (30--329) and the learners run (FCI-F, global-F and the single-context learner, affine layout). The number of seeds was set by simulating the frozen decision rule on F's pairs: for a planning effect of $-0.20$\,cm (F's estimate without its largest pair, $-11.5$\,cm), the power was 0.96 with F's variance components and 0.64 if the effect varies across (task, demonstration) clusters with standard deviation 0.4\,cm; the held-out set has 50 clusters. All 900 runs completed. Secondary results, FCI-F minus comparison in cm. Against global-F: all episodes $-0.06$ $[-0.11,-0.002]$ (two-way $p=0.07$); by position $-0.15$ (P1+A), $+0.07$ (P2+W), $-0.30$ (P1+W), $-0.08$ (P2+A); with differences winsorised at 2.5\% and 97.5\%, $-0.14$ $[-0.21,-0.06]$ (two-way $p=0.007$); on the $+0.1$\,rad turn $-0.22$ (two-way $p=0.012$), on the other $-0.003$; pooled with F, $-0.13$ (two-way $p=0.15$); first exposures $-0.31$ $[-0.39,-0.20]$, success $+0.07$ (two-way $p=0.04$); clean $+0.07$ $[+0.04,+0.12]$, success $-0.01$; re-exposures $-0.10$ $[-0.16,-0.03]$; repeated combinations $+0.01$, with onset deviation $+0.13$ $[+0.02,+0.25]$ and success $-0.06$ ($p=0.08$); onset deviation on new combinations $+0.02$ ($p=0.65$). Against the single-context learner: all episodes $-0.33$ $[-0.41,-0.25]$, success $+0.08$; first exposures $-0.08$, with onset deviation $+0.24$ $[+0.18,+0.30]$. Mean deviation on new combinations: FCI-F 2.92, global-F 3.03, single-context 3.16\,cm. The estimate against global-F is about half the planning effect; the two-way interval reaches $-0.244$\,cm (cluster interval $-0.23$). Relative to the gap between global-F and F's oracle level (2.15\,cm), the estimate is 13\% and the interval's limit 28\%, against the 15--25\% predicted from F. Descriptively, the effect varies across (task, demonstration) clusters with s.d.\ about 0.5\,cm (moment estimate; 0.59 with the largest pair), and the five largest differences fall in one cluster.

\subsection{Turnover (evaluations T and T$'$)}\label{app:turnover} Both were specified before any learner was run on their data, with the code frozen and hashed; T$'$ was specified after T's results. Turnover is $\omega=\E\|c_t-c_{t-1}\|^2/(2\E\|c_t-\bar c\|^2)$ of the oracle compensation $c_t=H_t\theta^*$ in whitened channels; it is 1 for independent states. Within LIBERO episodes (affine layout) it is 0.13 and 0.18 for the two camera turns, 0.26 for the command rotation, 0.66 for the force and 0.18--0.27 for the four compositions; in the arm it is 1.0 with fast turnover and 0.07, 0.11 and 0.32 with slow turnover ($p=3,9,27$). The four compositions of F were recorded for T (50 episodes each; no learner was run on them before the freeze). Both experiments replay F's stream offline on recorded trials of the held-out demonstrations with the offline calibration, for FCI-F, the matched global posterior, two single-context learners ($q=0.002$, 0.008), no adaptation and the oracle; 300 seeds each, with episodes drawn without repeating a (task, demonstration). The metric is the compensation error at each trial's state before the learner observes it, $\|H_t(\theta_t-\theta^*)\|$, relative to the episode's RMS of $\|H_t\theta^*\|$. T averages it over the first 20 trials, as in the arm; T$'$ averages over all trials, because T showed that the first 20 shuffled trials cover other states than the first 20 in order (no adaptation moves by 0.02--0.04 on that metric). \emph{T} compares the recorded order with shuffled trials in the four new-combination episodes and, as a control, in the six re-exposure episodes. \emph{T$'$} splits each trial of a targeted episode into $H_t\theta^*$ and the residual $r_t=y_t-H_t\theta^*$ (lag-1 autocorrelation 0.31--0.52 in recorded order) and permutes only the states, only the residuals, or both (new draws). Secondary results, FCI-F minus the global posterior. T: recorded order $-0.026$ $[-0.033,-0.019]$; control $-0.042$ $[-0.048,-0.035]$, and T2 minus control $+0.008$ $[+0.002,+0.014]$, so the widening is shared by re-exposures and new combinations; T1 against the single-context learners $-0.059$ and $-0.049$, and T2 against them $-0.041$ $[-0.047,-0.036]$ and $-0.049$ $[-0.055,-0.044]$ ($q=0.002$, 0.008); over all trials T1 $-0.054$ and T2 $-0.026$. Levels on new combinations, recorded / shuffled order: FCI-F 0.272 / 0.269, global posterior 0.299 / 0.329, single-context 0.290 / 0.328 and 0.273 / 0.319; on re-exposures (recorded / re-exposures shuffled) 0.297 / 0.294, 0.356 / 0.395, 0.395 / 0.482 and 0.373 / 0.443. T$'$: residuals only $-0.016$ $[-0.021,-0.012]$; both $-0.029$ $[-0.035,-0.023]$, which replicates T2 on new draws; interaction $+0.011$ $[+0.006,+0.017]$; on re-exposures states only $-0.032$ and residuals only $-0.009$; against the single-context learners, states only $-0.029$ and $-0.037$, residuals only $-0.004$ and $-0.011$; U1 and U2 over the first 20 trials $-0.031$ and $-0.011$. Levels over all trials in recorded order, new combinations / re-exposures: FCI-F 0.248 / 0.270, global posterior 0.273 / 0.328, single-context 0.263 / 0.361 and 0.250 / 0.345. Each learner's own change when the states of new combinations / re-exposures are shuffled: FCI-F $+0.016$ / $+0.012$, global posterior $+0.039$ / $+0.044$, single-context $+0.044$ / $+0.076$ ($q=0.002$) and $+0.052$ / $+0.065$ ($q=0.008$). When only the residuals are shuffled FCI-F improves ($-0.013$ / $-0.018$), as its calibration assumes white noise, and the others change by $-0.014$ to $+0.003$. Under the full shuffle the two components nearly cancel for FCI-F ($+0.006$ on new combinations), so the full shuffle moves FCI-F little in T.

\subsection{Turnover in closed loop (evaluation K; design and development)}\label{app:reach} Specified before any learner was run on its data, with the code frozen and hashed after development. With F's agent on LIBERO-spatial, a reaching plan replaces the demonstration after its first 60 steps: 30 trials of horizontal commands toward a waypoint drawn anew every trial (fast turnover; turnover of the rotation's compensation 1.09 in the raw channels) or advancing along a circle (slow; 0.21). Each seed runs a 16-episode stream under both plans, in which every component (camera shift, rotation, force) is met twice before three new compositions of two modules and a repeat. The learners are FCI-F, the matched global-F and the single-context learner at F's settings, with global-F and the single-context learner also tuned on the development grid. Tests (deviation on new compositions, all predicted negative; Holm over three with the two-way rule): K1, FCI-F minus global-F under fast turnover; K2, that difference under fast minus slow turnover, the turnover prediction of T and L2 in closed loop; K3, FCI-F minus the single-context learner under fast turnover. Development (seeds 1000--1015, 48 pairs per test): K1 $+0.038$ $[-0.069,+0.149]$, K2 $-0.301$ $[-0.680,-0.001]$, K3 $+0.010$ $[-0.182,+0.180]$. K2's sign comes from a larger difference against global-F under the slow plan ($+0.34$ $[+0.05,+0.73]$), not from a lead under the fast one. Deviation on new compositions, fast / slow: FCI-F 1.29 / 1.98, global-F 1.25 / 1.64, single-context 1.28 / 1.55, no adaptation 6.47 / 6.34\,cm. The power rule set $N=300$ (power 0.81 for K2 at its developed effect); the code was frozen with these results, and the planned test requires 4{,}200 runs.

\subsection{Learned VLA policy (evaluation V)}\label{app:vla} Specified before any test episode, with the code frozen and hashed after a smoke test. \emph{Policy:} GR00T N1.5 post-trained on LIBERO-spatial (four denoising steps), queried once per agent trial (five control steps) with the corrected agentview image, the wrist image, proprioception and the instruction; it succeeds on 96\% of clean calibration episodes. \emph{Perception:} a camera turned about its centre is a homography of the image, so the perception adapter (pan, tilt; pan is kept by design although it holds 0.20 of the whitened channel energy, below the 25\% rule) warps the agentview image back before the policy and the keypoint head see it, and the channel is measured on the corrected image. The agent estimated the signature by applying random corrections (s.d.\ 0.05\,rad) on 50 clean calibration episodes and regressing the channel on them ($R^2=0.61$); an estimate from warping its own images agreed (gain ratio 1.04--1.15), and both are about 40\% below the response to real turns, which is kept as the signature error. The \emph{actuator and world} adapters pre-invert the command and cancel drift as in \cref{sec:robot}. \emph{Calibration} (50 clean episodes, demonstrations 40--44): long-run factors 5.9 / 1.0, outlier probability 0.19, scale 7.3, persistence window 4. \emph{Stream} (24 episodes per seed): clean 2, camera turn ($+0.3$\,rad) 2, clean, rotation 2, clean, force 2, clean, rotation, turn, rotation+force 2, clean, turn+force 2, clean, light 2, camera shift (10\,cm) 2, clean. In a development probe the policy without compensation succeeded on 5/20 (turn), 1/20 (rotation) and 1/20 (force) episodes, and the oracle setting restored 18--20/20. Tasks and demonstrations are drawn per seed from the held-out demonstrations 45--49. \emph{Learners:} FCI-F as in \cref{sec:robot}; the single-context learner with $q=0.032$, chosen on development seeds by success from $\{0.0005,0.002,0.008,0.032\}$, extended once to 0.128 because 0.032 was at the edge; per-module detection with reset; the RMA-style module, an MLP that maps the last eight trials' whitened channels and phases and the windowed sufficient statistics of the linear channel model to the adapter coordinates, trained by regression on 100 streams of six episodes on the training demonstrations (0--39) under random in-family perturbations with partly compensated adapters (validation $R^2\approx0.91$) and applied at every trial without a gate; the matched global posterior and IMM as secondaries. \emph{Development} (seeds 900--905, demonstrations 40--44): the applied camera correction is limited to 0.5\,rad, since near $\pi$ the warped image is mirrored and the keypoint head has a fixed point there; the learner's own setting is unlimited. Development success differences were within $\pm0.04$, so a non-inferiority family (margin 0.05, a fifth of the smallest development gain of any comparison over no adaptation) was added before the test, and $N=150$ was set by simulating the decision rules for power of at least 0.8 with no effect and with half the developed effect. All 1{,}200 runs completed. Secondary tests (Holm over 14; FCI-F minus comparison, success): light and shift $+0.077$ (single-context), $+0.065$ (detection), $-0.025$ (RMA-style); first exposures $-0.102$, $-0.116$, $-0.156$; re-exposures $-0.017$, $+0.003$, $-0.033$; clean after a change $-0.183$ (none), $+0.069$, $+0.056$, $-0.074$; compositions $-0.005$ (matched global posterior). Significant are the first two lock tests, all three onset tests, and release against no adaptation and against the RMA-style module. Wrong-module share at the end of changed episodes, median / mean: FCI-F 0.000 / 0.081, RMA-style 0.004 / 0.026, detection 0.022 / 0.124, IMM 0.032 / 0.138, global 0.046 / 0.152, single-context 0.055 / 0.163. Success by episode class is in \cref{tab:vla}. The non-inferiority margin is a fifth of the smallest development gain of a comparison over no adaptation (0.22), that is 0.044, rounded up to 0.05; at 0.044 the verdicts are unchanged. Mean steps per episode: FCI-F 134, single-context 139, detection 137, RMA-style 130, global 134, IMM 143, no adaptation 157, oracle 111. We call the RMA-style module a learned estimator in the sense of RMA and OSI~\citep{kumar2021rma,yu2017osi}: it maps channel history to settings. The learned estimator is the closest baseline that uses the same channels and adapters; the VLA test-time adaptation methods of \cref{sec:related} adapt the policy's own weights or latents rather than modules around it. Descriptively, on all changed episodes (first exposures, repetitions, re-exposures and compositions; 1{,}800 pairs) FCI-F minus comparison is $-0.024$ $[-0.056,+0.010]$ (single-context), $-0.018$ $[-0.052,+0.017]$ (detection), $-0.017$ $[-0.054,+0.022]$ (RMA-style) and $+0.016$ $[-0.014,+0.044]$ (global). Success by perturbation is in \cref{tab:vla-cond}: FCI-F's largest gain over the inference learners is under the force (0.63 against 0.43--0.56; module 0.64).

\subsection{Outside the learned module's range (evaluation O)}\label{app:oof} Specified before any development stream, with the code frozen and hashed after a smoke test. \emph{Perturbations:} a learner-free probe on development demonstrations (20 episodes per candidate) chose them by a rule written beforehand. Kind A lies inside an adapter family but outside the RMA-style module's training ranges (no adaptation $\le0.50$, oracle setting $\ge0.80$); kind B lies outside every family (no adaptation $\le0.60$); in each kind the candidate with the lowest success without adaptation was taken. Of the kind-A candidates (a 15\,N force along $x$, a 1.0\,rad command rotation, command scales 0.5 and 2, camera tilts of $\pm0.2$\,rad) the rotation qualified (0.00 and 1.00); the policy tolerates the scales and tilts (0.70--0.95 without adaptation), and the world setting the agent measured under the in-family force lay 55\% from the oracle in use (criterion 15\%), so the force was left out. Of the kind-B candidates (camera shifts of 15 and 20\,cm, command delays of one and two steps, a velocity-dependent curl force $k(-v_y,v_x,0)$ with $k=80$\,N\,s/m) the curl had the lowest success without adaptation (0.30). \emph{Stream} (11 episodes per seed): two clean episodes, then three blocks in an order drawn per seed, each a first and a repeated exposure followed by a clean episode: the command rotation at 0.5\,rad (reference; V's magnitude, inside the module's range of 0.2--0.7\,rad), at 1.0\,rad (A), and the curl (B). Tasks and demonstrations are drawn per seed from the held-out demonstrations 45--49. The learners are V's with V's frozen settings; the module keeps its trained weights. \emph{Hypotheses} (FCI-F minus the RMA-style module, success; Holm over three; confirmed only if the two-way bootstrap also gives $p<0.05$): O1 on A episodes; O2 the difference on A episodes minus that on reference episodes, both means recomputed in every resample; O3 on B episodes; and non-inferiority at margin 0.05 on A and on B. \emph{Sample size:} development streams (16 seeds, demonstrations 40--44) gave effects of $+0.15$, $+0.26$ and $+0.12$; simulating the decision rules with cluster heterogeneity gave power 0.89, 1.00 and 0.60 at 200 seeds, and 0.16, 0.42 and 0.06 at half these effects. The test runs omit the oracle and IMM, which enter no hypothesis (set before the freeze; the oracle setting succeeded on all 84 development and probe episodes with a rotation, and equals no adaptation under the curl). All 1{,}200 runs completed (seeds 3000--3199). \emph{Secondary tests} (Holm over 15; FCI-F minus comparison, success). A episodes: $+0.003$ (single-context), $-0.052$ (detection), $-0.007$ (matched global), $+0.605$ (none). B episodes: $-0.062$ (single-context), $-0.100$ $[-0.165,-0.032]$ (detection; Holm $p=0.039$, over seeds $p=0.050$), $+0.403$ (none); the module minus no adaptation $+0.465$. Clean after A: $+0.075$ (module), $-0.370$ (none); after B: $-0.110$ (module), $-0.130$ (none). Reference episodes: $-0.125$ (module). A episodes against the module, first exposures $+0.075$, repeats $+0.270$. Significant are both tests against no adaptation on A and B, the module against no adaptation, release against no adaptation and, after B, against the module, the reference episodes, repeats, and B against detection. \emph{Descriptive:} implied rotation at the end of A episodes (median; oracle 1.0\,rad): FCI-F 0.98, single-context 0.97, detection 0.97, matched global 0.99, module 0.60 (interquartile 0.36--0.75); at the end of reference episodes (oracle 0.5\,rad) 0.44--0.49. Wrong-module share on A episodes, median: FCI-F 0.000, module 0.007, single-context 0.023, detection 0.009, global 0.017. Mean norm of the perception setting at the end of B episodes: FCI-F 0.40, module 0.02, single-context 1.07, detection 0.60, global 0.55. Mean steps per episode: FCI-F 134, module 134, single-context 135, detection 129, global 130, no adaptation 161. Success by episode class is in \cref{tab:oof}.

\subsection{Composition with one component outside the module's range (evaluation C)}\label{app:oofc} Specified after O and before any development stream, with the code frozen and hashed. \emph{Perturbations:} a learner-free probe (20 episodes per candidate, development demonstrations) chose, by a rule written beforehand (no adaptation $\le0.50$, oracle setting $\ge0.80$), the composition of the 1.0\,rad command rotation (outside the module's range) with V's 15\,N force along $y$ (inside it): 0.00 without adaptation, 0.95 with the oracle setting; each component alone 0.00, and 0.95 and 0.80 with the oracle. Both signatures are exact; the oracle combines the components' settings block by block. \emph{Stream} (11 episodes per seed): two clean episodes; the two component blocks in an order drawn per seed, each a first and a repeated exposure followed by a clean episode, so that every learner with memory meets both components twice; then the composition block. Demonstrations 45--49; learners and settings as in V and O. \emph{Hypotheses} (FCI-F minus comparison, success on the composition episodes; Holm over three; confirmed only if the two-way bootstrap also gives $p<0.05$): C1 against the module; C2 against detection and reset; C3 against the matched global learner; non-inferiority at margin 0.05 to the latter two. \emph{Sample size:} development streams (16 seeds, demonstrations 40--44) gave $+0.41$, $+0.06$ and $+0.16$; the rule set $N$ by C2 at its developed effect with a cap of 200, which it took: simulated power at 200 seeds 1.00 (C1), 0.22 (C2), 0.97 (C3). All 1{,}200 runs completed (seeds 5000--5199). \emph{Primary:} C1 $+0.435$ $[+0.369,+0.501]$, Holm $p<0.001$, over seeds $p<0.001$, confirmed; C2 $+0.062$ $[+0.013,+0.112]$, Holm $p=0.014$, over seeds $p=0.14$; C3 $+0.062$ $[+0.022,+0.104]$, Holm $p=0.005$, over seeds $p=0.11$; non-inferiority to detection and to the global learner both shown (Holm $p<0.001$; over seeds $p=0.004$ and $0.002$). By the plan's outcome rule, O's finding holds under composition: FCI-F leads the module and is non-inferior to the other inference learners at margin 0.05. \emph{Secondary tests} (Holm over 16; FCI-F minus comparison, success). Composition episodes: $+0.075$ (single-context; Holm $p=0.056$), $+0.512$ (none); the module minus no adaptation $+0.077$. First exposure: $+0.200$ (module), $+0.065$ (detection), $+0.020$ (global); repeat: $+0.670$ (module), $+0.060$ (detection), $+0.105$ $[+0.037,+0.174]$ (global; Holm $p=0.056$). Clean episode after the composition: $-0.415$ (module), $-0.085$ (detection), $-0.210$ $[-0.305,-0.113]$ (global; Holm $p=0.005$, over seeds $p=0.010$), $-0.645$ (none). Component episodes against the module: rotation $+0.188$ $[+0.113,+0.264]$ (O1 on new seeds), force $-0.040$. Interaction, composition minus components, against the global learner: $-0.024$ $[-0.078,+0.033]$. Significant are the tests against no adaptation, the module against no adaptation, first exposure and repeat against the module, the rotation component, and the clean episode after the composition against the module, the global learner and no adaptation. \emph{Descriptive}, at the end of composition episodes (median; oracle 1.0 for both): implied rotation FCI-F 0.99, single-context 0.96, detection 0.98, matched global 0.98, module 0.49; projection of the world setting on the force oracle 1.10, 1.07, 1.08, 1.12, 0.50. Wrong-module share, median: 0.000, 0.015, 0.012, 0.012, 0.003. FCI-F's committed contexts at the end of a composition episode are the ones it stored for both components in 0.46 of the episodes (rotation 0.87, force 0.54). Mean steps per episode: FCI-F 145, module 153, single-context 152, detection 147, global 146, no adaptation 167. Success by episode class is in \cref{tab:oofc}.

\begin{table*}[ht]
\centering\footnotesize
\caption{Learned VLA policy: success by episode class (150 seeds, 3{,}600 episodes per learner). \emph{Start}: clean episodes before any change; \emph{after}: clean after a change; \emph{re-exp.}: re-exposures; \emph{comp.}: compositions (first, repeated); light and the camera shift are outside every adapter family. Single-context: $q=0.032$.}\label{tab:vla}
\setlength{\tabcolsep}{4pt}
\begin{tabular}{lcccccccccc}
\toprule
 & start & after & first & repeat & re-exp.\ & comp.\ first & comp.\ rep.\ & light & shift & all\\
\midrule
no adaptation & 0.99 & 0.98 & 0.11 & 0.13 & 0.20 & 0.00 & 0.00 & 0.98 & 0.92 & 0.53\\
oracle setting & 0.99 & 0.98 & 0.90 & 0.91 & 0.96 & 0.86 & 0.83 & 0.97 & 0.92 & 0.93\\
\midrule
FCI-F & 0.99 & 0.80 & 0.55 & 0.78 & 0.72 & 0.29 & 0.71 & 0.93 & 0.90 & 0.74\\
single-context & 0.83 & 0.73 & 0.65 & 0.74 & 0.73 & 0.34 & 0.71 & 0.86 & 0.82 & 0.71\\
detection + reset & 0.95 & 0.74 & 0.66 & 0.77 & 0.71 & 0.33 & 0.64 & 0.87 & 0.83 & 0.73\\
RMA-style module & 0.96 & 0.87 & 0.70 & 0.80 & 0.75 & 0.32 & 0.49 & 0.97 & 0.91 & 0.77\\
global (matched) & 0.99 & 0.83 & 0.54 & 0.72 & 0.72 & 0.37 & 0.64 & 0.95 & 0.82 & 0.74\\
IMM & 0.83 & 0.66 & 0.60 & 0.73 & 0.70 & 0.23 & 0.62 & 0.84 & 0.84 & 0.67\\
\bottomrule
\end{tabular}
\end{table*}

\begin{table*}[ht]
\centering\footnotesize
\caption{Learned VLA policy: success by perturbation (descriptive; 150 seeds). Turn: camera turned by 0.3\,rad.}\label{tab:vla-cond}
\setlength{\tabcolsep}{4pt}
\begin{tabular}{lcccccccc}
\toprule
 & clean & turn & rotation & force & rotation+force & turn+force & light & shift\\
\midrule
no adaptation & 0.98 & 0.31 & 0.07 & 0.00 & 0.00 & 0.00 & 0.98 & 0.92\\
oracle setting & 0.98 & 0.91 & 0.98 & 0.85 & 0.83 & 0.86 & 0.97 & 0.92\\
\midrule
FCI-F & 0.85 & 0.76 & 0.62 & 0.63 & 0.44 & 0.56 & 0.93 & 0.90\\
single-context & 0.75 & 0.75 & 0.77 & 0.53 & 0.48 & 0.56 & 0.86 & 0.82\\
detection + reset & 0.80 & 0.74 & 0.79 & 0.56 & 0.44 & 0.52 & 0.87 & 0.83\\
RMA-style module & 0.90 & 0.86 & 0.72 & 0.64 & 0.37 & 0.44 & 0.97 & 0.91\\
global (matched) & 0.87 & 0.74 & 0.71 & 0.43 & 0.44 & 0.58 & 0.95 & 0.82\\
IMM & 0.70 & 0.71 & 0.74 & 0.52 & 0.44 & 0.40 & 0.84 & 0.84\\
\bottomrule
\end{tabular}
\end{table*}

\begin{table*}[ht]
\centering\footnotesize
\caption{Outside the learned module's range (evaluation O): success by episode class (200 seeds, 2{,}200 episodes per learner). \emph{Ref.}: command rotation of 0.5\,rad, inside the module's training range; \emph{A}: 1.0\,rad, outside it; \emph{B}: curl force, outside every adapter family; \emph{after}: the clean episode after each block. Single-context: $q=0.032$.}\label{tab:oof}
\setlength{\tabcolsep}{4pt}
\begin{tabular}{lccccccccccc}
\toprule
 & start & ref.\ first & ref.\ rep. & after ref. & A first & A rep. & after A & B first & B rep. & after B & all\\
\midrule
no adaptation & 0.98 & 0.06 & 0.07 & 0.98 & 0.00 & 0.00 & 0.99 & 0.25 & 0.29 & 0.99 & 0.51\\
\midrule
FCI-F & 0.97 & 0.43 & 0.89 & 0.83 & 0.29 & 0.92 & 0.62 & 0.64 & 0.71 & 0.86 & 0.74\\
RMA-style module & 0.97 & 0.69 & 0.88 & 0.81 & 0.22 & 0.65 & 0.55 & 0.73 & 0.74 & 0.97 & 0.74\\
single-context & 0.81 & 0.74 & 0.86 & 0.80 & 0.41 & 0.80 & 0.64 & 0.72 & 0.74 & 0.80 & 0.74\\
detection + reset & 0.94 & 0.70 & 0.84 & 0.79 & 0.41 & 0.91 & 0.62 & 0.73 & 0.81 & 0.88 & 0.78\\
global (matched) & 0.98 & 0.69 & 0.83 & 0.86 & 0.40 & 0.83 & 0.69 & 0.59 & 0.75 & 0.91 & 0.77\\
\bottomrule
\end{tabular}
\end{table*}

\begin{table*}[ht]
\centering\footnotesize
\caption{Composition with one component outside the module's range (evaluation C): success by episode class (200 seeds, 2{,}200 episodes per learner). \emph{Rot.}: command rotation of 1.0\,rad, outside the module's training range; \emph{force}: 15\,N along $y$, inside it; \emph{comp.}: both together, after each component has been met twice; \emph{after}: the clean episode after the preceding block. Single-context: $q=0.032$.}\label{tab:oofc}
\setlength{\tabcolsep}{3pt}
\begin{tabular}{lccccccccccc}
\toprule
 & start & rot.\ first & rot.\ rep. & after & force first & force rep. & after & comp.\ first & comp.\ rep. & after & all\\
\midrule
no adaptation & 0.98 & 0.00 & 0.00 & 0.98 & 0.01 & 0.01 & 0.97 & 0.00 & 0.00 & 0.97 & 0.45\\
\midrule
FCI-F & 0.97 & 0.34 & 0.84 & 0.60 & 0.45 & 0.80 & 0.85 & 0.27 & 0.76 & 0.33 & 0.65\\
RMA-style module & 0.97 & 0.18 & 0.63 & 0.56 & 0.57 & 0.75 & 0.81 & 0.07 & 0.09 & 0.74 & 0.58\\
single-context & 0.80 & 0.42 & 0.79 & 0.59 & 0.47 & 0.72 & 0.69 & 0.17 & 0.70 & 0.36 & 0.59\\
detection + reset & 0.96 & 0.43 & 0.88 & 0.59 & 0.46 & 0.70 & 0.66 & 0.20 & 0.70 & 0.41 & 0.63\\
global (matched) & 0.98 & 0.37 & 0.81 & 0.69 & 0.24 & 0.67 & 0.80 & 0.24 & 0.66 & 0.54 & 0.63\\
\bottomrule
\end{tabular}
\end{table*}

\subsection{Self-model validity monitor}\label{app:validity} Specified before computing, on the stored per-trial traces of FCI-F (seeds 0--4 of each suite). For each episode, the statistic $U$ is the mean squared norm per dimension of the 10-trial moving average of the compensated, whitened residual $\mathrm{whiten}(y_t-H_t\theta_t)$, from trial 10 on. The threshold is the 99th percentile of $U$ on the suite's clean closed-loop calibration episodes. Flag rates on perturbed episodes are 1.7\% (LIBERO-spatial, 120 episodes), 3.1\% (LIBERO-goal, 130) and 9.2\% (LIBERO-10, 130). On clean episodes before any change they are 0\%, 2.2\% and 0\%. Within each suite, $U$ correlates with the episode's deviation under perturbation (Spearman $\rho=0.64$, 0.43 and 0.70). The pre-stated criterion, at least twice the LIBERO-spatial rate on LIBERO-10 with at most 10\% false alarms, is met. The sensitivity reflects the slow error already present in LIBERO-10's clean calibration episodes (slow-error ratio 2.06 against 1.39), which raises the threshold.

\subsection{LIBERO-goal (new task suite)}\label{app:goal} The method is FCI-F with two refinements fixed on development data before this evaluation: rebasing on fragmentation and one tracker per module. The code was frozen and hashed before the evaluation was run. A scope check computed beforehand from clean calibration data places LIBERO-goal between the suites: it resembles LIBERO-spatial in episode length (23 trials against 24 and 51) but LIBERO-10 in its slow dynamics error (ratio 1.87 against 1.39 and 2.06). Primary results are given in \cref{tab:prereg}; secondary results are as follows.
\begin{itemize}
  \item The advantage over the single-context learner arises on clean episodes ($-1.01$\,cm $[-1.26,-0.74]$) (perturbed episodes $-0.17$\,cm).
  \item Relative to the global-posterior variant, FCI-F is better under perturbation ($-0.65$\,cm $[-0.98,-0.32]$); on clean episodes the difference is $+0.36$\,cm.
  \item Relative to no adaptation, clean episodes carry 1.24\,cm against 0.46\,cm (before any change 0.82 against 0.48, in washouts 1.66 against 0.44), because the return of a module to its base takes several trials to confirm and other modules occasionally activate during the washout.
  \item On the composition of camera shift and force, success is 0.20 against the single-context learner's 0.60 (10 episodes each; Fisher $p\approx0.17$).
\end{itemize}

\section{Protocols outside LIBERO}\label{app:protocols}

\subsection{Matched change rate outside LIBERO}\label{app:matched-arm} In the arm and with learned modules, the global learner of the first runs switches at FCI's per-module rate (0.02), a third of FCI's prior probability that some module changes. The matched global learner switches at $1-0.98^3=0.0588$, with rules written before its runs; the code reproduces the first runs' numbers. Sparse attribution is unchanged (actuator share 0.378 against FCI's 0.000, 20 seeds). Composition with module fields (20 seeds; trials to 20\% error) gives FCI $-1.4$, $-7.9$, $-32.9$ and $-77.0$ trials against the matched learner ($p=1,3,9,27$; Holm $p<0.001$ for $p\ge3$). With learned modules the matched global learner needs 17.6 trials (learned modules; FCI $-13.8$ $[-17.9,-10.2]$) and 13.9 trials (pretrained perception; FCI $-9.5$ $[-14.4,-5.5]$). In the one-coefficient composition test the matched learner's compensation sum after one trial rises from 0.98 to 1.45 (FCI 1.78) and exceeds FCI's at higher noise (1.35 against 1.01). \emph{Fast correction on both sides} (\cref{fig:arm}c): both learners are FCI-F with rebasing, per-module trackers, activation at 0.99 and a commitment window of 3; the global learner has one joint context at the matched rate. Learning blocks draw a uniform reach direction per trial; in the combination block the direction is either drawn afresh (fast) or drifts by $\mathcal N(0,0.1^2)$\,rad per trial (slow). The metric is $\|c_t-c^*_t\|/\|a\|$, the error of the expressed compensation at the trial's direction relative to the field's size, averaged over the first 20 combination trials. Each learner's tracker variance is $c\cdot0.002/p$, with $c$ chosen per learner, $p$ and turnover from $\{0.25,0.5,\dots,8\}$ on development seeds 100--109 (extended once to 0.125 or 16 where an optimum sat at the edge) and tested on seeds 200--219; at $c=1$ the code reproduces the untuned runs exactly. FCI-F minus global-F with fast turnover: $-0.06$, $-0.17$ $[-0.20,-0.13]$, $-0.34$ $[-0.37,-0.30]$ and $-0.42$ $[-0.46,-0.37]$ ($p=1,3,9,27$; Holm $p<0.001$ for $p\ge3$); the advantage shrinks with slow turnover by 0.00, 0.11, 0.27 $[0.23,0.30]$ and 0.29 $[0.24,0.34]$ (Holm $p<0.001$ for $p=9,27$). Errors with fast / slow turnover at $p=27$: FCI-F 0.21 / 0.21, global-F 0.63 / 0.34, single-context 0.67 / 0.39. With the error normalised by $\|c^*_t\|$ instead of the field's size, the differences are $-0.20$, $-0.42$ and $-0.48$ ($p=3,9,27$) and the shrinkage 0.30 and 0.30 ($p=9,27$). Untuned, with the single-context default variance for both learners, the differences were $-0.05$, $-0.13$, $-0.27$ and $-0.41$ and the shrinkage 0.07, 0.18 and 0.27 ($p=3,9,27$), and at $p=27$ with slow turnover the single-context learner was at 0.33 and global-F at 0.36; with tuning, single-context minus global-F is $+0.04$ to $+0.05$.

\subsection{Arm and learned-module protocols}\label{app:arm-protocol} \emph{Arm} (20 seeds): a unit-mass point makes minimum-jerk reaches of unit length to eight targets under PD feedback; the channels (launch direction, visual--proprioceptive discrepancy, path curvature, and a landmark channel for probe trials) carry Gaussian noise of s.d.\ 0.05 (0.1 in the dimension sweep) unless a channel's noise is varied. FCI: switch hazard 0.02 per module, new-context prior $\N(0,0.25I)$ ($0.25/p$ in the dimension sweep), outlier probability 0.02 and scale 50, 200 particles (100 in the dimension sweep; the single-context learner uses 50 and a random-walk variance of 0.002, in the sweep 20 and $0.002/p$); the global learner has one joint context at the per-module hazard unless marked matched. Composition: baseline 30 trials, A (visual rotation $\varphi=0.5$) 60, washout 30, B (force $b=0.5$) 60, washout 30, then A+B for 40; in the dimension sweep A and B last 100 trials and A+B 80. Aftereffect: baseline 30, rotation 40, then five reaches without vision or learning. Spontaneous recovery: exposure, a 10-trial washout, then 40 reaches with every channel masked. In the dimension sweep ($p=1,3,9,27$), FCI reaches 10\% relative error within 2.0--10.7 trials (retrieval inherits the precision of the stored context, which decreases with $p$) and the global learner within 7.2--80. \emph{Learned modules} (10 seeds), step by step: (1) signatures: on unperturbed reaches the agent applies Gaussian settings to each adapter (dither) and regresses the channel residuals on them, per reach direction where the design depends on it; (2) observable directions: per module block it keeps the eigen-directions of $\E[H^\top H]$ above 25\% of the block's largest and adapts only those; (3) self-model error: it applies random settings of size $a=0.25$ inside that subspace and fits the error budget below, then uses $R=(\sigma^2+\kappa^2)I$; (4) trust region: each module's expressed setting moves by at most 0.3 per trial, except into a context it has held stably before. The self-model's error budget is measured by applying random adapter settings of size $a=0.25$ inside the observable subspace on unperturbed reaches and fitting $e^2\approx\sigma^2+b^2+c^2g^2$ to the prediction errors $e$ against the predicted signal $g$; the budget is $\kappa=\sqrt{b^2+c^2S^2}$ for signals of size $S=0.5$. Composition time is the mean number of trials to relative error 0.2 on the first combination; its interval against the matched global learner is given above, and the per-seed records are in the code release (\texttt{deep2d}, \texttt{deep3d}).

\section{Additional figures and tables}\label{app:extra}
\input{supp/S_figrobot}

\begin{table*}[ht]
\centering\small
\caption{Offline replay (10 seeds; medians, composition and re-exposure means). \emph{Leak}: fraction of the adapted prediction, in whitened signal energy, contributed by unperturbed modules. Leak is measured on the \emph{expressed} setting. FCI expresses a new setting only after its persistence window ($k=5$ trials), so its zero leak includes wrong-module beliefs that the window keeps from being committed. The global learner switches at the matched change rate; at a third of it, its leak is 0.002/0.001/0.002/0.007, nuisance 0.000/0.010, re-exposure 1.1/0.3 and composition 22.3 and 20.4 trials.}\label{tab:offline}
\resizebox{\linewidth}{!}{\begin{tabular}{lcccc}
\toprule
 & FCI & global (matched) & single-context & gradient\\
\midrule
clean streams: trials with a false setting $>0.2$ & 0.7\% & 0.0\% & 47.8\% & 9.3\%\\
leak (camera / camera$_z$ / rotation / force) & \textbf{0 / 0 / 0 / 0} & 0.002/0.002/0.001/0.009 & 0.040/0.029/0.010/0.092 & 0.015/0.007/0.005/0.022\\
aftereffect after washout (camera / rotation / force) & 0.02 / 0.00 / 0.00 & 0 / 0 / 0 & 0.35 / 0.64 / 0.85 & 0.73 / 0.91 / 0.78\\
nuisance: actuator/world setting (light / tint) & 0.010 / 0.015 & 0.002 / 0.005 & 0.18 / 0.21 & 0.13 / 0.14\\
re-exposure camera / camera$_z$, trials to rel.\ error 0.2 & 2.0 / 9.6 & 0.9 / 2.9 & 2.6 / 9.0 & 21.0 / 20.6\\
composition camera+force, trials to rel.\ error 0.2 & \textbf{6.9} & 23.7 & 22.2 & 26.2\\
composition rotation+force, trials to rel.\ error 0.2 & \textbf{13.8} & 19.1 & 22.7 & 27.7\\
\bottomrule
\end{tabular}}
\end{table*}

\begin{table*}[t]
\centering\small
\caption{Ground-truth perturbations. Effects are measured on held-out episodes.}\label{tab:perturbations}
\resizebox{\linewidth}{!}{\begin{tabular}{llll}
\toprule
perturbation & implementation & module & effect on the channels\\
\midrule
camera & agentview camera moved 5\,cm sideways & perception & perceived offset $\approx$ 4.9\,cm, state-dependent\\
camera$_z$ & camera moved 5\,cm up & perception & $\approx$ 4.1\,cm\\
rotation & commanded translation rotated 0.5\,rad & actuator & 0.7\,mm per step, direction-dependent\\
force & 15\,N sideways on the hand & world & drift 1.2\,mm per step\\
light, tint & diffuse light $\times0.4$; blue table & none (nuisance) & perceived offset $\approx$ 0.5 / 0.6\,cm\\
\bottomrule
\end{tabular}}
\end{table*}

\begin{table}[ht]
\centering\scriptsize
\caption{Closed loop on LIBERO-spatial, 20 seeds (none and oracle: 10). Success / mean deviation from the plan (cm). Each seed has 44 episodes: 24 perturbed, 17 clean (washouts included) and 3 nuisance episodes counted under \emph{all} only; \emph{first}: first episode of a change. Further learners are in \cref{tab:closed-more}.}\label{tab:closed}
\setlength{\tabcolsep}{2.5pt}
\begin{tabular}{lcccc}
\toprule
 & perturbed & first & clean & all\\
\midrule
oracle setting & 0.85 / 1.07 & 0.83 / 1.23 & 0.92 / 0.43 & 0.89 / 0.80\\
no adaptation & 0.31 / 4.07 & 0.26 / 4.26 & 0.92 / 0.43 & 0.59 / 2.44\\
\midrule
FCI & 0.77 / 1.38 & 0.64 / 2.00 & \textbf{0.91} / 0.58 & 0.83 / 1.03\\
single-context & 0.81 / \textbf{1.09} & 0.74 / \textbf{1.44} & 0.85 / 0.90 & 0.84 / 0.99\\
FCI-F ($\tau=0.99$) & \textbf{0.85} / 1.11 & \textbf{0.81} / 1.46 & 0.89 / 0.58 & \textbf{0.86} / \textbf{0.88}\\
\bottomrule
\end{tabular}
\end{table}

\begin{table}[ht]
\centering\small
\caption{Closed loop on LIBERO-spatial: the other non-factored learners (global, ungated and at a third of FCI's prior change rate: 20 seeds; gradient: 10). Cells as in \cref{tab:closed}.}\label{tab:closed-more}
\begin{tabular}{lcccc}
\toprule
 & perturbed & first episode of a change & clean & all\\
\midrule
global (ungated) & 0.75 / 1.40 & 0.62 / 1.94 & 0.88 / 0.52 & 0.81 / 1.02\\
gradient (all channels) & 0.71 / 1.54 & 0.50 / 2.21 & 0.84 / 1.10 & 0.78 / 1.31\\
\bottomrule
\end{tabular}
\end{table}

\begin{table*}[ht]
\centering\small
\caption{Ablation of FCI-F. Pre-registered ablation (LIBERO-spatial, 1{,}100 paired episodes over two stream suites, Holm-corrected over the four hypotheses) and the nominal-calibrated gates (880 episodes). Each variant differs from FCI-F in one respect. Differences are FCI-F minus variant (negative deviation favours FCI-F). $^\dagger$With retrieval through merging closed, the re-exposures of the same suite give $-0.12$\,cm $[-0.19,-0.04]$.}\label{tab:mechanism}
\resizebox{\linewidth}{!}{\begin{tabular}{llll}
\toprule
variant & what it removes & deviation (cm) & success\\
\midrule
no retrieval of stored contexts$^\dagger$ & memory & $-0.05$ $[-0.16,+0.06]$, $p=0.37$ & $0.000$\\
per-module change detection (GLR) + reset & contextual inference, return to base & $\mathbf{-0.11}$ $[-0.17,-0.07]$, $p<0.001$ & $+0.014$\\
global posterior gates all modules & ``where'' & $-0.07$ $[-0.12,0.00]$, $p=0.10$ & $+0.029$\\
energy gate + reset & ``where'' and Bayesian ``when'' & $\mathbf{-0.51}$ $[-0.60,-0.43]$, $p<0.001$ & $\mathbf{+0.092}$\\
\midrule
nominal-calibrated gate around single-context & module inference & $\mathbf{-0.31}$ $[-0.37,-0.24]$ & $\mathbf{+0.057}$ $[+0.022,+0.095]$\\
nominal-calibrated gate around joint gradient & module inference & $\mathbf{-1.20}$ $[-1.63,-0.83]$ & $\mathbf{+0.094}$ $[+0.052,+0.142]$\\
\bottomrule
\end{tabular}}
\end{table*}

\begin{table*}[ht]
\centering\footnotesize
\caption{FCI against its ancestors (evaluation A, offline, LIBERO-spatial; \cref{app:ancestors}). Top: pre-registered tests, FCI-F (T stream) or FCI (offline suite) minus the ancestor; negative favours FCI. T stream: compensation error relative to the episode RMS over 1{,}200 novel-composition pairs, cluster bootstrap and Holm, with the two-way bootstrap over seeds and clusters; offline suite: 50 seeds, seed bootstrap. Bold: confirmed by the plan's rule. Bottom: levels. Offline suite: trials to relative error 0.2 on the first composition, leak after single perturbations, aftereffect after washout, false settings on clean streams, nuisance settings, trials to 0.2 on re-exposure; T stream: mean relative error on novel compositions, first exposures and re-exposures. FCI and the matched global learner carry their trackers on the T stream (FCI-F, global-F).}\label{tab:ancestors}
\resizebox{\textwidth}{!}{\begin{tabular}{llll}
\toprule
test & estimate $[95\%]$ & Holm $p$ & seeds\\
\midrule
A1 FCI-F $-$ fswitch, novel compositions & $\mathbf{-0.043}$ $[-0.052,-0.034]$ & $<$0.001 & $<$0.001\\
A2 FCI-F $-$ group lasso, novel compositions & $\mathbf{-0.084}$ $[-0.097,-0.072]$ & $<$0.001 & $<$0.001\\
A3 FCI $-$ fswitch, composition trials & $\mathbf{-8.7}$ $[-10.7,-6.7]$ & $<$0.001 & --\\
A4 FCI $-$ group lasso, leak (equivalence $\pm0.02$) & $-0.22$ $[-0.24,-0.20]$ & outside $\pm0.02$ & --\\
A1$'$, A3$'$, A4$'$ fswitch-lock & $-0.044$, $-8.6$, $-0.017$ $[-0.025,-0.012]$ & $<$0.001; outside $\pm0.02$ & $<$0.001, --\\
A1$'$, A3$'$, A4$'$ gated group lasso & $-0.088$, $-12.9$, $-0.14$ & $<$0.001; outside $\pm0.02$ & $<$0.001, --\\
\midrule
learner & compos.\ / leak / aftereff.\ / false / nuis.\ / re-exp. & \multicolumn{2}{l}{novel / first / re-exposure (T)}\\
\midrule
FCI (FCI-F on T) & 8.5 / 0.002 / 0.05 / 0.02 / 0.02 / 12.9 & \multicolumn{2}{l}{0.272 / 0.351 / 0.297}\\
global, matched (global-F on T) & 26.2 / 0.006 / 0.006 / 0.001 / 0.01 / 12.8 & \multicolumn{2}{l}{0.299 / 0.473 / 0.356}\\
single-context & 21.1 / 0.05 / 0.67 / 0.46 / 0.20 / 21.9 & \multicolumn{2}{l}{--}\\
fswitch & 17.2 / 0.02 / 0.14 / 0.21 / 0.13 / 19.8 & \multicolumn{2}{l}{0.315 / 0.329 / 0.312}\\
fswitch-lock & 17.1 / 0.02 / 0.05 / 0.13 / 0.07 / 20.0 & \multicolumn{2}{l}{0.316 / 0.318 / 0.308}\\
group lasso ($K=5$, $\lambda=0.3$) & 15.9 / 0.22 / 0.74 / 0.90 / 0.57 / 22.5 & \multicolumn{2}{l}{0.356 / 0.481 / 0.491}\\
gated group lasso & 21.4 / 0.14 / 0.95 / 0.59 / 0.42 / 22.2 & \multicolumn{2}{l}{0.360 / 0.485 / 0.492}\\
\bottomrule
\end{tabular}}
\end{table*}

\begin{table*}[ht]
\centering\footnotesize
\caption{One mechanism at a time (evaluation S, LIBERO-spatial; \cref{app:switch,fig:switch}). Top: pre-registered primary tests, reference minus the variant with one switch removed; negative favours the reference. Closed loop: deviation in cm, 80 seeds, cluster bootstrap with Holm over S1--S4, S7, S8 and the two-way bootstrap over seeds and clusters (\emph{seeds}); S5 and S6 were moved to the secondary family by the development rule. Offline: T stream as A1 (1{,}200 pairs), offline suite as A3 (100 seeds, seed bootstrap), Holm over OM1, OM2, OF. Bold: confirmed by the plan's rule. Bottom: offline suite levels (trials to relative error 0.2 on the first composition, aftereffect after washout, false settings on clean streams, nuisance settings, trials to 0.2 on re-exposure).}\label{tab:switch}
\resizebox{\textwidth}{!}{\begin{tabular}{lllll}
\toprule
test & episodes (pairs) & estimate $[95\%]$ & Holm $p$ & seeds\\
\midrule
S1 FCI-F $-$ no memory & re-exposures (400) & $\mathbf{-0.103}$ $[-0.138,-0.072]$ & $<$0.001 & $<$0.001\\
S2 FCI-F $-$ global, matched & staggered compositions (320) & $\mathbf{-0.258}$ $[-0.338,-0.178]$ & $<$0.001 & $<$0.001\\
S3 FCI-F $-$ global, matched & first exposures (320) & $\mathbf{-0.303}$ $[-0.375,-0.230]$ & $<$0.001 & $<$0.001\\
S4 FCI-F $-$ learnable base & clean after a change (880) & $\mathbf{-0.071}$ $[-0.094,-0.050]$ & $<$0.001 & 0.001\\
S7 FCI-F $-$ tracker always on & clean (960) & $\mathbf{-0.183}$ $[-0.229,-0.138]$ & $<$0.001 & $<$0.001\\
S8 FCI-F $-$ no tracker & first exposures (320) & $\mathbf{-0.802}$ $[-0.896,-0.709]$ & $<$0.001 & $<$0.001\\
S5 FCI-F $-$ window of one trial (secondary) & clean (960) & $-0.057$ $[-0.085,-0.031]$ & -- & $<$0.001\\
S6 FCI-F $-$ no commitment (secondary) & clean (960) & $-0.027$ $[-0.066,+0.007]$ & -- & 0.25\\
OM1 FCI-F $-$ no memory & T stream, novel compositions (1{,}200) & $\mathbf{-0.077}$ $[-0.083,-0.070]$ & $<$0.001 & $<$0.001\\
OM2 FCI $-$ no memory & offline suite, trials to compose (100) & $\mathbf{-12.8}$ $[-14.7,-10.9]$ & $<$0.001 & --\\
OF FCI $-$ global, matched & offline suite, trials to compose (100) & $\mathbf{-18.0}$ $[-20.5,-15.6]$ & $<$0.001 & --\\
\midrule
learner (offline suite) & \multicolumn{4}{l}{compos.\ / aftereff.\ / false / nuis.\ / re-exp.}\\
\midrule
FCI & \multicolumn{4}{l}{9.2 / 0.058 / 0.015 / 0.018 / 13.0}\\
no memory & \multicolumn{4}{l}{22.0 / 0.049 / 0.014 / 0.017 / 20.7}\\
learnable base & \multicolumn{4}{l}{9.6 / 0.186 / 0.120 / 0.104 / 12.9}\\
no commitment & \multicolumn{4}{l}{6.3 / 0.046 / 0.122 / 0.074 / 12.9}\\
window of one trial & \multicolumn{4}{l}{8.3 / 0.069 / 0.096 / 0.069 / 13.0}\\
global, matched & \multicolumn{4}{l}{27.3 / 0.001 / 0.001 / 0.015 / 12.8}\\
fswitch (no memory, lock or commitment) & \multicolumn{4}{l}{18.0 / 0.150 / 0.199 / 0.129 / 20.2}\\
\bottomrule
\end{tabular}}
\end{table*}

\clearpage
\section{Probing in the idealised arm}\label{app:probing}

With the probe rule of \cref{sec:model} at probe cost 1.0, FCI keeps attribution error at or below 0.031 in every ambiguity condition (at most 0.037 over the four costs tested, 0.03--1.0). At that cost it spends 0.25 probes on average when the change is identifiable and about one when it is not. The non-factored learners (the global one at FCI's per-module rate) stay at 0.08--0.73 with six scheduled probes.

%% file: supp/related_table.tex
\begin{table*}[ht]
\centering\scriptsize
\caption{FCI and related methods: what each infers online, whether it factors over the agent's modules, recalls and composes stored contexts and keeps a locked base, and what it needs before deployment. With FCI-F's tracker and a base prior calibrated on clean episodes, factorial switching with memory is equivalent to FCI-F within 0.10\,cm in closed loop (W1), so the two protect the base alike there.}\label{tab:related}
\setlength{\tabcolsep}{3pt}\renewcommand{\arraystretch}{1.1}
\resizebox{\ifdim\width>\linewidth\linewidth\else\width\fi}{!}{%
\begin{tabular}{>{\raggedright\arraybackslash}p{0.19\linewidth}>{\raggedright\arraybackslash}p{0.2\linewidth}>{\raggedright\arraybackslash}p{0.07\linewidth}>{\raggedright\arraybackslash}p{0.09\linewidth}>{\raggedright\arraybackslash}p{0.09\linewidth}>{\raggedright\arraybackslash}p{0.07\linewidth}>{\raggedright\arraybackslash}p{0.17\linewidth}}
\toprule
method & inferred online & factored over modules & stored contexts recalled & stored parts composed & locked base & needs before deployment\\
\midrule
COIN~\citep{heald2021coin} & one context of the whole learner & no & yes & no & no & context prior\\
MOSAIC~\citep{haruno2001mosaic} & responsibilities of controller pairs & no & fixed set & blended & no & trained pairs\\
switching state-space models~\citep{ghahramani2000sss,fox2011slds,linderman2017rslds} & one discrete mode of one process (batch) & no & yes & no & no & none (modes learned)\\
factorial HMM, factorial SLDS~\citep{ghahramani1997fhmm,quinn2009fslds} & several discrete chains & chains & yes & yes & no & regimes learned offline\\
multiple-model fault banks~\citep{zhang1998imm} & which designed fault model holds & per component & designed set & enumerated & nominal model & fault models designed in advance\\
GLR detection with reset~\citep{willsky1976glr} & change time and size & per hypothesis & no & no & reset to nominal & detection threshold\\
factorial switching with memory (J, J$'$, W) & per-module chains & yes & yes & yes & learnable; calibrated prior in W & none (W: clean calibration episodes)\\
context mixtures~\citep{nagabandi2019mole,jerfel2019} & context of the whole model & no & yes & no & no & meta-trained prior\\
Dirichlet-process experts~\citep{lee2020cndpm} & expert for each datum & no & yes & no (mixture) & no & labels while learning\\
prompt pools~\citep{wang2022l2p} & prompts by key--query match & no & yes & top-$N$ prompts & frozen backbone & prompts and keys trained on labelled task data\\
adapter fusion~\citep{pfeiffer2021adapterfusion,huang2024lorahub} & weights over task adapters & per adapter & yes & yes & frozen base & adapters per known task; labelled target-task data (few examples in LoraHub)\\
compositional lifelong modules~\citep{mendez2021lifelong} & structure over shared components & components & yes & yes & no & task identity\\
learned adaptation module~\citep{kumar2021rma} & adapter setting from channel history & no & no & implicit & frozen base policy, no gate & training on the perturbation family\\
\midrule
FCI (this paper) & which modules changed, from signature-weighted residuals; stored or new context of each & yes & yes & yes & yes, with a gate & signatures $H_m$, known or self-estimated\\
\bottomrule
\end{tabular}}
\end{table*}

%% file: supp/reporting_table.tex
\begin{table*}[ht]
\centering\scriptsize
\caption{Reporting checks for the closed-loop tests of S, J and J$'$ (post hoc; registered families, rules and verdicts unchanged). FCI-F minus comparison, deviation in cm; intervals from the bootstrap over (task, demonstration) clusters and the two-way bootstrap over seeds and clusters; \emph{Holm}: Holm applied to the two-way $p$ within the primary family; \emph{flip}: sign-flip randomisation test of the mean of per-seed mean differences (100{,}000 flips; in parentheses, seeds in which FCI-F is lower); pair s.d.\ in development and on test; power of the registered rule at the developed effect with the development dispersion (stated) and with the test dispersion; \emph{detectable}: difference detectable with power 0.8 at the two-way standard error. $^\ast$Secondary (moved out of the family by the development rule); power for one test alone.}\label{tab:reporting}
\setlength{\tabcolsep}{3pt}
\resizebox{\ifdim\width>\linewidth\linewidth\else\width\fi}{!}{%
\begin{tabular}{lrllllccc}
\toprule
test & estimate & 95\% clusters & two-way & Holm & flip $p$ (seeds) & s.d.\ dev / test & power stated / test & detectable\\
\midrule
\multicolumn{9}{l}{\emph{One mechanism at a time (S), 80 seeds}}\\
S1 memory, re-exposures & $-$0.103 & $[-0.138,-0.072]$ & $[-0.181,-0.054]$ & $<$.0005 & $<$.001 (66) & 0.28 / 0.37 & 0.90 / 0.73 & 0.09\\
S2 factoring, staggered & $-$0.258 & $[-0.338,-0.178]$ & $[-0.365,-0.147]$ & .001 & $<$.001 (75) & 0.77 / 0.46 & 1.00 / 1.00 & 0.16\\
S3 factoring, first exposures & $-$0.303 & $[-0.375,-0.230]$ & $[-0.406,-0.205]$ & $<$.0005 & $<$.001 (73) & 0.46 / 0.49 & 1.00 / 1.00 & 0.14\\
S4 lock, clean after a change & $-$0.071 & $[-0.094,-0.050]$ & $[-0.109,-0.037]$ & .001 & $<$.001 (61) & 0.23 / 0.28 & 0.81 / 0.62 & 0.05\\
S5 window, clean$^\ast$ & $-$0.057 & $[-0.085,-0.031]$ & $[-0.096,-0.023]$ & -- & $<$.001 (66) & 0.27 / 0.29 & 0.47 / 0.45 & 0.05\\
S6 commitment, clean$^\ast$ & $-$0.027 & $[-0.066,+0.007]$ & $[-0.086,+0.016]$ & -- & .025 (45) & 0.25 / 0.41 & 0.07 / 0.04 & 0.07\\
S7 gate, clean & $-$0.183 & $[-0.229,-0.138]$ & $[-0.238,-0.124]$ & $<$.0005 & $<$.001 (79) & 0.26 / 0.39 & 1.00 / 1.00 & 0.08\\
S8 tracker, first exposures & $-$0.802 & $[-0.896,-0.709]$ & $[-0.930,-0.682]$ & $<$.0005 & $<$.001 (80) & 0.75 / 0.57 & 1.00 / 1.00 & 0.18\\
\multicolumn{9}{l}{\emph{Joint posterior against independent memory (J), 80 seeds}}\\
J6 dynamics first exposures & $-$0.577 & $[-1.194,-0.170]$ & $[-1.714,-0.079]$ & .024 & $<$.001 (44) & 0.46 / 3.23 & 0.00 / 0.00 & 1.17\\
J7 a dynamics module joins & $-$0.148 & $[-0.238,-0.066]$ & $[-0.322,-0.001]$ & .049 & .003 (51) & 0.40 / 0.62 & 0.04 / 0.01 & 0.23\\
J8 all episodes & $-$0.394 & $[-0.509,-0.300]$ & $[-0.637,-0.252]$ & $<$.0005 & $<$.001 (77) & 0.75 / 2.46 & 0.84 / 0.14 & 0.27\\
\multicolumn{9}{l}{\emph{Bounded independent memory and factorial switching with memory (J$'$), 40 seeds}}\\
J$'$1 bounded indep., all & $-$0.184 & $[-0.244,-0.109]$ & $[-0.279,-0.046]$ & .020 & $<$.001 (36) & 0.52 / 1.08 & 0.91 / 0.34 & 0.17\\
J$'$2 bounded indep., dynamics first$^\ast$ & $-$0.308 & $[-0.529,-0.117]$ & $[-0.742,+0.021]$ & -- & .010 (21) & 0.46 / 1.04 & 0.00 / 0.00 & 0.55\\
J$'$3 fswitch, memory and tracker, all$^\ast$ & $+$0.056 & $[+0.001,+0.139]$ & $[-0.011,+0.196]$ & -- & .010 (14) & 0.45 / 0.91 & 0.10 / 0.06 & 0.15\\
J$'$4 fswitch with memory, all$^\ast$ & 0.000 & $[-0.035,+0.041]$ & $[-0.073,+0.116]$ & -- & .997 (21) & 0.41 / 1.03 & 0.12 / 0.05 & 0.13\\
\bottomrule
\end{tabular}}
\end{table*}

%% file: supp/ledger_table.tex
\begin{table}[htp]
\centering\scriptsize
\caption{Every primary test of the pre-registered evaluations, generated from the stored statistics (W's tests are secondary under its development rule; \cref{tab:w}). FCI-F minus comparison (FCI where marked; J: minus independent per-module memory; J$'$: minus bounded independent memory); estimate with 95\% intervals from the bootstrap over (task, demonstration) clusters (A3, A4, P3, G4, OM2, OF, L, I, J1--J3: over seeds) and from the two-way bootstrap over seeds and clusters (\emph{two-way}; P3, G4: seed bootstrap); Holm $p$ within each evaluation's family; \emph{seeds}: two-way $p$, for the early evaluations computed afterwards. A bootstrap $p$ is twice the smaller share of 4{,}000 resamples on either side of zero; $<$.0005 marks a share of zero (before Holm). Non-inferiority rows: one-sided $p$ against the margin. Q is the recurring-context stream's quiet check, whose criterion is an upper bound of at most 0.10\,cm. $^\ddagger$Prior change rate a third of FCI's. $^\S$Added after J's development and before its LIBERO test data.}\label{tab:ledger}
\setlength{\tabcolsep}{3pt}\renewcommand{\arraystretch}{0.81}
\resizebox{\ifdim\width>\linewidth\linewidth\else\width\fi}{!}{%
\begin{tabular}{llrlllll}
\toprule
test & comparison & pairs & estimate & 95\% clusters & two-way & Holm $p$ & seeds $p$\\
\midrule
\multicolumn{8}{l}{\emph{Ablation, LIBERO-spatial, deviation in cm}}\\
H1 & no-memory variant, re-exposures & 40 & $-0.048$ & $[-0.160,+0.061]$ & -- & .366 & --\\
H2 & detection + reset & 1{,}100 & $-0.112$ & $[-0.166,-0.066]$ & $[-0.235,-0.044]$ & $<$.0005 & .002\\
H3 & global posterior gate$^\ddagger$ & 1{,}100 & $-0.069$ & $[-0.121,0.000]$ & $[-0.131,+0.017]$ & .101 & .090\\
H4 & energy gate + reset & 1{,}100 & $-0.514$ & $[-0.604,-0.431]$ & $[-0.616,-0.421]$ & $<$.0005 & $<$.0005\\
\multicolumn{8}{l}{\emph{Recurring contexts, LIBERO-spatial, deviation in cm}}\\
R1 & no memory, re-exposures & 160 & $-0.162$ & $[-0.207,-0.113]$ & $[-0.232,-0.092]$ & $<$.0005 & $<$.0005\\
R2 & global posterior$^\ddagger$, compositions & 60 & $-0.142$ & $[-0.371,+0.084]$ & $[-0.477,+0.209]$ & .209 & .389\\
R3 & detection + reset, all & 400 & $-0.055$ & $[-0.109,+0.003]$ & $[-0.135,+0.030]$ & .129 & .191\\
R4 & single-context, compositions & 60 & $-0.253$ & $[-0.404,-0.065]$ & $[-0.482,+0.059]$ & .032 & .099\\
D1 & as R1, affine adapter & 160 & $-0.201$ & $[-0.254,-0.148]$ & $[-0.284,-0.101]$ & $<$.0005 & .004\\
D2 & as R2, affine adapter & 60 & $-0.108$ & $[-0.276,+0.067]$ & $[-0.374,+0.173]$ & .227 & .414\\
Q & quiet check: cost growth against no adaptation & 160 & $-0.011$ & $[-0.073,+0.032]$ & -- & .759 & --\\
\multicolumn{8}{l}{\emph{Global posterior at the matched change rate, LIBERO-spatial, deviation in cm}}\\
M1 & as H3, all episodes & 1{,}100 & $-0.034$ & $[-0.081,+0.023]$ & $[-0.090,+0.041]$ & .399 & .263\\
M2 & as R2, compositions & 60 & $-0.092$ & $[-0.257,+0.097]$ & $[-0.329,+0.205]$ & .399 & .468\\
M3 & as D2, compositions & 60 & $-0.160$ & $[-0.351,+0.019]$ & $[-0.421,+0.099]$ & .237 & .188\\
\multicolumn{8}{l}{\emph{Rich contexts (F) and its replication, novel compositions, deviation in cm}}\\
F1 (F) & matched global posterior & 120 & $-0.294$ & $[-0.651,-0.031]$ & $[-0.896,+0.089]$ & .021 & .143\\
F2 (F) & single-context & 120 & $-0.369$ & $[-0.642,-0.100]$ & $[-0.765,+0.050]$ & .016 & .069\\
F1 (replication) & matched global posterior & 1{,}200 & $-0.112$ & $[-0.227,+0.038]$ & $[-0.244,+0.074]$ & .124 & .171\\
F2 (replication) & single-context & 1{,}200 & $-0.241$ & $[-0.348,-0.117]$ & $[-0.363,-0.086]$ & .004 & .009\\
\multicolumn{8}{l}{\emph{New suite, LIBERO-goal: deviation in cm (P1, P2), offline wrong-module share (P3)}}\\
P1 & single-context & 270 & $-0.521$ & $[-0.731,-0.316]$ & $[-0.881,-0.180]$ & $<$.002 & .004\\
P2 & detection + reset & 270 & $-0.215$ & $[-0.535,+0.039]$ & $[-0.764,+0.200]$ & .107 & .335\\
P3 & single-context (FCI), offline in-family share & 30 & $-0.145$ & $[-0.235,-0.056]$ & $[-0.205,-0.085]$ & $<$.002 & $<$.0005\\
\multicolumn{8}{l}{\emph{Long horizon, LIBERO-10: deviation in cm (G1--G3), offline out-of-family share (G4)}}\\
G1 & single-context & 470 & $+0.173$ & $[+0.023,+0.356]$ & $[-0.007,+0.402]$ & .080 & .066\\
G2 & detection + reset & 470 & $-0.068$ & $[-0.183,+0.044]$ & $[-0.256,+0.142]$ & .675 & .445\\
G3 & global posterior$^\ddagger$, perturbed & 260 & $-0.060$ & $[-0.230,+0.112]$ & $[-0.360,+0.245]$ & .951 & .673\\
G4 & single-context (FCI), offline & 40 & $-0.035$ & $[-0.145,+0.071]$ & $[-0.107,+0.048]$ & .951 & .381\\
\multicolumn{8}{l}{\emph{Turnover, offline, compensation error relative to its RMS (300 seeds)}}\\
T1 & matched global, shuffled novel trials & 1{,}200 & $-0.060$ & $[-0.064,-0.056]$ & $[-0.066,-0.054]$ & $<$.0005 & $<$.0005\\
T2 & shuffled minus natural order & 1{,}200 & $-0.034$ & $[-0.040,-0.028]$ & $[-0.042,-0.026]$ & $<$.0005 & $<$.0005\\
U1 & states shuffled minus natural & 1{,}200 & $-0.024$ & $[-0.029,-0.019]$ & $[-0.031,-0.018]$ & $<$.0005 & $<$.0005\\
U2 & states minus residuals shuffled & 1{,}200 & $-0.008$ & $[-0.012,-0.004]$ & $[-0.014,-0.002]$ & $<$.0005 & .010\\
\multicolumn{8}{l}{\emph{Learned VLA policy (V), success; non-inferiority at margin 0.05 with one-sided $p$}}\\
V1 & single-context & 3{,}600 & $+0.031$ & $[0.000,+0.066]$ & $[-0.010,+0.074]$ & .101 & .136\\
V2 & RMA-style module & 3{,}600 & $-0.029$ & $[-0.053,-0.005]$ & $[-0.062,+0.003]$ & .042 & .079\\
V3 & detection + reset & 3{,}600 & $+0.018$ & $[-0.006,+0.044]$ & $[-0.015,+0.054]$ & .143 & .312\\
N1 & non-inferiority, single-context & 3{,}600 & $+0.031$ & $[0.000,+0.066]$ & $[-0.010,+0.074]$ & $<$.0005 & $<$.0005\\
N2 & non-inferiority, RMA-style module & 3{,}600 & $-0.029$ & $[-0.053,-0.005]$ & $[-0.062,+0.003]$ & .048 & .104\\
N3 & non-inferiority, detection + reset & 3{,}600 & $+0.018$ & $[-0.006,+0.044]$ & $[-0.015,+0.054]$ & $<$.0005 & $<$.001\\
\multicolumn{8}{l}{\emph{Ancestors, offline LIBERO-spatial (A): relative error (A1, A2), trials (A3), leak (A4)}}\\
A1 & fswitch, novel compositions & 1{,}200 & $-0.043$ & $[-0.052,-0.034]$ & $[-0.053,-0.033]$ & $<$.0005 & $<$.0005\\
A2 & windowed group lasso, novel compositions & 1{,}200 & $-0.084$ & $[-0.097,-0.072]$ & $[-0.098,-0.070]$ & $<$.0005 & $<$.0005\\
A3 & fswitch (FCI), trials to 0.2 & 50 & $-8.66$ & $[-10.70,-6.70]$ & -- & $<$.0005 & --\\
A4 & group lasso (FCI), leak, equivalence & 50 & $-0.219$ & $[-0.243,-0.197]$ & -- & outside $\pm0.02$ & --\\
\multicolumn{8}{l}{\emph{Outside the learned module's range (O), success}}\\
O1 & RMA-style module, 1.0 rad & 400 & $+0.172$ & $[+0.107,+0.240]$ & $[+0.069,+0.271]$ & $<$.0005 & .001\\
O2 & O1 minus the 0.5 rad difference & 400 & $+0.297$ & $[+0.209,+0.386]$ & $[+0.158,+0.435]$ & $<$.0005 & $<$.0005\\
O3 & RMA-style module, curl & 400 & $-0.062$ & $[-0.122,0.000]$ & $[-0.156,+0.029]$ & .052 & .185\\
O-A & non-inferiority, 1.0 rad & 400 & $+0.172$ & $[+0.107,+0.240]$ & $[+0.069,+0.271]$ & $<$.0005 & $<$.0005\\
O-B & non-inferiority, curl & 400 & $-0.062$ & $[-0.122,0.000]$ & $[-0.156,+0.029]$ & .659 & .604\\
\multicolumn{8}{l}{\emph{Composition with an out-of-range component (C), success}}\\
C1 & RMA-style module & 400 & $+0.435$ & $[+0.369,+0.501]$ & $[+0.338,+0.531]$ & $<$.0005 & $<$.0005\\
C2 & detection + reset & 400 & $+0.062$ & $[+0.013,+0.112]$ & $[-0.017,+0.147]$ & .014 & .137\\
C3 & matched global posterior & 400 & $+0.062$ & $[+0.022,+0.104]$ & $[-0.010,+0.144]$ & .005 & .107\\
C-D & non-inferiority, detection + reset & 400 & $+0.062$ & $[+0.013,+0.112]$ & $[-0.017,+0.147]$ & $<$.0005 & .004\\
C-G & non-inferiority, matched global & 400 & $+0.062$ & $[+0.022,+0.104]$ & $[-0.010,+0.144]$ & $<$.0005 & .002\\
\bottomrule
\end{tabular}}
\end{table}
\begin{table}[htp]
\centering\scriptsize
\caption{Every primary test of the pre-registered evaluations (continued from \cref{tab:ledger}; same conventions).}\label{tab:ledger2}
\setlength{\tabcolsep}{3pt}\renewcommand{\arraystretch}{0.81}
\resizebox{\ifdim\width>\linewidth\linewidth\else\width\fi}{!}{%
\begin{tabular}{llrlllll}
\toprule
test & comparison & pairs & estimate & 95\% clusters & two-way & Holm $p$ & seeds $p$\\
\midrule
\multicolumn{8}{l}{\emph{One mechanism at a time (S), LIBERO-spatial: closed loop deviation in cm; offline relative error (OM1), trials (OM2, OF)}}\\
S1 & no memory, re-exposures & 400 & $-0.103$ & $[-0.138,-0.072]$ & $[-0.181,-0.054]$ & $<$.0005 & $<$.0005\\
S2 & matched global, staggered compositions & 320 & $-0.258$ & $[-0.338,-0.178]$ & $[-0.365,-0.147]$ & $<$.0005 & $<$.001\\
S3 & matched global, first exposures & 320 & $-0.303$ & $[-0.375,-0.230]$ & $[-0.406,-0.205]$ & $<$.0005 & $<$.0005\\
S4 & learnable base, clean after a change & 880 & $-0.071$ & $[-0.094,-0.050]$ & $[-0.109,-0.037]$ & $<$.0005 & .001\\
S7 & tracker always on, clean & 960 & $-0.183$ & $[-0.229,-0.138]$ & $[-0.238,-0.124]$ & $<$.0005 & $<$.0005\\
S8 & no tracker, first exposures & 320 & $-0.802$ & $[-0.896,-0.709]$ & $[-0.930,-0.682]$ & $<$.0005 & $<$.0005\\
OM1 & no memory, T stream, novel compositions & 1{,}200 & $-0.077$ & $[-0.083,-0.070]$ & $[-0.085,-0.069]$ & $<$.0005 & $<$.0005\\
OM2 & no memory (FCI), trials to compose & 100 & $-12.8$ & $[-14.7,-10.9]$ & -- & $<$.0005 & --\\
OF & matched global (FCI), trials to compose & 100 & $-18.0$ & $[-20.5,-15.6]$ & -- & $<$.0005 & --\\
\multicolumn{8}{l}{\emph{Modular linear systems (L), contrast over a condition (last minus first level), relative error; 40 seeds}}\\
L1 & channels 2 to 6, first exposures, single-context (predicted $+$) & 40 & $-0.151$ & $[-0.202,-0.101]$ & -- & $<$.0005 & --\\
L2 & turnover constant to fast, compositions, matched global & 40 & $-0.019$ & $[-0.090,+0.055]$ & -- & 1.000 & --\\
L3 & parameters 1 to 9, compositions, matched global & 40 & $-0.205$ & $[-0.285,-0.130]$ & -- & $<$.0005 & --\\
L4 & outlier rate 0 to 0.2, clean, single-context & 40 & $+0.004$ & $[-0.011,+0.018]$ & -- & 1.000 & --\\
L5 & parameters 1 to 9, re-exposures, no memory & 40 & $-0.194$ & $[-0.244,-0.143]$ & -- & $<$.0005 & --\\
\multicolumn{8}{l}{\emph{Frozen image classifier (I), CIFAR-10.1, accuracy, FCI minus comparison (positive favours FCI); 40 seeds}}\\
I1 & matched global (FCI), compositions & 40 & $+0.040$ & $[+0.033,+0.048]$ & -- & $<$.0005 & --\\
I3 & single-context (FCI), compositions & 40 & $+0.021$ & $[+0.015,+0.027]$ & -- & $<$.0005 & --\\
I5 & single-context (FCI), clean after a change & 40 & $+0.005$ & $[+0.003,+0.006]$ & -- & $<$.0005 & --\\
\multicolumn{8}{l}{\emph{Joint posterior against independent per-module memory (J): linear (100 seeds) and offline, relative error or share; closed loop, cm}}\\
J1 & linear, base, first exposures & 100 & $+0.005$ & $[-0.005,+0.017]$ & -- & .353 & --\\
J2 & linear, base, first exposures, wrong-module share & 100 & $-0.044$ & $[-0.069,-0.020]$ & -- & $<$.0005 & --\\
J3 & linear, channels 2 to 6, first exposures (predicted $+$) & 100 & $-0.047$ & $[-0.071,-0.023]$ & -- & $<$.0005 & --\\
J4 & offline, first exposures of rotation or force & 600 & $-0.153$ & $[-0.193,-0.117]$ & $[-0.214,-0.103]$ & $<$.0005 & $<$.0005\\
J5 & offline, the same episodes, wrong-module share & 600 & $-0.105$ & $[-0.138,-0.075]$ & $[-0.151,-0.064]$ & $<$.0005 & $<$.0005\\
J9 & offline, all episodes$^\S$ & 4{,}800 & $-0.068$ & $[-0.076,-0.059]$ & $[-0.081,-0.056]$ & $<$.0005 & $<$.0005\\
J6 & closed loop, first exposures of a dynamics module & 160 & $-0.577$ & $[-1.194,-0.170]$ & $[-1.714,-0.079]$ & $<$.0005 & .012\\
J7 & closed loop, a dynamics module joins (staggered) & 160 & $-0.148$ & $[-0.238,-0.066]$ & $[-0.322,-0.001]$ & $<$.001 & .049\\
J8 & closed loop, all episodes$^\S$ & 2{,}400 & $-0.394$ & $[-0.509,-0.300]$ & $[-0.637,-0.252]$ & $<$.0005 & $<$.0005\\
\multicolumn{8}{l}{\emph{Bounded independent memory (J$'$), closed loop, deviation in cm; 40 seeds}}\\
J$'$1 & bounded independent memory, all episodes & 1{,}200 & $-0.184$ & $[-0.244,-0.109]$ & $[-0.279,-0.046]$ & $<$.0005 & .020\\
\bottomrule
\end{tabular}}
\end{table}

%% file: supp/jprime_table.tex
\begin{table}[ht]
\centering\scriptsize
\caption{Evaluation J$'$, closed loop, 40 test seeds: FCI-F minus each comparison by episode class, deviation in cm
(negative favours FCI-F; success: positive favours FCI-F), with 95\% intervals from the bootstrap over (task,
demonstration) clusters and the number of seeds whose mean difference favours FCI-F (of 40; for success, of the seeds
with a nonzero difference). J$'$1 is the primary test; J$'$2 to J$'$4 were moved to the secondary family by the
development rule. FCI-F's mean deviation is 1.14\,cm and its success 0.86. $^\ast$Post hoc.}\label{tab:jprime}
\setlength{\tabcolsep}{3pt}\renewcommand{\arraystretch}{0.9}
\begin{tabular}{lrlrlrlr}
\toprule
& & \multicolumn{2}{l}{bounded independent memory} & \multicolumn{2}{l}{fswitch with memory and tracker} & \multicolumn{2}{l}{fswitch with memory}\\
episodes & pairs & estimate $[95\%]$ & seeds & estimate $[95\%]$ & seeds & estimate $[95\%]$ & seeds\\
\midrule
all 30 episodes (J$'$1, J$'$3, J$'$4) & 1{,}200 & $-0.184$ $[-0.244,-0.109]$ & 36 & $+0.056$ $[+0.001,+0.139]$ & 14 & $0.000$ $[-0.035,+0.041]$ & 21\\
first exposures & 160 & $-0.222$ $[-0.333,-0.122]$ & 30 & $+0.147$ $[+0.089,+0.207]$ & 7 & $-0.006$ $[-0.204,+0.126]$ & 12\\
\quad of a dynamics module (J$'$2) & 80 & $-0.308$ $[-0.529,-0.117]$ & 21 & $+0.210$ $[+0.121,+0.319]$ & 13 & $+0.203$ $[+0.078,+0.367]$ & 11\\
\quad of perception & 80 & $-0.135$ $[-0.268,-0.030]$ & 26 & $+0.085$ $[+0.011,+0.151]$ & 10 & $-0.214$ $[-0.744,+0.055]$ & 22\\
re-exposures & 200 & $-0.056$ $[-0.219,+0.190]$ & 28 & $+0.166$ $[+0.028,+0.402]$ & 12 & $+0.130$ $[-0.015,+0.366]$ & 18\\
staggered compositions & 160 & $-0.026$ $[-0.106,+0.090]$ & 30 & $+0.087$ $[-0.010,+0.226]$ & 14 & $-0.022$ $[-0.150,+0.146]$ & 25\\
one module returns & 120 & $-0.189$ $[-0.323,-0.016]$ & 33 & $+0.023$ $[-0.060,+0.115]$ & 19 & $-0.030$ $[-0.119,+0.071]$ & 21\\
clean after a change & 440 & $-0.317$ $[-0.387,-0.253]$ & 39 & $-0.031$ $[-0.059,-0.005]$ & 26 & $-0.021$ $[-0.060,+0.014]$ & 23\\
simultaneous new composition & 40 & $+0.169$ $[-0.432,+1.191]$ & 25 & $+0.462$ $[-0.024,+1.459]$ & 19 & $+0.185$ $[-0.311,+0.965]$ & 25\\
simultaneous repeat & 40 & $-0.368$ $[-0.532,-0.227]$ & 35 & $+0.172$ $[+0.112,+0.229]$ & 6 & $+0.018$ $[-0.094,+0.139]$ & 20\\
\midrule
first clean episode, before any change$^\ast$ & 40 & $+0.002$ $[-0.008,+0.013]$ & 17 & $-0.438$ $[-0.536,-0.349]$ & 40 & $-0.430$ $[-0.528,-0.337]$ & 40\\
onset deviation, all episodes & 1{,}200 & $-0.160$ $[-0.213,-0.104]$ & 37 & $+0.168$ $[+0.133,+0.212]$ & 0 & $+0.131$ $[+0.091,+0.182]$ & 2\\
success, all episodes & 1{,}200 & $+0.048$ $[+0.026,+0.069]$ & 25/29 & $-0.001$ $[-0.023,+0.021]$ & 15/30 & $+0.007$ $[-0.008,+0.022]$ & 17/27\\
mean deviation (success), all episodes & & 1.32 (0.81) & & 1.08 (0.86) & & 1.14 (0.85) &\\
\bottomrule
\end{tabular}
\end{table}

%% file: supp/w_table.tex
\begin{table}[ht]
\centering\scriptsize
\caption{Evaluation W, closed loop on S's stream, 150 test seeds (3700--3849). Top: the registered tests, first-named
minus second, deviation in cm over all 30 episodes (W6: first clean episode), with 95\% intervals from the two-way
bootstrap over seeds and (task, demonstration) clusters, the two-way $p$ (no Holm: the development rule left the
primary family empty, so every test is secondary), the seed-level sign-flip $p$ (100{,}000 flips), the number of seeds
whose mean difference is negative (of 150), and the minimum detectable difference with power 0.8 as planned (twice
the development dispersion, simulated) and at the test's dispersion ($2.80\times$ the two-way standard error). W1's
90\% interval is $[-0.021,+0.059]$, within the margin of $\pm0.10$\,cm: by its registered rule FCI-F and
the calibrated comparator are equivalent within 0.10\,cm. $^\ast$For W1, the equivalence margin at which its
registered outcome would have had probability 0.8 at a true difference of zero. Bottom: mean deviation over all episodes, on the first
clean episode and on first exposures, success, and the share of trials with a module committed off its base on clean
episodes after a change and, on changed episodes, with a module that the condition leaves at its base committed off
it (post hoc release measure of \cref{app:jprime}, pre-specified here).}\label{tab:w}
\setlength{\tabcolsep}{3pt}\renewcommand{\arraystretch}{0.9}
\begin{tabular}{llrlllrrr}
\toprule
& comparison & pairs & estimate $[95\%]$ & $p$ & sign-flip $p$ & seeds & \multicolumn{2}{l}{MDD planned, test}\\
\midrule
W1 & FCI-F $-$ fswitch, calibrated base & 4{,}500 & $+0.025$ $[-0.035,+0.067]$ & .278 & .107 & 56 & 0.14$^\ast$ & 0.07\\
W2 & lock, with commitment (FCI-F $-$ no lock) & 4{,}500 & $-0.050$ $[-0.099,-0.008]$ & .026 & $<$.001 & 115 & 0.11 & 0.07\\
W3 & lock, without (no commitment $-$ fswitch) & 4{,}500 & $-0.043$ $[-0.073,-0.017]$ & .005 & $<$.001 & 112 & 0.12 & 0.04\\
W4 & interaction (W2 $-$ W3) & 4{,}500 & $-0.007$ $[-0.060,+0.043]$ & .697 & .690 & 76 & 0.15 & 0.07\\
W5 & FCI-F $-$ detection with a return & 4{,}500 & $-0.138$ $[-0.310,-0.043]$ & $<$.001 & $<$.001 & 115 & 0.17 & 0.19\\
W6 & calibrated $-$ fswitch, first clean episode & 150 & $-0.347$ $[-0.439,-0.258]$ & $<$.001 & $<$.001 & 145 & 0.41 & 0.13\\
\bottomrule
\end{tabular}

\smallskip
\begin{tabular}{lrrrrrr}
\toprule
learner & deviation & first clean & first exposures & success & off base, clean after & unperturbed off base\\
\midrule
FCI-F & 1.121 & 0.45 & 1.30 & 0.854 & 0.064 & 0.038\\
no lock & 1.171 & 0.93 & 1.45 & 0.855 & 0.256 & 0.152\\
no commitment & 1.072 & 0.54 & 1.17 & 0.854 & 0.130 & 0.102\\
fswitch with memory and tracker & 1.115 & 0.90 & 1.23 & 0.857 & 0.325 & 0.223\\
\quad with calibrated base prior & 1.096 & 0.55 & 1.16 & 0.858 & 0.145 & 0.104\\
detection with a return & 1.258 & 0.51 & 1.38 & 0.840 & 0.299 & 0.519\\
\bottomrule
\end{tabular}
\end{table}

\begin{table}[ht]
\centering\scriptsize
\caption{Evaluation W, engine checks offline on J's stream (F's stream, 100 new seeds, 4300--4399; descriptive).
Top: error over the first 20 trials of every perturbed episode, relative to the RMS compensation, at the frozen
configuration (200 particles, new-context variance 1) and the difference of each other configuration from it, with
95\% intervals from a bootstrap over seeds; then the share of trials on clean episodes with an expressed actuator and
world setting of norm above 0.2. Bottom: what separates FCI-F from bounded independent memory (\emph{independent}): FCI-F with the
cross-module covariance of the context update set to zero after every update (\emph{no covariance}), and bounded
independent learners whose switch probabilities are set before each update by FCI's change-set prior given the other
modules' single-module evidence (\emph{shared prior}); error (all perturbed episodes, first exposures), wrong-module share at the episode end, and
false settings on clean episodes.}\label{tab:wc}
\setlength{\tabcolsep}{3pt}\renewcommand{\arraystretch}{0.9}
\begin{tabular}{lllrr}
\toprule
& \multicolumn{2}{l}{error (frozen: level; others: minus frozen)} & \multicolumn{2}{l}{false settings, clean}\\
configuration & FCI-F & fswitch with memory & FCI-F & fswitch\\
\midrule
frozen (200 particles, variance 1) & 0.3061 & 0.2745 & 0.106 & 0.226\\
50 particles & $+0.0015$ $[-0.0011,+0.0041]$ & $+0.0049$ $[+0.0021,+0.0078]$ & 0.115 & 0.224\\
100 particles & $+0.0004$ $[-0.0020,+0.0029]$ & $+0.0006$ $[-0.0016,+0.0027]$ & 0.108 & 0.223\\
400 particles & $-0.0010$ $[-0.0034,+0.0014]$ & $-0.0008$ $[-0.0027,+0.0011]$ & 0.114 & 0.222\\
new-context variance $\times0.25$ & $-0.0038$ $[-0.0064,-0.0011]$ & $-0.0008$ $[-0.0028,+0.0012]$ & 0.140 & 0.255\\
new-context variance $\times4$ & $+0.0067$ $[+0.0039,+0.0097]$ & $+0.0001$ $[-0.0021,+0.0024]$ & 0.094 & 0.200\\
\bottomrule
\end{tabular}

\smallskip
\setlength{\tabcolsep}{2.5pt}
\resizebox{\ifdim\width>\linewidth\linewidth\else\width\fi}{!}{\begin{tabular}{lllll}
\toprule
difference & error, all & error, first exposures & wrong-module share & false settings, clean\\
\midrule
FCI-F $-$ no covariance & $+0.0021$ $[+0.0002,+0.0039]$ & $+0.0068$ $[+0.0023,+0.0117]$ & $-0.0019$ $[-0.0047,+0.0006]$ & $+0.003$ $[-0.003,+0.008]$\\
shared prior $-$ independent & $-0.0001$ $[-0.0033,+0.0031]$ & $+0.0004$ $[-0.0031,+0.0036]$ & $+0.0004$ $[-0.0047,+0.0054]$ & $+0.004$ $[-0.012,+0.022]$\\
no covariance $-$ independent & $-0.0403$ $[-0.0464,-0.0344]$ & $-0.0471$ $[-0.0638,-0.0320]$ & $-0.0193$ $[-0.0248,-0.0143]$ & $-0.152$ $[-0.173,-0.132]$\\
FCI-F $-$ independent & $-0.0383$ $[-0.0443,-0.0324]$ & $-0.0403$ $[-0.0571,-0.0236]$ & $-0.0212$ $[-0.0271,-0.0157]$ & $-0.150$ $[-0.171,-0.131]$\\
\bottomrule
\end{tabular}}
\end{table}

%% file: supp/wholestream_table.tex
\begin{table*}[ht]
\centering\scriptsize
\caption{Whole-stream outcome of each deployment: success over all episodes (LIBERO, VLA) or accuracy over all batches
(classifier) of the evaluation's own stream, for no adaptation, the oracle setting where it was run, FCI-F (FCI for the
classifier, its primary variant) and every adaptive comparison of that evaluation, and FCI-F minus the best of them
(descriptive). The streams change the agent often by design (S's stream: 18 of 30 episodes), so these levels describe
these streams, not a deployment mix.}\label{tab:wholestream}
\setlength{\tabcolsep}{3pt}\renewcommand{\arraystretch}{1.0}
\resizebox{\ifdim\width>\linewidth\linewidth\else\width\fi}{!}{%
\begin{tabular}{lrrrr>{\raggedright\arraybackslash}p{0.38\linewidth}l}
\toprule
deployment & seeds & none & oracle & FCI-F & adaptive comparisons & minus best\\
\midrule
LIBERO-spatial, S's stream (W) & 150 & -- & -- & 0.854 & fswitch, calibrated 0.858, fswitch 0.857, detection with return 0.840 & $-0.004$ (fswitch, calibrated)\\
VLA, mixed stream (V) & 150 & 0.534 & 0.931 & 0.744 & RMA-style 0.773, matched global 0.740, detection 0.725, single-context 0.713, IMM 0.669 & $-0.029$ (RMA-style)\\
VLA, outside the module range (O) & 200 & 0.508 & -- & 0.740 & detection 0.778, matched global 0.773, RMA-style 0.743, single-context 0.740 & $-0.038$ (detection)\\
VLA, composition (C) & 200 & 0.446 & -- & 0.652 & detection 0.634, matched global 0.634, single-context 0.593, RMA-style 0.578 & $+0.019$ (detection)\\
CIFAR-10.1 classifier (I) & 40 & 0.752 & 0.796 & 0.793 & independent memory 0.794, FCI-F 0.790, detection 0.790, direct estimator 0.789, matched global, trackers 0.788, single-context 0.788, matched global 0.786, Adam 0.773 & $-0.002$ (independent memory)\\
\bottomrule
\end{tabular}}

\smallskip\parbox{\linewidth}{\scriptsize On S's stream without adaptation success is 0.526 and FCI-F's 0.860 (S, 80 other seeds). LIBERO-goal (P, 270 pairs), success of FCI-F minus single-context $+0.041$ $[-0.027,+0.105]$, minus detection with a reset $-0.030$ $[-0.079,+0.011]$; LIBERO-10 (G, 470 pairs), minus single-context $-0.049$ $[-0.134,+0.034]$, minus detection $+0.000$ $[-0.069,+0.065]$, minus the global posterior $+0.008$ $[-0.056,+0.067]$ (two-way 95\% intervals of the paired differences).}
\end{table*}

%% file: supp/image_table.tex
\begin{table}[tp]
\centering\scriptsize
\caption{Frozen image classifier on CIFAR-10.1 (evaluation I, \cref{app:image}; 40 test seeds). Top: accuracy difference in points, FCI minus comparison (positive favours FCI), seed bootstrap; Holm over I1, I3, I5 (bold: confirmed); $^\ast$unadjusted $p$. Changed blocks are scored over their first 10 batches. Bottom: mean accuracy by block class.}\label{tab:image}
\setlength{\tabcolsep}{3pt}
\begin{tabular}{lllll}
\toprule
test & comparison & estimate & 95\% interval & $p$\\
\midrule
I1 & matched global posterior, compositions & $\mathbf{+4.0}$ & $[+3.3,+4.8]$ & $<$.001\\
I3 & single-context, compositions & $\mathbf{+2.1}$ & $[+1.5,+2.7]$ & $<$.001\\
I5 & single-context, clean after a change & $\mathbf{+0.5}$ & $[+0.3,+0.6]$ & $<$.001\\
I2 & direct estimator, compositions (secondary) & $+1.0$ & $[+0.4,+1.7]$ & .001$^\ast$\\
I4 & detection + reset, re-exposures (secondary) & $+0.2$ & $[0.0,+0.5]$ & .101$^\ast$\\
-- & independent per-module memory, compositions & $-0.7$ & $[-1.2,-0.1]$ & .021$^\ast$\\
\bottomrule
\end{tabular}

\vspace{4pt}
\begin{tabular}{lccccc}
\toprule
learner & clean after & first & re-exposure & composition & all\\
\midrule
no adaptation & 0.780 & 0.733 & 0.741 & 0.685 & 0.752\\
oracle setting & 0.780 & 0.809 & 0.814 & 0.835 & 0.796\\
FCI & 0.778 & 0.780 & 0.793 & 0.810 & 0.793\\
FCI-F & 0.774 & 0.787 & 0.793 & 0.805 & 0.790\\
matched global, trust region & 0.778 & 0.767 & 0.788 & 0.769 & 0.786\\
matched global, trackers & 0.773 & 0.777 & 0.789 & 0.797 & 0.788\\
independent per-module memory & 0.780 & 0.781 & 0.797 & 0.817 & 0.794\\
detection + reset & 0.775 & 0.786 & 0.790 & 0.798 & 0.790\\
single-context & 0.773 & 0.781 & 0.784 & 0.789 & 0.788\\
Adam & 0.765 & 0.749 & 0.731 & 0.752 & 0.773\\
direct estimator & 0.774 & 0.790 & 0.791 & 0.800 & 0.789\\
\bottomrule
\end{tabular}
\end{table}

%% file: supp/S_figrobot.tex
\begin{figure*}[ht]
\centering
\includegraphics[width=\linewidth]{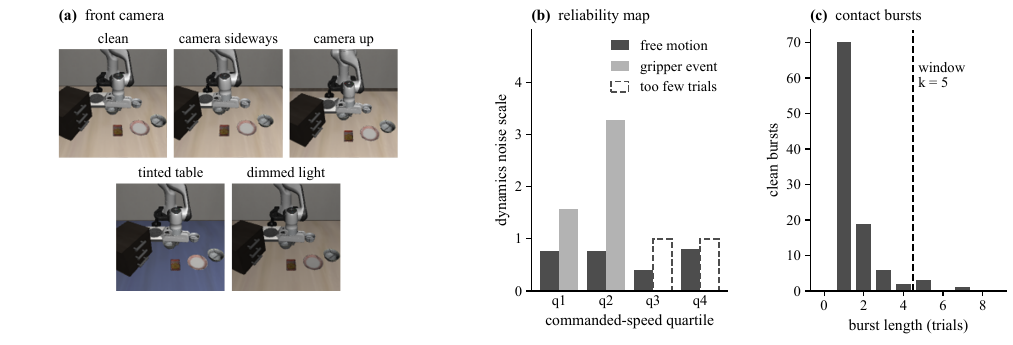}
\caption{On LIBERO the agent sets its noise model and its persistence window from its own clean calibration episodes. (a) The front camera: clean, displaced 5\,cm sideways or up (perception), and the two nuisances, a re-tinted table and dimmed light. (b) The dynamics reliability map the agent measures on its own clean calibration episodes (offline calibration, $k=5$): noise scale per commanded-speed quartile, in free motion and within ten steps of a gripper event (two sparsely sampled contact bins keep the default). (c) Lengths of clean error bursts; the persistence window is one trial longer than 95\% of them.}\label{fig:robot}
\end{figure*}
\begin{figure*}[ht]
\centering
\includegraphics[width=\linewidth]{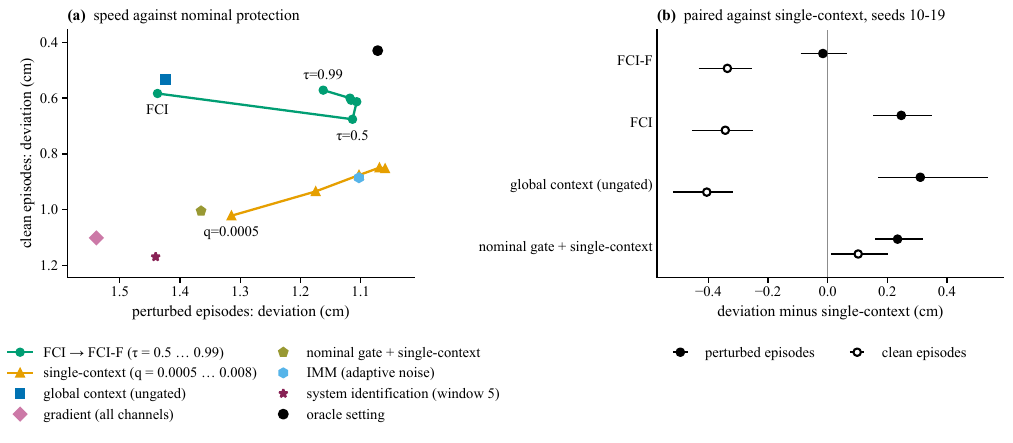}
\caption{In closed loop on LIBERO-spatial, FCI preserves nominal behaviour and adapts more slowly than the always-on learners; the gated fast layer brings FCI-F to the speed of always-on learners, and raising its activation threshold $\tau$ restores the protection. (a) Mean deviation on perturbed against clean episodes (seeds 0--9; axes inverted, so that up and right is better); the always-on Kalman learner over its process noise $q$, an IMM learner and windowed system identification deviate more than FCI-F on clean episodes (windowed least squares: 0.41\,cm more over all episodes, LIBERO-goal 1.41\,cm). (b) FCI-F deviates 0.34\,cm $[0.26,0.43]$ less than the single-context learner on clean episodes (open circles) and differs by $-0.02$\,cm $[-0.09,+0.07]$ on perturbed ones (filled): paired differences against the single-context learner at its default process noise over seeds 10--19, after $\tau$ was chosen on seeds 0--9, with 95\% intervals from the two-way bootstrap over seeds and (task, demonstration) clusters. In both panels the global learner is ungated and switches at a third of FCI's prior change rate.}\label{fig:frontier}\label{fig:paired}
\end{figure*}

%% file: supp/S_probes.tex
\section{Development probes and feasibility screens outside embodied agents}\label{app:probes}
Outside embodied agents, we ran three development probes, two planned evaluations reported up to their feasibility stage and feasibility screens of two further pretrained networks; the image probe led to the pre-registered evaluation I (\cref{sec:image,app:image}). The probes are exploratory and use development seeds and pools only; they support the scope statement of \cref{sec:discussion} and no other claim of the paper. The second and third probes ran under a stop rule written before their data. The agent's own measurements on clean data had to keep at least half of each module's coordinates as observable directions (\cref{sec:safeguards}) and give a self-model error of at most 30\% at one trust-region step, and settings fitted separately for two changes had to compose within 10\% of a joint fit. On development streams, an adaptive learner had to improve on the unadapted system, and FCI-F's error on clean segments had to stay within a fixed margin of the unadapted system's. A limited number of redesigns was allowed, each written down before it was run. Code and logs are in the release (\texttt{process/}, \texttt{forecast/}, \texttt{dnn/}, \texttt{softsensor/}, \texttt{clip/}, \texttt{llm/}, \texttt{depth/}).

\paragraph{Chemical process (Tennessee Eastman).} A closed loop under a multiloop controller with 22 continuous measurements and three modules (sensor offsets, valve offsets and cooling valves, with self-calibrated signatures), on streams of single faults, re-exposures and two compositions (four seeds). One unit of any fault gave 10 to 70 noise standard deviations per trial, with near-Gaussian residuals. Deviation of the controlled variables relative to clean operation was 1.30 without adaptation, 0.80 with the oracle setting and 0.90 for FCI-F, the matched global posterior and the single-context learner alike. Under the benchmark's random disturbances, which lie outside every adapter family, it was 1.04 without adaptation and 2.30--2.33 for the three learners, which expressed settings under the disturbances and carried them into the following clean episode. This probe had one design.

\paragraph{Online forecasting (ETT).} A two-layer perceptron forecasts the next 24 hours of the seven variables of ETTh1 from the last 96 (trained on months 1--12 and frozen). There are four modules, three load-sensor groups and the oil-temperature sensor, with calibration faults injected on the recorded data and the forecast residuals as channels. Offset faults were absorbed: the summed Jacobian of the forecast with respect to an input offset was 0.83--1.02 at one step ahead (1 means the offset is carried into the forecast). Gain faults left 43--82\% of their size in the six-step residuals of the load groups. This design passed the three checks (one of two observable directions per load group, self-model error 14.6\%), but on development streams every adaptive learner had a larger error in forecasting the true values than the frozen forecaster, also on clean blocks: FCI-F 0.51, matched global posterior 0.55 and single-context learner 0.48, against 0.35 frozen and 0.31 with the oracle setting. Two effects acted together. A slow drift of the oil-temperature residuals within the months was explained as a gain of the module with the weakest observable direction, and a fault's signature changed as the forecaster's history filled with faulted values. With calibration applied when each measurement arrives, the forecaster reads the agent's own corrected history, so an error of the setting is written into the history and then predicted; the error of FCI-F rose to 0.60 (frozen 0.35).

\paragraph{Sensor network (Intel Berkeley laboratory).} This evaluation was planned with a feasibility stage under a stop rule, both written before its data. Sixteen motes in four spatial groups record temperature and humidity (15-minute bins), and a frozen perceptron predicts each group's readings from the other groups' readings at the current and the previous bin and the time of day (trained on days 0--8), so that no predictor reads its own group and raw readings are never overwritten. The modules are the groups, each with an offset and a gain correction per mote and variable (16 coordinates), the channels are the cross-prediction residuals, and the changes are calibration faults. The coverage threshold for selecting motes was lowered from 90\% to 80\% before any model was trained, because the registered threshold left no group. The signal of a median fault was 24--44 noise standard deviations per trial and the self-model error 20\%, but the whitened channels had a lag-one autocorrelation of 0.81, and two checks gave values outside their requirements. The observable-direction rule kept 4--7 of 16 directions per module, carrying 29--60\% of the fault family (required: 80\%), although the discarded directions had whitened eigenvalues of 14--417 per trial. Under a constant fault, the setting estimated from each half of a block (three hours each) changed by 110--123\% between the halves (required: at most 20\%), and on clean development days the half-block estimate had a norm of 1.41, against 1.52 for a median fault: the relations between the groups changed from day to day, and a ridge-linear cross-predictor drifted by as much. All numbers for this domain are from development days.

\paragraph{Image classification (CIFAR-10).} A frozen convolutional classifier (clean accuracy 0.883) has an input adapter (colour gain and bias) and an output adapter (logit bias). It runs on an online stream of contrast changes, class-prior shifts, their combination, re-exposures and out-of-family noise and blur, with the labels of a batch revealed after its prediction. Settings fitted separately composed (accuracy 0.926 against 0.921 for a joint fit). With the label score as the only channel, the input module kept one of six observable directions, the self-model error was 74\%, and FCI matched the global posterior (0.803 against 0.805). With channels of its own for the input module, the error of the agent's prediction of its input statistics, the self-model error was 12--13\% and the checks passed. The observable-direction rule, whose threshold is relative to a module's largest eigenvalue, kept the brightness direction measured by the batch mean (with per-colour coordinates, one of six) and discarded contrast, in which the shift lies and which was well observed (whitened eigenvalue 493--550 per trial against 2\,688--3\,147). With the input module inactive, FCI-F's accuracy was 0.794--0.795 against the matched global posterior's 0.799 over all segments, and its clean accuracy was 1.5--1.8 points below the frozen network's (margin: one point). Evaluation I starts from this system with changes fixed before its data: the input adapter has one contrast and one brightness coordinate, its channels are class-conditioned image statistics, and the observable-direction rule is applied per component, as the LIBERO agent applies it to structured adapters.

\paragraph{Zero-shot image classification (CLIP).} This evaluation was planned with a feasibility stage under a stop rule, both written before its data. A frozen CLIP ViT-B/16~\citep{radford2021clip} classifies ten of the 20 CIFAR-100 superclasses~\citep{krizhevsky2009cifar} from text prototypes (clean accuracy 0.848), with the labels of a batch of 32 revealed after its prediction. Three modules correspond to covariate, subpopulation and label shift: an offset of the image embedding along six directions, an offset of each class prototype along its four subclass deviations (40 coordinates), and a logit bias (9 coordinates). The channels are class-conditioned embedding statistics and the label scores, and the subpopulation and output modules act only through the label scores. These two modules were separable: the whitened per-trial distance of a median subpopulation change from the output module's signature subspace was 4.0, and that of a label shift from the subpopulation subspace 4.5; a subpopulation change left 3\% of a covariate change's signal in the embedding statistics. Under the relative observable-direction rule, the kept directions carried 45\%, 27\% and 49\% of the three change families (required: 80\%). The one redesign that the stage allowed replaced it by an absolute threshold of one noise standard deviation per trial for a change of the prior's size. The input and output modules were then fully covered, but with about three images per class in a batch the rule kept 18 of the 40 prototype directions, which carried 32\% of the subpopulation changes and retained 58\% of the oracle setting's accuracy gain. With that redesign, the stationarity check was changed to a test against the empirical variance of the half-block differences (passed), and composition was reported without a threshold: settings fitted separately had 1.03--1.39 times the error of a joint fit. Batches of 128, computed afterwards on development data, gave a coverage of 40\% (71\% of the gain): the information per trial in the prototype directions grew 1.5--2.3 times and not fourfold, because the self-measured inflation of the noise model grew with the batch (1.6 at 32, 3.8 at 128), that is, a part of the clean-data error does not average out within a batch. All numbers for this domain are from development data and characterise the setting itself.

\paragraph{Feasibility screens of a language model and a depth network.} Before planning a further evaluation, we computed the same checks on development data for two more pretrained networks, with two added criteria written beforehand: each module's oracle setting had to gain at least three points on its own change family, and the other module alone had to recover at most 75\% of that gain. \emph{Language model.} A frozen Qwen3-1.7B~\citep{yang2025qwen3} classifies voice-assistant requests of MASSIVE~\citep{fitzgerald2023massive} into ten scenarios from a prompt, using the next-token logits of the scenario names (6\,003 training utterances, parallel across languages; accuracy 0.78). An input module offsets the last hidden state along six directions before the final normalisation, and an output module biases the logits; the channels are class-conditioned hidden-state statistics and the label scores. The input changes were the same request in one of six other languages (accuracy 0.62--0.69) or one of six character-level corruptions of the English text (0.41--0.77). All checks of the stage passed for both families (coverage at least 0.82, self-model error at most 16\%). The input module's oracle setting gained 7.8 points on a language change and 4.7 on a corruption; the logit bias alone gained 10.6 and 6.4, and both modules together 10.2 and 6.8. Settings fitted separately for an input change and a label shift, combined, had a larger error than no adaptation in three of six draws. \emph{Depth network.} A frozen Depth Anything V2 (metric, indoor, small)~\citep{yang2024depthanything} predicts depth on the 795 training images of NYU Depth v2~\citep{silberman2012nyu}. A photometric module inverts a change of the camera pipeline (exposure, gamma, white balance) before the network, and an output module applies a log-scale and a shift to the depth map. After a one-time output calibration, the share of pixels within a factor 1.25 of the true depth ($\delta_1$) was 0.777. Six photometric changes lowered it by at most 1.1 points (0.766--0.777), and their exact inverses gave 0.775--0.776. A narrower field of view (centre crops by 1.2, 1.4 and 1.6) lowered $\delta_1$ to 0.60, 0.32 and 0.16; the output module's oracle setting restored 0.77, 0.77 and 0.76, and the photometric module alone reached 0.60, 0.34 and 0.19.

\paragraph{Reading.} In the chemical process every channel identified every module at high signal-to-noise, the regime in which the theory expects no advantage of attribution (\cref{cor:design}) and in which evaluation L found FCI-F equivalent to the matched global posterior (benign corner, \cref{app:linear}). In the forecaster, a module's signature depended on the system's own use of recent history, so the signature drifted over the duration of a change, outside the linear-Gaussian observation model with a fixed signature; the static checks hold the history fixed and passed for this design. In the sensor network, the background relations between the modules varied as much as the changes to be detected, as a stationarity check added after the forecaster showed. In the classifier, the relative threshold of the observable-direction safeguard discarded a direction that was well observed in absolute terms; applied per component, the rule keeps it (\cref{app:image}). Around CLIP, the changes of one module lay largely in directions that a batch observes below its noise level, with batches of 32 and of 128 alike. In the two screened networks one module carried the correction. The language model's modules were separable in the channels, but an input-side change acted on the predictions as a class bias does, so the output module reproduced the input module's correction; the depth network was nearly invariant to the photometric changes. In these three single-pass predictors a change was thus weakly observed, interchangeable with an output correction at the feedback available, or absorbed by the network. In the embodied agents the modules are separate physical parts, and a perception, an actuator and a world change produce errors that depend differently on the state.

%% file: supp/S_release.tex
\section{Release around the VLA: a descriptive analysis}\label{app:release}
This post hoc analysis follows the pre-registered evaluations and uses the test rows of V and development seeds (900--905, demonstrations 40--44). Code and logs are in the release (\texttt{vla/RELEASE\_DIAG.md}, \texttt{vla/PROBE\_PLAN.md}).

\paragraph{Where the cost lies (test rows of V).} On the six clean episodes after a change in each stream, success is 0.80 for FCI-F, 0.83 for the matched global posterior, 0.87 for the RMA-style module, 0.73 for the single-context learner, 0.74 for detection and 0.98 without adaptation. We call the perception setting held when it exceeds 0.5 units (0.05\,rad) on at least half of an episode's trials. FCI-F holds it in 45\% of these episodes (success 0.82); in a further 39\% the perception setting is not held but an actuator or world setting of the previous episode is expressed at the start (0.73), and in 16\% neither applies (0.91). The single-context learner and detection hold the perception setting in 66--67\% of these episodes, the matched global posterior in 22\% and the RMA-style module in none. With the success of no adaptation on these episodes and everything else unchanged, FCI-F's overall success would be 0.79 instead of 0.74.

\paragraph{Why the perception setting is held (development seeds).} Runs of FCI-F and the matched global posterior on the development streams, with every trial's raw channels saved, are reproduced exactly in every expressed setting by an offline replay. On clean trials after a change with a perception setting above 0.5 units (436 trials of FCI-F), the posterior mass on the perception base is below 0.01 in 88\% of them (median 0.000); the committed camera context keeps a mass of at least 0.8 in 57\% of them, and the mass is split while the gate holds in 31\%. The clean data do not favour the base: on clean trials with no correction applied the raw perception channel has median 0.58\,cm (calibration episodes 0.60\,cm) and 1--3\% of the trials exceed the 99th percentile of the calibration episodes, whereas with a correction applied the median is 4.8--5.9\,cm and 79--80\% exceed it, as do 97\% of the trials with a held setting (matched global posterior 99\%).

\paragraph{The mechanism.} The agent corrects a turned camera by a projective warp of the image and measures the perception channel on the warped image (\cref{app:vla}). On clean development frames, a pan correction of 0.001\,rad (a mean pixel change of 0.9 in 255) moves the keypoint by 1.7\,cm, against 0.04\,cm predicted by the signature; 0.01\,rad moves it by 2.6\,cm (predicted 0.39\,cm) and 0.03\,rad by 3.7\,cm (1.16\,cm). An identity warp, and a correction of exactly zero, leave it unchanged. The zero points of the channel were measured on unwarped clean images, whereas the signature was fitted on images that were always warped. Any expressed correction therefore makes a clean scene look turned, and a setting that is expressed keeps the warp, and with it the evidence against the base, in place. The RMA-style module was trained on warped inputs with partly compensated adapters.

\paragraph{What would remove it.} Measuring the channel on the received, unwarped image removes the jump (clean residual 0.98\,cm) but exposes the gain error of the signature: real camera turns of $+0.1$, $+0.2$, $+0.3$ and $-0.3$\,rad are read as 2.1, 3.7, 5.2 and $-3.6$ units of pan (correct: 1, 2, 3 and $-3$), so the setting would settle up to twice too large. Removing the effect therefore involves the perception path as a whole (how the correction is applied, the signature and the calibration), with the learned module retrained on the new channel. With a short scripted movement before each task, meant to let the learners identify the context before the policy acts, FCI-F's success on the development seeds is 0.799 and 0.785 with four and eight probe trials, against 0.785 without; stored contexts were expressed within one or two probe trials, and new ones only after the persistence window.

%% file: supp/S_related.tex
\section{Further related work}\label{app:morerelated}
This section complements \cref{sec:related} with work related to FCI less directly.

\paragraph{Motor learning.} Visuomotor learning itself decomposes into context-gated modules~\citep{ghahramani1997modular}. Latent-cause inference accounts for context-dependent extinction and recovery in conditioning~\citep{gershman2010}, and motor memories form and switch when that lowers precision-weighted prediction errors~\citep{oh2019}. Within one context, inference over disturbances at several timescales accounts for savings and spontaneous recovery~\citep{kording2007}, and a memory of errors that sets error sensitivity accounts for savings~\citep{herzfeld2014}.

\paragraph{Fault diagnosis and switching models.} Surveys of fault detection, isolation and reconfiguration~\citep{hwang2010fdi} cover residual generation and testing, and Bayesian online changepoint detection~\citep{adams2007bocpd} detects changes of the whole system; Rao--Blackwellised particle filters over discrete fault modes were also applied to mobile robots~\citep{defreitas2004}. Infinite factorial hidden Markov models let the number of chains grow~\citep{vangael2009ifhmm}, and switching state-space models~\citep{ghahramani2000sss,linderman2017rslds} learn the regimes of one process, inferring them over the whole sequence (\cref{tab:related}).

\paragraph{Continual learning.} Continual learners penalise changes to important weights~\citep{kirkpatrick2017ewc}, reserve parameters per task~\citep{mallya2018packnet} or replay data~\citep{parisi2019review}, and task-free variants decide when to consolidate~\citep{aljundi2019taskfree}. Self-composing policies grow a continual-learning agent by modules that reuse their predecessors~\citep{malagon2024componet}, and pretrained vision-language-action policies resist forgetting when they learn new tasks with replay~\citep{liu2026vla}; FCI composes stored contexts of fixed modules at deployment and keeps the policy frozen.

\paragraph{Context and change inference.} Factored representations of nonstationarity model changes in dynamics and reward by latent change factors~\citep{feng2022fansrl}, and local module composition lets each module score its own relevance so that modules are composed without task identities~\citep{ostapenko2021lmc}. Causal discovery under sparse mechanism shift localises change to a few mechanisms~\citep{perry2022}, and shared hypernetworks infer one continuous context for the whole learner~\citep{benad2026}. Passive data cannot always separate policy from world-model errors~\citep{zhu2026dualfrontier}, and the component that dominates a world model's prediction error need not be the one worth repairing~\citep{min2026}.

\paragraph{Test-time adaptation.} Black-box shift estimation estimates new class priors and corrects by re-weighting the training loss~\citep{lipton2018bbse}, test-time label-shift adaptation can be combined with covariate-shift adaptation~\citep{park2023lsa}, and FSNet stores adaptation coefficients per layer of a time-series forecaster and retrieves them when a pattern recurs~\citep{pham2023fsnet}.

%% file: main.bbl
\begin{thebibliography}{68}
\providecommand{\natexlab}[1]{#1}
\providecommand{\url}[1]{#1}
\csname url@samestyle\endcsname
\providecommand{\newblock}{\relax}
\providecommand{\bibinfo}[2]{#2}
\providecommand{\BIBentrySTDinterwordspacing}{\spaceskip=0pt\relax}
\providecommand{\BIBentryALTinterwordstretchfactor}{4}
\providecommand{\BIBentryALTinterwordspacing}{\spaceskip=\fontdimen2\font plus
\BIBentryALTinterwordstretchfactor\fontdimen3\font minus
  \fontdimen4\font\relax}
\providecommand{\BIBforeignlanguage}[2]{{%
\expandafter\ifx\csname l@#1\endcsname\relax
\typeout{** WARNING: IEEEtranN.bst: No hyphenation pattern has been}%
\typeout{** loaded for the language `#1'. Using the pattern for}%
\typeout{** the default language instead.}%
\else
\language=\csname l@#1\endcsname
\fi
#2}}
\providecommand{\BIBdecl}{\relax}
\BIBdecl

\bibitem[Krakauer et~al.(1999)Krakauer, Ghilardi, and Ghez]{krakauer1999}
J.~W. Krakauer, M.~F. Ghilardi, and C.~Ghez, ``Independent learning of internal
  models for kinematic and dynamic control of reaching,'' \emph{Nature
  Neurosci.}, vol.~2, no.~11, pp. 1026--1031, 1999.

\bibitem[Flanagan et~al.(1999)Flanagan, Nakano, Imamizu, Osu, Yoshioka, and
  Kawato]{flanagan1999}
J.~R. Flanagan, E.~Nakano, H.~Imamizu, R.~Osu, T.~Yoshioka, and M.~Kawato,
  ``Composition and decomposition of internal models in motor learning under
  altered kinematic and dynamic environments,'' \emph{J. Neurosci.}, vol.~19,
  no.~20, p. RC34, 1999.

\bibitem[Berniker and K{\"o}rding(2008)]{berniker2008}
M.~Berniker and K.~K{\"o}rding, ``Estimating the sources of motor errors for
  adaptation and generalization,'' \emph{Nature Neurosci.}, vol.~11, no.~12,
  pp. 1454--1461, 2008.

\bibitem[Haith et~al.(2008)Haith, Jackson, Miall, and Vijayakumar]{haith2008}
A.~Haith, C.~Jackson, C.~Miall, and S.~Vijayakumar, ``Unifying the sensory and
  motor components of sensorimotor adaptation,'' in \emph{Proc. Adv. Neural
  Inf. Process. Syst. 21}, 2008.

\bibitem[Heald et~al.(2021)Heald, Lengyel, and Wolpert]{heald2021coin}
J.~B. Heald, M.~Lengyel, and D.~M. Wolpert, ``Contextual inference underlies
  the learning of sensorimotor repertoires,'' \emph{Nature}, vol. 600, pp.
  489--493, 2021.

\bibitem[Heald et~al.(2023)Heald, Lengyel, and Wolpert]{heald2023tics}
------, ``Contextual inference in learning and memory,'' \emph{Trends Cogn.
  Sci.}, vol.~27, no.~1, pp. 43--64, 2023.

\bibitem[Mathis(2026)]{mathis2026}
M.~W. Mathis, ``Leveraging insights from neuroscience to build adaptive
  artificial intelligence,'' \emph{Nature Neurosci.}, vol.~29, pp. 13--24,
  2026.

\bibitem[Narendra and Balakrishnan(1997)]{narendra1997mmac}
K.~S. Narendra and J.~Balakrishnan, ``Adaptive control using multiple models,''
  \emph{IEEE Trans. Autom. Control}, vol.~42, no.~2, pp. 171--187, 1997.

\bibitem[Blom and Bar-Shalom(1988)]{blom1988imm}
H.~A.~P. Blom and Y.~Bar-Shalom, ``The interacting multiple model algorithm for
  systems with {Markovian} switching coefficients,'' \emph{IEEE Trans. Autom.
  Control}, vol.~33, no.~8, pp. 780--783, 1988.

\bibitem[Kumar et~al.(2021)Kumar, Fu, Pathak, and Malik]{kumar2021rma}
A.~Kumar, Z.~Fu, D.~Pathak, and J.~Malik, ``{RMA}: Rapid motor adaptation for
  legged robots,'' in \emph{Proc. Robot.: Sci. Syst. (RSS)}, 2021.

\bibitem[Fox et~al.(2011)Fox, Sudderth, Jordan, and Willsky]{fox2011sticky}
E.~B. Fox, E.~B. Sudderth, M.~I. Jordan, and A.~S. Willsky, ``A sticky
  {HDP-HMM} with application to speaker diarization,'' \emph{Ann. Appl.
  Statist.}, vol.~5, no.~2A, pp. 1020--1056, 2011.

\bibitem[Wolpert and Kawato(1998)]{wolpert1998mpfim}
D.~M. Wolpert and M.~Kawato, ``Multiple paired forward and inverse models for
  motor control,'' \emph{Neural Netw.}, vol.~11, no. 7--8, pp. 1317--1329,
  1998.

\bibitem[Haruno et~al.(2001)Haruno, Wolpert, and Kawato]{haruno2001mosaic}
M.~Haruno, D.~M. Wolpert, and M.~Kawato, ``{MOSAIC} model for sensorimotor
  learning and control,'' \emph{Neural Comput.}, vol.~13, no.~10, pp.
  2201--2220, 2001.

\bibitem[Naik et~al.(2026)Naik, Shivkumar, Vel{\'a}zquez-Vargas, Ingram,
  Lengyel, and Wolpert]{naik2026}
A.~S. Naik, S.~Shivkumar, C.~A. Vel{\'a}zquez-Vargas, J.~N. Ingram, M.~Lengyel,
  and D.~M. Wolpert, ``Implicit vs. explicit choice promotes the combination
  vs. selection of sensorimotor memories under contextual uncertainty,''
  \emph{bioRxiv}, 2026.

\bibitem[Wang and Ivry(2025)]{wang2025ivry}
T.~Wang and R.~B. Ivry, ``Contextual effects during sensorimotor adaptation are
  an emergent property of population coding in a cerebellar-inspired model,''
  \emph{Sci. Adv.}, vol.~11, no.~44, p. eadr4540, 2025.

\bibitem[Smith et~al.(2006)Smith, Ghazizadeh, and Shadmehr]{smith2006}
M.~A. Smith, A.~Ghazizadeh, and R.~Shadmehr, ``Interacting adaptive processes
  with different timescales underlie short-term motor learning,'' \emph{PLoS
  Biol.}, vol.~4, no.~6, p. e179, 2006.

\bibitem[de~Freitas(2002)]{defreitas2002}
N.~de~Freitas, ``{Rao-Blackwellised} particle filtering for fault diagnosis,''
  in \emph{Proc. IEEE Aerosp. Conf.}, vol.~4, 2002, pp. 1767--1772.

\bibitem[Chen and Liu(2000)]{chen2000mkf}
R.~Chen and J.~S. Liu, ``Mixture {Kalman} filters,'' \emph{J. Roy. Statist.
  Soc. B}, vol.~62, no.~3, pp. 493--508, 2000.

\bibitem[Gertler(1998)]{gertler1998}
J.~Gertler, \emph{Fault Detection and Diagnosis in Engineering Systems}.\hskip
  1em plus 0.5em minus 0.4em\relax Marcel Dekker, 1998.

\bibitem[Willsky and Jones(1976)]{willsky1976glr}
A.~S. Willsky and H.~L. Jones, ``A generalized likelihood ratio approach to the
  detection and estimation of jumps in linear systems,'' \emph{IEEE Trans.
  Autom. Control}, vol.~21, no.~1, pp. 108--112, 1976.

\bibitem[French et~al.(2026)French, Kosierb, Wu, McCafferty-Leroux, and
  Gadsden]{french2026review}
T.~French, P.~Kosierb, Y.~Wu, A.~McCafferty-Leroux, and S.~A. Gadsden, ``Fault
  detection for serial robotic manipulators: A review,'' \emph{Robot. Auton.
  Syst.}, vol. 205, p. 105611, 2026.

\bibitem[Chen et~al.(2024)Chen, Luo, Huang, Jiang, and
  Kaynak]{chen2024fdtransfer}
H.~Chen, H.~Luo, B.~Huang, B.~Jiang, and O.~Kaynak, ``Transfer
  learning-motivated intelligent fault diagnosis designs: A survey, insights,
  and perspectives,'' \emph{IEEE Trans. Neural Netw. Learn. Syst.}, vol.~35,
  no.~3, pp. 2969--2983, 2024.

\bibitem[Ghahramani and Jordan(1997)]{ghahramani1997fhmm}
Z.~Ghahramani and M.~I. Jordan, ``Factorial hidden {Markov} models,''
  \emph{Mach. Learn.}, vol.~29, no. 2--3, pp. 245--273, 1997.

\bibitem[Quinn et~al.(2009)Quinn, Williams, and McIntosh]{quinn2009fslds}
J.~A. Quinn, C.~K.~I. Williams, and N.~McIntosh, ``Factorial switching linear
  dynamical systems applied to physiological condition monitoring,'' \emph{IEEE
  Trans. Pattern Anal. Mach. Intell.}, vol.~31, no.~9, pp. 1537--1551, 2009.

\bibitem[Wang et~al.(2024)Wang, Zhang, Su, and Zhu]{wang2024clsurvey}
L.~Wang, X.~Zhang, H.~Su, and J.~Zhu, ``A comprehensive survey of continual
  learning: Theory, method and application,'' \emph{IEEE Trans. Pattern Anal.
  Mach. Intell.}, vol.~46, no.~8, pp. 5362--5383, 2024.

\bibitem[Lee et~al.(2020)Lee, Ha, Zhang, and Kim]{lee2020cndpm}
S.~Lee, J.~Ha, D.~Zhang, and G.~Kim, ``A neural {Dirichlet} process mixture
  model for task-free continual learning,'' in \emph{Proc. Int. Conf. Learn.
  Represent. (ICLR)}, 2020.

\bibitem[Zhu et~al.(2025)Zhu, Yi, and Zhang]{zhu2025clutab}
X.~Zhu, J.~Yi, and L.~Zhang, ``Continual learning with unknown task boundary,''
  \emph{IEEE Trans. Neural Netw. Learn. Syst.}, vol.~36, no.~5, pp. 8140--8152,
  2025.

\bibitem[Ye and Bors(2025)]{ye2025growing}
F.~Ye and A.~G. Bors, ``Training a dynamic growing mixture model for lifelong
  learning,'' \emph{IEEE Trans. Neural Netw. Learn. Syst.}, vol.~36, no.~9, pp.
  15\,836--15\,850, 2025.

\bibitem[Wang et~al.(2022{\natexlab{a}})Wang, Zhang, Lee, Zhang, Sun, Ren,
  et~al.]{wang2022l2p}
Z.~Wang \emph{et~al.}, ``Learning to prompt for continual learning,'' in
  \emph{Proc. IEEE/CVF Conf. Comput. Vis. Pattern Recognit. (CVPR)}, 2022, pp.
  139--149.

\bibitem[Pfeiffer et~al.(2021)Pfeiffer, Kamath, R{\"u}ckl{\'e}, Cho, and
  Gurevych]{pfeiffer2021adapterfusion}
J.~Pfeiffer, A.~Kamath, A.~R{\"u}ckl{\'e}, K.~Cho, and I.~Gurevych,
  ``{AdapterFusion}: Non-destructive task composition for transfer learning,''
  in \emph{Proc. 16th Conf. Eur. Chapter Assoc. Comput. Linguistics (EACL)},
  2021, pp. 487--503.

\bibitem[Huang et~al.(2024)Huang, Liu, Lin, Pang, Du, and
  Lin]{huang2024lorahub}
C.~Huang, Q.~Liu, B.~Y. Lin, T.~Pang, C.~Du, and M.~Lin, ``{LoraHub}: Efficient
  cross-task generalization via dynamic {LoRA} composition,'' in \emph{Proc.
  1st Conf. Lang. Model. (COLM)}, 2024.

\bibitem[Huang et~al.(2022)Huang, Feng, Lu, Magliacane, and
  Zhang]{huang2022adarl}
B.~Huang, F.~Feng, C.~Lu, S.~Magliacane, and K.~Zhang, ``{AdaRL}: What, where,
  and how to adapt in transfer reinforcement learning,'' in \emph{Proc. Int.
  Conf. Learn. Represent. (ICLR)}, 2022.

\bibitem[Kim et~al.(2025)Kim, Kang, Kim, and Hong]{kim2025dmcm}
S.~Kim, J.-G. Kang, T.~Kim, and S.~Hong, ``Disentangled multi-context
  meta-learning: Unlocking robust and generalized task learning,'' in
  \emph{Proc. Conf. Robot Learn. (CoRL)}, 2025.

\bibitem[Hang and Cai(2026)]{hang2026csa}
J.~Hang and Z.~Cai, ``Compositional shift algebra: Extrapolating mixed robot
  shifts without mixed finetuning,'' \emph{arXiv:2609.13651}, 2026.

\bibitem[Nagabandi et~al.(2019)Nagabandi, Finn, and Levine]{nagabandi2019mole}
A.~Nagabandi, C.~Finn, and S.~Levine, ``Deep online learning via meta-learning:
  Continual adaptation for model-based {RL},'' in \emph{Proc. Int. Conf. Learn.
  Represent. (ICLR)}, 2019.

\bibitem[Zhang et~al.(2024)Zhang, Lin, Wang, Ye, Fu, Yang, Wang, Liang, Yuan,
  and Li]{zhang2024dacorl}
T.~Zhang \emph{et~al.}, ``Dynamics-adaptive continual reinforcement learning
  via progressive contextualization,'' \emph{IEEE Trans. Neural Netw. Learn.
  Syst.}, vol.~35, no.~10, pp. 14\,588--14\,602, 2024.

\bibitem[Bing et~al.(2024)Bing, Knak, Cheng, Morin, Huang, and
  Knoll]{bing2024tigr}
Z.~Bing, L.~Knak, L.~Cheng, F.~O. Morin, K.~Huang, and A.~Knoll,
  ``Meta-reinforcement learning in nonstationary and nonparametric
  environments,'' \emph{IEEE Trans. Neural Netw. Learn. Syst.}, vol.~35,
  no.~10, pp. 13\,604--13\,618, 2024.

\bibitem[Liu et~al.(2024)Liu, Wang, Chen, and Dong]{liu2024bpr}
J.~Liu, Z.~Wang, C.~Chen, and D.~Dong, ``Efficient {Bayesian} policy reuse with
  a scalable observation model in deep reinforcement learning,'' \emph{IEEE
  Trans. Neural Netw. Learn. Syst.}, vol.~35, no.~10, pp. 14\,797--14\,809,
  2024.

\bibitem[Ramji et~al.(2026)Ramji, Naseem, and Astudillo]{ramji2026}
K.~Ramji, T.~Naseem, and R.~F. Astudillo, ``Test-time adaptation of reasoning
  strategies with {Bayesian} nonparametric memory,'' \emph{arXiv:2610.06516},
  2026.

\bibitem[Balsells-Rodas et~al.(2024)Balsells-Rodas, Wang, and
  Li]{balsells2024switching}
C.~Balsells-Rodas, Y.~Wang, and Y.~Li, ``On the identifiability of switching
  dynamical systems,'' in \emph{Proc. 41st Int. Conf. Mach. Learn. (ICML)},
  ser. PMLR, vol. 235, 2024, pp. 2639--2672.

\bibitem[Yiu et~al.(2026)Yiu, S{\'a}nchez-Betancourt, Cartea, and
  Duran-Martin]{yiu2026ihmm}
H.~Yiu, L.~S{\'a}nchez-Betancourt, {\'A}.~Cartea, and G.~Duran-Martin, ``Doubly
  outlier-robust online infinite hidden {Markov} model,'' in \emph{Proc. 43rd
  Int. Conf. Mach. Learn. (ICML)}, ser. PMLR, vol. 306, 2026, pp.
  149\,358--149\,411.

\bibitem[Ma et~al.(2026)Ma, Song, Zhuang, Hao, and King]{ma2026vla}
Y.~Ma, Z.~Song, Y.~Zhuang, J.~Hao, and I.~King, ``A survey on
  vision-language-action models for embodied {AI},'' \emph{IEEE Trans. Neural
  Netw. Learn. Syst.}, vol.~37, no.~7, pp. 3031--3051, 2026.

\bibitem[Lee et~al.(2026)Lee, Seo, Jang, and Gong]{lee2026salt}
A.~Lee, J.~Seo, Y.~Jang, and T.~Gong, ``Adapting vision-language-action models
  to unknown visual disruptions during execution,'' \emph{arXiv:2610.07946},
  2026.

\bibitem[Zhang et~al.(2026{\natexlab{a}})Zhang, Lin, Wang, Xu, and
  Gan]{zhang2026selfvla}
H.~Zhang, C.~Lin, T.-H. Wang, Z.~Xu, and C.~Gan, ``Self-adaptive {VLA} for
  robust robot deployment,'' \emph{arXiv:2609.30092}, 2026.

\bibitem[Li et~al.(2026{\natexlab{a}})Li, Geng, Mao, Li, and Held]{li2026scout}
Y.~Li, L.~Geng, X.~Mao, A.~Li, and D.~Held, ``Scouting the dynamics gap:
  Test-time policy adaptation via action-outcome feedback,'' in \emph{Proc.
  Conf. Robot Learn. (CoRL)}, 2026.

\bibitem[Singh et~al.(2026)Singh, Pancholi, Kothari, Mahajan, Bansal, Erickson,
  Loianno, Bayen, Schneider, and Nakayama]{singh2026cfam}
A.~Singh \emph{et~al.}, ``Continual field-adaptive models ({CFAMs}) for
  post-deployment physical {AI},'' \emph{arXiv:2609.04552}, 2026.

\bibitem[Jayasinghe et~al.(2026)Jayasinghe, Gontero, Brown, Sangwan, Hersam,
  and Trivedi]{jayasinghe2026cerebellar}
N.~Jayasinghe, D.~Gontero, S.~T. Brown, V.~K. Sangwan, M.~C. Hersam, and A.~R.
  Trivedi, ``Cerebellar-inspired residual control for fault recovery: From
  inference-time adaptation to structural consolidation,'' in \emph{Proc. 43rd
  Int. Conf. Mach. Learn. (ICML)}, ser. PMLR, vol. 306, 2026, pp.
  50\,986--51\,010.

\bibitem[Chen et~al.(2025)Chen, Zhang, Han, Jiang, Wang, Feng, Du, and
  Bao]{chen2025selective}
M.~Chen \emph{et~al.}, ``Test-time selective adaptation for uni-modal
  distribution shift in multi-modal data,'' in \emph{Proc. 42nd Int. Conf.
  Mach. Learn. (ICML)}, ser. PMLR, vol. 267, 2025, pp. 9711--9727.

\bibitem[Lee et~al.(2023)Lee, Chen, Tajwar, Kumar, Yao, Liang, and
  Finn]{lee2023surgical}
Y.~Lee \emph{et~al.}, ``Surgical fine-tuning improves adaptation to
  distribution shifts,'' in \emph{Proc. Int. Conf. Learn. Represent. (ICLR)},
  2023.

\bibitem[Li et~al.(2026{\natexlab{b}})Li, Lin, Yang, Zhang, and
  Zhao]{li2026lvdes}
S.~Li, J.~Lin, X.~Yang, H.~Zhang, and P.~Zhao, ``Enhancing the policy
  generalization on {OOD} tasks via latent variable distribution enhancement
  sampler,'' \emph{IEEE Trans. Neural Netw. Learn. Syst.}, vol.~37, no.~3, pp.
  1477--1491, 2026.

\bibitem[Szadkowski and Faigl(2025)]{szadkowski2025gait}
R.~Szadkowski and J.~Faigl, ``Lifelong active inference of gait control,''
  \emph{IEEE Trans. Neural Netw. Learn. Syst.}, vol.~36, no.~10, pp.
  19\,133--19\,144, 2025.

\bibitem[Li(2026)]{li2026audit}
Z.~Li, ``When is a learned command adapter worth it? {C}losed-loop
  identification and counterfactual auditing of frozen locomotion policies,''
  \emph{arXiv:2607.21867}, 2026.

\bibitem[Wang et~al.(2021)Wang, Shelhamer, Liu, Olshausen, and
  Darrell]{wang2021tent}
D.~Wang, E.~Shelhamer, S.~Liu, B.~Olshausen, and T.~Darrell, ``Tent: Fully
  test-time adaptation by entropy minimization,'' in \emph{Proc. Int. Conf.
  Learn. Represent. (ICLR)}, 2021.

\bibitem[Wang et~al.(2022{\natexlab{b}})Wang, Fink, Van~Gool, and
  Dai]{wang2022cotta}
Q.~Wang, O.~Fink, L.~Van~Gool, and D.~Dai, ``Continual test-time domain
  adaptation,'' in \emph{Proc. IEEE/CVF Conf. Comput. Vis. Pattern Recognit.
  (CVPR)}, 2022, pp. 7191--7201.

\bibitem[Hoang et~al.(2024)Hoang, Vo, and Do]{hoang2024petta}
T.-H. Hoang, D.~M. Vo, and M.~N. Do, ``Persistent test-time adaptation in
  recurring testing scenarios,'' in \emph{Proc. Adv. Neural Inf. Process. Syst.
  37}, 2024.

\bibitem[Zhang et~al.(2025)Zhang, Mehra, Niu, and Hamm]{zhang2025dpcore}
Y.~Zhang, A.~Mehra, S.~Niu, and J.~Hamm, ``{DPCore}: Dynamic prompt coreset for
  continual test-time adaptation,'' in \emph{Proc. 42nd Int. Conf. Mach. Learn.
  (ICML)}, ser. PMLR, vol. 267, 2025, pp. 75\,757--75\,778.

\bibitem[Zhang et~al.(2026{\natexlab{b}})Zhang, Luo, Chen, Shi, Chen, Liu, and
  Li]{zhang2026tap}
S.~Zhang \emph{et~al.}, ``Untangle generalization errors for better test-time
  adaptation in overparameterized linear regression,'' \emph{IEEE Trans. Neural
  Netw. Learn. Syst.}, 2026, early access, doi: 10.1109/TNNLS.2026.3734549.

\bibitem[Saerens et~al.(2002)Saerens, Latinne, and Decaestecker]{saerens2002}
M.~Saerens, P.~Latinne, and C.~Decaestecker, ``Adjusting the outputs of a
  classifier to new a priori probabilities: A simple procedure,'' \emph{Neural
  Comput.}, vol.~14, no.~1, pp. 21--41, 2002.

\bibitem[Valkov et~al.(2024)Valkov, Srivastava, Chaudhuri, and
  Sutton]{valkov2024picle}
L.~Valkov, A.~Srivastava, S.~Chaudhuri, and C.~Sutton, ``A probabilistic
  framework for modular continual learning,'' in \emph{Proc. Int. Conf. Learn.
  Represent. (ICLR)}, 2024.

\bibitem[Krysander and Frisk(2008)]{krysander2008sensor}
M.~Krysander and E.~Frisk, ``Sensor placement for fault diagnosis,'' \emph{IEEE
  Trans. Syst., Man, Cybern. A, Syst., Humans}, vol.~38, no.~6, pp. 1398--1410,
  2008.

\bibitem[Campbell and Nikoukhah(2004)]{campbell2004auxiliary}
S.~L. Campbell and R.~Nikoukhah, \emph{Auxiliary Signal Design for Failure
  Detection}.\hskip 1em plus 0.5em minus 0.4em\relax Princeton University
  Press, 2004.

\bibitem[Albert et~al.(2022)Albert, Jang, Modchalingam, 't~Hart, Henriques,
  Lerner, Della-Maggiore, Haith, Krakauer, and Shadmehr]{albert2022}
S.~T. Albert \emph{et~al.}, ``Competition between parallel sensorimotor
  learning systems,'' \emph{eLife}, vol.~11, p. e65361, 2022.

\bibitem[Liu et~al.(2023)Liu, Zhu, Gao, Feng, Liu, Zhu, and
  Stone]{liu2023libero}
B.~Liu \emph{et~al.}, ``{LIBERO}: Benchmarking knowledge transfer for lifelong
  robot learning,'' in \emph{Proc. Adv. Neural Inf. Process. Syst. (Datasets
  Benchmarks Track)}, 2023.

\bibitem[Oquab et~al.(2024)]{oquab2023dinov2}
M.~Oquab \emph{et~al.}, ``{DINOv2}: Learning robust visual features without
  supervision,'' \emph{Trans. Mach. Learn. Res.}, 2024.

\bibitem[{NVIDIA}(2025)]{nvidia2025gr00tn15}
{NVIDIA}, ``{GR00T} {N1.5}: {M}odel card,''
  \url{https://huggingface.co/nvidia/GR00T-N1.5-3B}, 2025.

\bibitem[Bjorck et~al.(2025)Bjorck, Casta{\~n}eda, Cherniadev, Da, Ding, Fan,
  et~al.]{bjorck2025gr00t}
J.~Bjorck \emph{et~al.}, ``{GR00T} {N1}: An open foundation model for
  generalist humanoid robots,'' \emph{arXiv:2503.14734}, 2025.

\bibitem[Krizhevsky(2009)]{krizhevsky2009cifar}
A.~Krizhevsky, ``Learning multiple layers of features from tiny images,''
  University of Toronto, Tech. Rep., 2009.

\bibitem[Recht et~al.(2018)Recht, Roelofs, Schmidt, and
  Shankar]{recht2018cifar}
B.~Recht, R.~Roelofs, L.~Schmidt, and V.~Shankar, ``Do {CIFAR-10} classifiers
  generalize to {CIFAR-10}?'' \emph{arXiv:1806.00451}, 2018.

\end{thebibliography}


\begin{thebibliography}{53}
\providecommand{\natexlab}[1]{#1}
\providecommand{\url}[1]{#1}
\csname url@samestyle\endcsname
\providecommand{\newblock}{\relax}
\providecommand{\bibinfo}[2]{#2}
\providecommand{\BIBentrySTDinterwordspacing}{\spaceskip=0pt\relax}
\providecommand{\BIBentryALTinterwordstretchfactor}{4}
\providecommand{\BIBentryALTinterwordspacing}{\spaceskip=\fontdimen2\font plus
\BIBentryALTinterwordstretchfactor\fontdimen3\font minus
  \fontdimen4\font\relax}
\providecommand{\BIBforeignlanguage}[2]{{%
\expandafter\ifx\csname l@#1\endcsname\relax
\typeout{** WARNING: IEEEtranN.bst: No hyphenation pattern has been}%
\typeout{** loaded for the language `#1'. Using the pattern for}%
\typeout{** the default language instead.}%
\else
\language=\csname l@#1\endcsname
\fi
#2}}
\providecommand{\BIBdecl}{\relax}
\BIBdecl

\bibitem[Mathis(2026)]{mathis2026}
M.~W. Mathis, ``Leveraging insights from neuroscience to build adaptive
  artificial intelligence,'' \emph{Nature Neurosci.}, vol.~29, pp. 13--24,
  2026.

\bibitem[Shahbazi et~al.(2026)Shahbazi, Codol, Michaels, and
  Gribble]{shahbazi2026}
M.~Shahbazi, O.~Codol, J.~A. Michaels, and P.~L. Gribble, ``A context-free
  model of savings in motor learning,'' \emph{eLife}, vol.~14, p. RP107423,
  2026.

\bibitem[Wang and Ivry(2025)]{wang2025ivry}
T.~Wang and R.~B. Ivry, ``Contextual effects during sensorimotor adaptation are
  an emergent property of population coding in a cerebellar-inspired model,''
  \emph{Sci. Adv.}, vol.~11, no.~44, p. eadr4540, 2025.

\bibitem[Flanagan et~al.(1999)Flanagan, Nakano, Imamizu, Osu, Yoshioka, and
  Kawato]{flanagan1999}
J.~R. Flanagan, E.~Nakano, H.~Imamizu, R.~Osu, T.~Yoshioka, and M.~Kawato,
  ``Composition and decomposition of internal models in motor learning under
  altered kinematic and dynamic environments,'' \emph{J. Neurosci.}, vol.~19,
  no.~20, p. RC34, 1999.

\bibitem[Benad et~al.(2026)Benad, Banerjee, R{\"o}der, Ay, Butz, and
  Eppe]{benad2026}
J.~Benad, P.~K. Banerjee, F.~R{\"o}der, N.~Ay, M.~V. Butz, and M.~Eppe,
  ``Dynamics-aligned shared hypernetworks for contextual {RL} under
  discontinuous shifts,'' \emph{arXiv:2602.06550}, 2026.

\bibitem[Heald et~al.(2021)Heald, Lengyel, and Wolpert]{heald2021coin}
J.~B. Heald, M.~Lengyel, and D.~M. Wolpert, ``Contextual inference underlies
  the learning of sensorimotor repertoires,'' \emph{Nature}, vol. 600, pp.
  489--493, 2021.

\bibitem[Haruno et~al.(2001)Haruno, Wolpert, and Kawato]{haruno2001mosaic}
M.~Haruno, D.~M. Wolpert, and M.~Kawato, ``{MOSAIC} model for sensorimotor
  learning and control,'' \emph{Neural Comput.}, vol.~13, no.~10, pp.
  2201--2220, 2001.

\bibitem[Ghahramani and Hinton(2000)]{ghahramani2000sss}
Z.~Ghahramani and G.~E. Hinton, ``Variational learning for switching
  state-space models,'' \emph{Neural Comput.}, vol.~12, no.~4, pp. 831--864,
  2000.

\bibitem[Fox et~al.(2011)Fox, Sudderth, Jordan, and Willsky]{fox2011slds}
E.~B. Fox, E.~B. Sudderth, M.~I. Jordan, and A.~S. Willsky, ``Bayesian
  nonparametric inference of switching dynamic linear models,'' \emph{IEEE
  Trans. Signal Process.}, vol.~59, no.~4, pp. 1569--1585, 2011.

\bibitem[Linderman et~al.(2017)Linderman, Johnson, Miller, Adams, Blei, and
  Paninski]{linderman2017rslds}
S.~W. Linderman, M.~J. Johnson, A.~C. Miller, R.~P. Adams, D.~M. Blei, and
  L.~Paninski, ``Bayesian learning and inference in recurrent switching linear
  dynamical systems,'' in \emph{Proc. 20th Int. Conf. Artif. Intell. Statist.
  (AISTATS)}, ser. PMLR, vol.~54, 2017, pp. 914--922.

\bibitem[Ghahramani and Jordan(1997)]{ghahramani1997fhmm}
Z.~Ghahramani and M.~I. Jordan, ``Factorial hidden {Markov} models,''
  \emph{Mach. Learn.}, vol.~29, no. 2--3, pp. 245--273, 1997.

\bibitem[Quinn et~al.(2009)Quinn, Williams, and McIntosh]{quinn2009fslds}
J.~A. Quinn, C.~K.~I. Williams, and N.~McIntosh, ``Factorial switching linear
  dynamical systems applied to physiological condition monitoring,'' \emph{IEEE
  Trans. Pattern Anal. Mach. Intell.}, vol.~31, no.~9, pp. 1537--1551, 2009.

\bibitem[Zhang and Li(1998)]{zhang1998imm}
Y.~Zhang and X.~R. Li, ``Detection and diagnosis of sensor and actuator
  failures using {IMM} estimator,'' \emph{IEEE Trans. Aerosp. Electron. Syst.},
  vol.~34, no.~4, pp. 1293--1313, 1998.

\bibitem[Willsky and Jones(1976)]{willsky1976glr}
A.~S. Willsky and H.~L. Jones, ``A generalized likelihood ratio approach to the
  detection and estimation of jumps in linear systems,'' \emph{IEEE Trans.
  Autom. Control}, vol.~21, no.~1, pp. 108--112, 1976.

\bibitem[Nagabandi et~al.(2019)Nagabandi, Finn, and Levine]{nagabandi2019mole}
A.~Nagabandi, C.~Finn, and S.~Levine, ``Deep online learning via meta-learning:
  Continual adaptation for model-based {RL},'' in \emph{Proc. Int. Conf. Learn.
  Represent. (ICLR)}, 2019.

\bibitem[Jerfel et~al.(2019)Jerfel, Grant, Griffiths, and Heller]{jerfel2019}
G.~Jerfel, E.~Grant, T.~L. Griffiths, and K.~Heller, ``Reconciling
  meta-learning and continual learning with online mixtures of tasks,'' in
  \emph{Proc. Adv. Neural Inf. Process. Syst.}, 2019.

\bibitem[Lee et~al.(2020)Lee, Ha, Zhang, and Kim]{lee2020cndpm}
S.~Lee, J.~Ha, D.~Zhang, and G.~Kim, ``A neural {Dirichlet} process mixture
  model for task-free continual learning,'' in \emph{Proc. Int. Conf. Learn.
  Represent. (ICLR)}, 2020.

\bibitem[Wang et~al.(2022)Wang, Zhang, Lee, Zhang, Sun, Ren,
  et~al.]{wang2022l2p}
Z.~Wang \emph{et~al.}, ``Learning to prompt for continual learning,'' in
  \emph{Proc. IEEE/CVF Conf. Comput. Vis. Pattern Recognit. (CVPR)}, 2022, pp.
  139--149.

\bibitem[Pfeiffer et~al.(2021)Pfeiffer, Kamath, R{\"u}ckl{\'e}, Cho, and
  Gurevych]{pfeiffer2021adapterfusion}
J.~Pfeiffer, A.~Kamath, A.~R{\"u}ckl{\'e}, K.~Cho, and I.~Gurevych,
  ``{AdapterFusion}: Non-destructive task composition for transfer learning,''
  in \emph{Proc. 16th Conf. Eur. Chapter Assoc. Comput. Linguistics (EACL)},
  2021, pp. 487--503.

\bibitem[Huang et~al.(2024)Huang, Liu, Lin, Pang, Du, and
  Lin]{huang2024lorahub}
C.~Huang, Q.~Liu, B.~Y. Lin, T.~Pang, C.~Du, and M.~Lin, ``{LoraHub}: Efficient
  cross-task generalization via dynamic {LoRA} composition,'' in \emph{Proc.
  1st Conf. Lang. Model. (COLM)}, 2024.

\bibitem[Mendez and Eaton(2021)]{mendez2021lifelong}
J.~A. Mendez and E.~Eaton, ``Lifelong learning of compositional structures,''
  in \emph{Proc. Int. Conf. Learn. Represent. (ICLR)}, 2021.

\bibitem[Kumar et~al.(2021)Kumar, Fu, Pathak, and Malik]{kumar2021rma}
A.~Kumar, Z.~Fu, D.~Pathak, and J.~Malik, ``{RMA}: Rapid motor adaptation for
  legged robots,'' in \emph{Proc. Robot.: Sci. Syst. (RSS)}, 2021.

\bibitem[Krizhevsky(2009)]{krizhevsky2009cifar}
A.~Krizhevsky, ``Learning multiple layers of features from tiny images,''
  University of Toronto, Tech. Rep., 2009.

\bibitem[Recht et~al.(2018)Recht, Roelofs, Schmidt, and
  Shankar]{recht2018cifar}
B.~Recht, R.~Roelofs, L.~Schmidt, and V.~Shankar, ``Do {CIFAR-10} classifiers
  generalize to {CIFAR-10}?'' \emph{arXiv:1806.00451}, 2018.

\bibitem[Yu et~al.(2017)Yu, Tan, Liu, and Turk]{yu2017osi}
W.~Yu, J.~Tan, C.~K. Liu, and G.~Turk, ``Preparing for the unknown: Learning a
  universal policy with online system identification,'' in \emph{Proc. Robot.:
  Sci. Syst. (RSS)}, 2017.

\bibitem[Radford et~al.(2021)Radford, Kim, Hallacy, Ramesh, Goh, Agarwal,
  Sastry, Askell, Mishkin, Clark, Krueger, and Sutskever]{radford2021clip}
A.~Radford \emph{et~al.}, ``Learning transferable visual models from natural
  language supervision,'' in \emph{Proc. 38th Int. Conf. Mach. Learn. (ICML)},
  ser. PMLR, vol. 139, 2021, pp. 8748--8763.

\bibitem[Yang et~al.(2025)Yang, Li, Yang, Zhang, Hui, Zheng,
  et~al.]{yang2025qwen3}
A.~Yang \emph{et~al.}, ``{Qwen3} technical report,'' \emph{arXiv:2505.09388},
  2025.

\bibitem[FitzGerald et~al.(2023)FitzGerald, Hench, Peris, Mackie, Rottmann,
  Sanchez, et~al.]{fitzgerald2023massive}
J.~FitzGerald \emph{et~al.}, ``{MASSIVE}: A {1M}-example multilingual natural
  language understanding dataset with 51 typologically-diverse languages,'' in
  \emph{Proc. 61st Annu. Meeting Assoc. Comput. Linguistics (ACL)}, 2023, pp.
  4277--4302.

\bibitem[Yang et~al.(2024)Yang, Kang, Huang, Zhao, Xu, Feng, and
  Zhao]{yang2024depthanything}
L.~Yang \emph{et~al.}, ``Depth anything {V2},'' in \emph{Proc. Adv. Neural Inf.
  Process. Syst. 37}, 2024.

\bibitem[Silberman et~al.(2012)Silberman, Hoiem, Kohli, and
  Fergus]{silberman2012nyu}
N.~Silberman, D.~Hoiem, P.~Kohli, and R.~Fergus, ``Indoor segmentation and
  support inference from {RGBD} images,'' in \emph{Proc. Eur. Conf. Comput.
  Vis. (ECCV)}, 2012, pp. 746--760.

\bibitem[Ghahramani and Wolpert(1997)]{ghahramani1997modular}
Z.~Ghahramani and D.~M. Wolpert, ``Modular decomposition in visuomotor
  learning,'' \emph{Nature}, vol. 386, no. 6623, pp. 392--395, 1997.

\bibitem[Gershman et~al.(2010)Gershman, Blei, and Niv]{gershman2010}
S.~J. Gershman, D.~M. Blei, and Y.~Niv, ``Context, learning, and extinction,''
  \emph{Psychol. Rev.}, vol. 117, no.~1, pp. 197--209, 2010.

\bibitem[Oh and Schweighofer(2019)]{oh2019}
Y.~Oh and N.~Schweighofer, ``Minimizing precision-weighted sensory prediction
  errors via memory formation and switching in motor adaptation,'' \emph{J.
  Neurosci.}, vol.~39, no.~46, pp. 9237--9250, 2019.

\bibitem[K{\"o}rding et~al.(2007)K{\"o}rding, Tenenbaum, and
  Shadmehr]{kording2007}
K.~P. K{\"o}rding, J.~B. Tenenbaum, and R.~Shadmehr, ``The dynamics of memory
  as a consequence of optimal adaptation to a changing body,'' \emph{Nature
  Neurosci.}, vol.~10, no.~6, pp. 779--786, 2007.

\bibitem[Herzfeld et~al.(2014)Herzfeld, Vaswani, Marko, and
  Shadmehr]{herzfeld2014}
D.~J. Herzfeld, P.~A. Vaswani, M.~K. Marko, and R.~Shadmehr, ``A memory of
  errors in sensorimotor learning,'' \emph{Science}, vol. 345, no. 6202, pp.
  1349--1353, 2014.

\bibitem[Hwang et~al.(2010)Hwang, Kim, Kim, and Seah]{hwang2010fdi}
I.~Hwang, S.~Kim, Y.~Kim, and C.~E. Seah, ``A survey of fault detection,
  isolation, and reconfiguration methods,'' \emph{IEEE Trans. Control Syst.
  Technol.}, vol.~18, no.~3, pp. 636--653, 2010.

\bibitem[Adams and MacKay(2007)]{adams2007bocpd}
R.~P. Adams and D.~J.~C. MacKay, ``Bayesian online changepoint detection,''
  \emph{arXiv:0710.3742}, 2007.

\bibitem[de~Freitas et~al.(2004)de~Freitas, Dearden, Hutter, Morales-Menendez,
  Mutch, and Poole]{defreitas2004}
N.~de~Freitas, R.~Dearden, F.~Hutter, R.~Morales-Menendez, J.~Mutch, and
  D.~Poole, ``Diagnosis by a waiter and a {Mars} explorer,'' \emph{Proc. IEEE},
  vol.~92, no.~3, pp. 455--468, 2004.

\bibitem[Van~Gael et~al.(2008)Van~Gael, Teh, and Ghahramani]{vangael2009ifhmm}
J.~Van~Gael, Y.~W. Teh, and Z.~Ghahramani, ``The infinite factorial hidden
  {Markov} model,'' in \emph{Proc. Adv. Neural Inf. Process. Syst. 21}, 2008,
  pp. 1697--1704.

\bibitem[Kirkpatrick et~al.(2017)Kirkpatrick, Pascanu, Rabinowitz, Veness,
  Desjardins, Rusu, Milan, Quan, Ramalho, Grabska-Barwinska, Hassabis, Clopath,
  Kumaran, and Hadsell]{kirkpatrick2017ewc}
J.~Kirkpatrick \emph{et~al.}, ``Overcoming catastrophic forgetting in neural
  networks,'' \emph{Proc. Natl. Acad. Sci. USA}, vol. 114, no.~13, pp.
  3521--3526, 2017.

\bibitem[Mallya and Lazebnik(2018)]{mallya2018packnet}
A.~Mallya and S.~Lazebnik, ``{PackNet}: Adding multiple tasks to a single
  network by iterative pruning,'' in \emph{Proc. IEEE/CVF Conf. Comput. Vis.
  Pattern Recognit. (CVPR)}, 2018, pp. 7765--7773.

\bibitem[Parisi et~al.(2019)Parisi, Kemker, Part, Kanan, and
  Wermter]{parisi2019review}
G.~I. Parisi, R.~Kemker, J.~L. Part, C.~Kanan, and S.~Wermter, ``Continual
  lifelong learning with neural networks: A review,'' \emph{Neural Netw.}, vol.
  113, pp. 54--71, 2019.

\bibitem[Aljundi et~al.(2019)Aljundi, Kelchtermans, and
  Tuytelaars]{aljundi2019taskfree}
R.~Aljundi, K.~Kelchtermans, and T.~Tuytelaars, ``Task-free continual
  learning,'' in \emph{Proc. IEEE/CVF Conf. Comput. Vis. Pattern Recognit.
  (CVPR)}, 2019, pp. 11\,246--11\,255.

\bibitem[Malag{\'o}n et~al.(2024)Malag{\'o}n, Ceberio, and
  Lozano]{malagon2024componet}
M.~Malag{\'o}n, J.~Ceberio, and J.~A. Lozano, ``Self-composing policies for
  scalable continual reinforcement learning,'' in \emph{Proc. 41st Int. Conf.
  Mach. Learn. (ICML)}, ser. PMLR, vol. 235, 2024, pp. 34\,432--34\,460.

\bibitem[Liu et~al.(2026)Liu, Kim, Liu, Liu, and Zhu]{liu2026vla}
H.~Liu, C.~Kim, B.~Liu, M.~Liu, and Y.~Zhu, ``Pretrained vision-language-action
  models are surprisingly resistant to forgetting in continual learning,'' in
  \emph{Proc. 43rd Int. Conf. Mach. Learn. (ICML)}, ser. PMLR, vol. 306, 2026,
  pp. 77\,119--77\,140.

\bibitem[Feng et~al.(2022)Feng, Huang, Zhang, and Magliacane]{feng2022fansrl}
F.~Feng, B.~Huang, K.~Zhang, and S.~Magliacane, ``Factored adaptation for
  non-stationary reinforcement learning,'' in \emph{Proc. Adv. Neural Inf.
  Process. Syst.}, 2022.

\bibitem[Ostapenko et~al.(2021)Ostapenko, Rodriguez, Caccia, and
  Charlin]{ostapenko2021lmc}
O.~Ostapenko, P.~Rodriguez, M.~Caccia, and L.~Charlin, ``Continual learning via
  local module composition,'' in \emph{Proc. Adv. Neural Inf. Process. Syst.
  34}, 2021.

\bibitem[Perry et~al.(2022)Perry, von K{\"u}gelgen, and
  Sch{\"o}lkopf]{perry2022}
R.~Perry, J.~von K{\"u}gelgen, and B.~Sch{\"o}lkopf, ``Causal discovery in
  heterogeneous environments under the sparse mechanism shift hypothesis,'' in
  \emph{Proc. Adv. Neural Inf. Process. Syst.}, 2022.

\bibitem[Zhu et~al.(2026)Zhu, Chen, Kou, Li, Wang, Cao, Su, and
  Chen]{zhu2026dualfrontier}
H.~Zhu \emph{et~al.}, ``{Dual-Frontier}: When can an agent trust its world
  model?'' \emph{arXiv:2609.26293}, 2026.

\bibitem[Min et~al.(2026)Min, Li, Xu, and Du]{min2026}
R.~Min, X.~Li, F.~Xu, and J.~Du, ``When low prediction error misleads planning:
  Diagnosing representation, dynamics, and decision failures in latent world
  models,'' \emph{arXiv:2610.05550}, 2026.

\bibitem[Lipton et~al.(2018)Lipton, Wang, and Smola]{lipton2018bbse}
Z.~C. Lipton, Y.-X. Wang, and A.~Smola, ``Detecting and correcting for label
  shift with black box predictors,'' in \emph{Proc. 35th Int. Conf. Mach.
  Learn. (ICML)}, ser. PMLR, vol.~80, 2018, pp. 3122--3130.

\bibitem[Park et~al.(2023)Park, Yang, Choo, and Yun]{park2023lsa}
S.~Park, S.~Yang, J.~Choo, and S.~Yun, ``Label shift adapter for test-time
  adaptation under covariate and label shifts,'' in \emph{Proc. IEEE/CVF Int.
  Conf. Comput. Vis. (ICCV)}, 2023, pp. 16\,375--16\,385.

\bibitem[Pham et~al.(2023)Pham, Liu, Sahoo, and Hoi]{pham2023fsnet}
Q.~Pham, C.~Liu, D.~Sahoo, and S.~C.~H. Hoi, ``Learning fast and slow for
  online time series forecasting,'' in \emph{Proc. Int. Conf. Learn. Represent.
  (ICLR)}, 2023.

\end{thebibliography}
